\RequirePackage{fix-cm}
\documentclass[letterpaper,10pt,conference]{ieeeconf}
\IEEEoverridecommandlockouts
\usepackage[T1]{fontenc}
\usepackage{microtype}
\usepackage{amsmath,amssymb,bm}
\usepackage{graphicx,booktabs,array,multirow,tabularx}
\makeatletter\def\endfigure{\end@float}\def\endtable{\end@float}\makeatother
\usepackage[caption=false,font=footnotesize]{subfig}
\usepackage{cite,url}
\usepackage[table,dvipsnames]{xcolor}
\definecolor{oursmint}{HTML}{E2F1EA}
\definecolor{losssalmon}{HTML}{F9E8E4}
\definecolor{dexblue}{HTML}{0D47A1}
\definecolor{dexbluepale}{HTML}{EEF4FB}
\definecolor{dexgreen}{HTML}{2E7D32}
\definecolor{dexred}{HTML}{BF360C}

\usepackage{tikz}
\usetikzlibrary{arrows.meta,positioning,calc,fit,backgrounds}
\usepackage{tcolorbox}
\tcbuselibrary{skins,breakable}
\usepackage{algorithm}
\usepackage[noEnd]{algpseudocodex}
\newcommand{\dexreach}{DexReach}

\newcommand{\R}{\mathbb{R}}
\newcommand{\SO}{\mathrm{SO}}
\newcommand{\SE}{\mathrm{SE}}
\newcommand{\norm}[1]{\left\lVert #1\right\rVert}
\newcolumntype{Y}{>{\raggedright\arraybackslash}X}
\makeatletter
\let\NAT@parse\undefined
\makeatother
\usepackage[colorlinks=true,linkcolor=blue!65!black,citecolor=blue!65!black,urlcolor=blue!65!black,breaklinks=true]{hyperref}
\usepackage[capitalize,noabbrev]{cleveref}
\makeatletter
\def\theHALG@line{\thealgorithm.\arabic{ALG@line}}
\makeatother
\newcounter{problem}
\Crefname{problem}{Problem}{Problems}
\Crefname{algorithm}{Algorithm}{Algorithms}
\newenvironment{problem}[1][]{%
  \refstepcounter{problem}%
  \begin{tcolorbox}[
    enhanced,
    breakable,
    fontupper=\small,
    colback=dexbluepale!70,
    colframe=dexblue!35,
    borderline west={2.2pt}{0pt}{dexblue},
    boxrule=0.45pt,
    arc=1.8pt,
    left=5.5pt,right=5pt,top=4pt,bottom=4pt,
    before skip=6pt plus 2pt minus 1pt,
    after skip=6pt plus 2pt minus 1pt
  ]%
  \noindent{\bfseries\color{dexblue}Problem~\theproblem%
  \if\relax\detokenize{#1}\relax\else\ (#1)\fi.}\hspace{0.4em}%
}{%
  \end{tcolorbox}%
}
\usepackage{placeins}
\usepackage{stfloats}
\title{\LARGE\bf DexReach: GPU-Accelerated, Task-Driven Whole-Body Grasp and\\ Contact-Aware Motion Generation with Online Safety Filtering}
\author{Clinton Enwerem\textsuperscript{1}, John S. Baras\textsuperscript{1}, and Calin Belta\textsuperscript{1}
\thanks{\textsuperscript{1}The authors are with the Department of Electrical and Computer Engineering and the Institute for Systems Research (ISR), University of Maryland, College Park, MD, USA. Emails:~\texttt{\char`\{enwerem, baras, calin\char`\}@umd.edu}.}
\\[0.45em]{
Supplementary Website: \href{https://clintonenwerem.com/dexreach/}{\url{https://clintonenwerem.com/dexreach}}
}
}
\makeatletter
\newcommand{\setfigcaptype}{\def\@captype{figure}}
\newcommand{\settabcaptype}{\def\@captype{table}}
\makeatother
\IEEEaftertitletext{\input{figures/teaser_page1.tex}}
\begin{document}
\maketitle
\setcounter{footnote}{1}
\flushbottom

\makeatletter\def\@textbottom{\vskip\z@\@plus 4pt}\makeatother
\thispagestyle{empty}
\pagestyle{empty}

\begin{abstract}
Task-driven manipulation with a multifingered arm--hand system requires contacts that sustain prescribed task wrenches within friction cones and actuator effort bounds at the reached configuration, while admitting collision-free acquisition, waypoint transport, receptacle placement, release, and withdrawal. Because contact Jacobians and gravity torques vary across the chain, floating-hand load checks need not hold after arm inverse kinematics (IK), and downstream placement or orientation constraints remain unverified until whole-body trajectories and feedback barriers are evaluated. We present \dexreach{}, a GPU-accelerated, task-driven whole-body grasp, contact-aware motion, and online safety formulation. \dexreach{} executes batched GPU signed-distance closure, arm IK, posture re-closure, and a batched GPU interior-point linear program (LP) to certify polyhedral task-wrench sets (\(3.01\times\) faster than C++ HiGHS at 3,584 LPs), ranks candidates lexicographically over receptacle-filtered GPU transfer trajectories (\(15\times\) faster obstructed detours, 0.72~ms/query in batch) and parallel GPU perturbed rollouts, co-optimizes motion and contact forces in \(O(Tn_b^3)\) operations via a banded GPU Gauss--Newton solver over \(T\) paired-knot blocks of variable dimension \(n_b\), and reuses the shared GPU kinematics, collision spheres, and wrench LP inside an online geodesic-tilt, barrier, and dynamic wrench safety filter. Across 177 objects and four embodiments, \dexreach{} completed 24\% to 182\% more transfers than decoupled floating-hand selection (10.9\% to 14.6\% higher completion) and exceeded static capacity ranking by 2.6\% to 9.4\%. \dexreach{} outperformed BODex and FRoGGeR by 12.5\% to 45.8\%, solved 99.2\% of constrained motion queries versus 87.5\% for CAMP, lifted 88\% of 100 HOPE trials versus 56\% for GraspGen-X, and raised perturbed concurrent bimanual completion from 40 to 53 of 81 rollouts. On a physical 26-DoF bimanual multifingered robot, \dexreach{} fused depth geometry onboard an 8~GB NVIDIA Jetson Orin NX in 1.51~s, rejected displaced-object closures via visuotactile gating, and completed closed-loop orientation-constrained relocation around moving obstacles on an RTX 5070 Ti GPU (4.3~ms median solve, 24.3~ms round-trip time, RTT) and the onboard 8~GB Orin NX (36.0~ms solve, 54.2~ms RTT).
\end{abstract}

\section{Introduction}
\label{sec:intro}
Autonomous dexterous manipulation requires an articulated arm--hand system to acquire, transport, orient, place, and release rigid objects under contact, kinematic, and actuation limits dictated by the downstream task. Standard manipulation pipelines decompose this problem into three disconnected stages: task-agnostic floating-hand grasp synthesis from object geometry~\cite{miller2004,bodex,graspgenx}, collision-free kinematic motion planning between fixed boundary configurations~\cite{kuffner2000,curobo,camp2026}, and reactive geometric collision avoidance during execution~\cite{ames2019cbf,singletary2022manipulation}. Physical manipulation, however, couples all three stages through posture-dependent contact mechanics, finite joint and fingertip effort ratings, bounded receptacle and orientation constraints, and multi-phase contact schedules. Three coupled physical and computational barriers prevent decoupled pipelines from achieving reliable whole-task autonomy.

\subsection{Barriers to Task-Driven Whole-Body Autonomy}
\label{sec:barriers}

\subsubsection{Posture--Actuation Coupling and Task-Wrench Certification Scale}
\label{sec:barrier-coupling}
Classical force closure certifies resistance to arbitrary wrench directions only when contact forces can scale without bound~\cite{bicchi2000,rimon2019}. Real multifingered systems operate under bounded actuator torques, coupled or underactuated finger transmissions, and configuration-dependent gravitational loads while executing task-specific acceleration, insertion, or orientation demands. Because full-chain contact Jacobians and gravity torques vary continuously with manipulator posture, floating-hand load checks can fail once inverse kinematics (IK) places the arm~\cite{han2000,rimon2019}, and arm-aware generators terminating at the static grasp or an initial lift~\cite{frogger,graspkit} leave waypoint wrench feasibility, receptacle release clearance, and hand withdrawal unverified. Certifying polyhedral task-wrench demand sets across hundreds of re-closed arm--hand postures, dense link-surface signed-distance queries, and full transfer trajectories requires thousands of coupled kinematic and LP solves per query, rendering sequential CPU evaluation intractable.

\subsubsection{Parallelizable Co-Optimization of Contact Forces and Whole-Body Dynamics}
\label{sec:barrier-dynamics}
Kinematic transfer planners treat an acquired grasp as a rigid attachment and delegate contact preload to joint-position offsets against effort-saturated impedance drives. Under high transport accelerations, precision insertion loads, or concurrent bimanual manipulation, inertial object wrenches and inter-arm separation constraints require explicit co-optimization of whole-body inverse dynamics, rigid-body object dynamics, and unilateral friction-cone forces across task contact schedules~\cite{posa2013contact,sleiman2021unified}, yet dense horizon factorizations scale cubically with trajectory length and resist fine-grained GPU parallelization.

\subsubsection{Real-Time Task-Wrench and Orientation Invariance Under Runtime Disturbances}
\label{sec:barrier-online}
Even dynamically consistent offline plans lose validity when unmodeled pre-closure contact displaces the target object or moving obstacles enter the workspace. Purely geometric control barrier function (CBF) filters enforce link--obstacle clearance~\cite{ames2019cbf,singletary2022manipulation} while leaving post-closure object capture unverified and permitting corrective accelerations or wrist tilts that violate task orientation cones and actuation-rated friction bounds at control-loop rates across desktop and power-constrained onboard GPUs.

\subsection{Contributions}
\label{sec:contributions}
To address all three barriers within a unified parallelized model, we present \dexreach{}, a GPU-accelerated, task-driven whole-body grasp, contact-aware motion, and online safety formulation (\Cref{fig:teaser,fig:overview}). Across twelve arm--hand embodiments and 177 benchmark objects, we evaluate \dexreach{} against six external baselines, profile GPU and CPU solver scaling from desktop RTX GPUs to an onboard 8~GB NVIDIA Jetson Orin NX, and validate closed-loop depth-guided grasping and orientation-constrained relocation on a physical 26-DoF bimanual multifingered robot. Four core algorithmic and systems contributions underpin our framework.

\subsubsection{Batched GPU Posture-Coupled Task-Wrench Certification and Trajectory-Verified Selection}
\label{sec:contrib-cert}
We formulate task-driven whole-body grasp certification (\Cref{sec:planning}) by executing batched GPU link-surface signed-distance closure, re-closing coupled finger transmissions at solved arm IK configurations, and solving batched polyhedral task-wrench LPs on the GPU under full-chain contact Jacobians, gravity torques, and actuator effort bounds (\(3.01\times\) faster than C++ HiGHS at 3,584 LPs within 558~MiB VRAM; \Cref{sec:scaling}). Certified grasps are ordered lexicographically over bounded-receptacle goal clearance, path-wide waypoint wrench verification (\(\lambda_{\mathrm{path}}\ge 1\)), complete GPU transfer trajectories, and parallel GPU perturbed forward-dynamics rollouts. Across 177 objects, \dexreach{} increased transfer completion by 10.9\% to 14.6\% over decoupled floating-hand selection and by 2.6\% to 9.4\% over static posture-certified capacity ranking, while posture-coupled generation added 8.3\% and 10.6\% over trajectory-verified floating-hand pools on the two most kinematically constrained embodiments (\Cref{sec:matched177,sec:checked-pool}).

\subsubsection{GPU-Parallelized Task-Conditioned and Free-Posture Coupled Arm--Hand Motion Generation}
\label{sec:contrib-coupled}
Conditioning transfer planning directly on task \(\SE(3)\) object waypoints, receptacle release heights \(z_{\mathrm{rel}}\), and unconstrained intermediate finger postures under refined distal hull clearance (\Cref{sec:waypoints,sec:placement,sec:coupled}) solved 595 of 600 constrained arm--hand motion queries compared with 525 for CAMP (\Cref{sec:camp}), while GPU bidirectional RRT and trajectory optimization accelerated obstructed single-query detours by \(15\times\) over CPU OMPL and reached 0.72~ms/query in batch (\Cref{sec:scaling}).

\subsubsection{Banded GPU Paired-Knot Contact-Aware Trajectory Optimization}
\label{sec:contrib-solver}
Grouping adjacent multiple-shooting knots into pairs confines the three-knot finite-difference acceleration stencil to two consecutive blocks, yielding an \(O(Tn_b^3)\) banded GPU Gauss--Newton augmented-Lagrangian solver with block-tridiagonal Cholesky factorization over whole-body RNEA inverse dynamics, rigid-body object dynamics, and smoothed Coulomb cones (\Cref{sec:execution}). Co-optimizing contact forces and motion raised perturbed concurrent bimanual completion from 40 to 53 of 81 rollouts and preserved single-arm completion under transport accelerations up to 8~m/s\(^2\) (\Cref{sec:executor-results,sec:repeated-results}).

\subsubsection{Online GPU and Edge Task-Wrench Safety Filtering With Visuotactile Gating}
\label{sec:contrib-online}
Reusing the planner's batched GPU kinematics, signed-distance collision spheres, and polyhedral task-wrench LP inside a discrete-time geodesic-tilt and null-space CLF--CBF safety filter, paired with post-closure RGB-D and fingertip-taxel acquisition gating (\Cref{sec:runtime-safety}), eliminated empty displaced-object lifts and completed physical orientation-constrained vessel relocation around moving obstacles on a 26-DoF bimanual robot across an RTX 5070 Ti workstation GPU (4.3~ms median solve, 24.3~ms round-trip time, RTT) and self-contained onboard 8~GB Jetson Orin NX compute (1.51~s GPU depth fusion, 36.0~ms median solve, 54.2~ms RTT; \Cref{sec:hardware}).

\begin{figure*}[t]
\centering
\resizebox{.98\linewidth}{!}{\begin{tikzpicture}[x=1cm,y=1cm,>=Stealth,font=\sffamily\fontsize{8.0}{9.2}\selectfont,
  dexgroup/.style={draw=dexdeep,line width=.9pt,rounded corners=3pt,fill=dexpale},
  dexbadge/.style={fill=dexdeep,text=white,font=\sffamily\fontsize{7.0}{7.8}\selectfont\bfseries,rounded corners=1.4pt,inner xsep=4.2pt,inner ysep=1.6pt},
  cell/.style={draw=dexdeep!55,line width=.6pt,rounded corners=2pt,fill=white,align=center,inner xsep=3.8pt,inner ysep=3.4pt},
  corecell/.style={draw=dexdeep!90,line width=.8pt,rounded corners=2pt,fill=oursmint!90,align=center,inner xsep=3.8pt,inner ysep=3.4pt},
  rtband/.style={draw=dexblue!82,line width=.9pt,rounded corners=3pt,fill=dexbluepale!75},
  rtcard/.style={draw=dexblue!65,line width=.6pt,rounded corners=2pt,fill=white,align=center,inner xsep=3.5pt,inner ysep=3.4pt},
  inputbox/.style={draw=black!45,line width=.6pt,rounded corners=2pt,fill=black!3,align=center,inner xsep=3.8pt,inner ysep=3.2pt,font=\sffamily\fontsize{7.9}{9.1}\selectfont},
  flow/.style={->,line width=.9pt,draw=black!82},
  rtflow/.style={<->,line width=.8pt,densely dashed,draw=dexblue!80!black},
  elabel/.style={font=\sffamily\fontsize{6.9}{7.8}\selectfont\bfseries,align=center,fill=white,inner sep=1.1pt}]

\definecolor{dexdeep}{HTML}{0E6655}
\definecolor{dexpale}{HTML}{EEF7F4}

\hyphenpenalty=10000
\exhyphenpenalty=10000

\path[use as bounding box] (-0.08,-0.20) rectangle (17.86,9.88);

\node[inputbox,text width=5.04cm,minimum height=0.88cm] (in_models) at (2.69,9.32)
  {\textbf{Task Wrenches \& Effort Bounds}\\
   Demand set \(\mathcal W_T\), tilt \(\theta_{\max}\), \((\tau_{\max}, f_{\mathrm{cap}})\)};

\node[inputbox,text width=5.04cm,minimum height=0.88cm] (in_pose) at (8.89,9.32)
  {\textbf{Task Waypoints \& Receptacle Goals}\\
   Start \(X_{WO}(0)\), path \(X_{WO}^{\mathrm{ref}}(t)\), goal \(\mathcal O_{\mathrm{goal}}\)};

\node[inputbox,text width=5.04cm,minimum height=0.88cm] (in_sched) at (15.09,9.32)
  {\textbf{Contact Schedule \& Live Sensing}\\
   Mode schedule \(\sigma(t)\), RGB-D/stereo \(\mathcal O_t\), taxels \(T_f\)};

\draw[dexgroup] (0.00,3.10) rectangle (5.38,8.46);
\node[dexbadge,anchor=north west] at (0.16,8.32) {STAGE 1};
\node[font=\sffamily\fontsize{8.1}{9.1}\selectfont\bfseries,text=dexdeep!92!black,anchor=north] at (2.69,7.88)
  {GPU Posture-Coupled Certification};

\node[cell,text width=4.82cm,minimum height=1.28cm] (s1_close) at (2.69,6.56)
  {\textbf{Batched GPU SDF Contact Closure}\\
   Coupled transmissions \(q_f=k_f q_s+c_f\),\\
   palm bracing \& \(2\times 2\) pad grids};

\node[corecell,text width=4.82cm,minimum height=1.42cm] (s1_verify) at (2.69,4.78)
  {\textbf{Batched GPU Task-Wrench LP}\\
   Re-close at arm IK posture; certify\\
   \(\lambda_T(q_g,\mathcal W_T)\!\ge\!1,\; |D(q_g)\alpha\!+\!\tau_g|\!\le\!\tau_{\max}\)};

\node[align=center,font=\sffamily\fontsize{7.5}{8.7}\selectfont,text=black!85] at (2.69,3.54)
  {Certified posture \(q_g\), contacts \(\mathcal C_u\),\\
   grasp offset \(X_{OH}\), friction margin \(\mathrm{FM}\)};

\draw[flow] (in_models.south) -- (2.69,8.46);
\draw[flow] (s1_close.south) -- (s1_verify.north);

\draw[dexgroup] (6.20,3.10) rectangle (11.58,8.46);
\node[dexbadge,anchor=north west] at (6.36,8.32) {STAGE 2};
\node[font=\sffamily\fontsize{8.1}{9.1}\selectfont\bfseries,text=dexdeep!92!black,anchor=north] at (8.89,7.88)
  {Task-Driven GPU Trajectory Selection};

\node[cell,text width=4.82cm,minimum height=1.28cm] (s2_motion) at (8.89,6.56)
  {\textbf{Goal Filter \& Coupled GPU Motion}\\
   Receptacle \(z_{\mathrm{rel}}\), path check \(\lambda_{\mathrm{path}}\!\ge\!1\),\\
   and free-posture arm--hand planning};

\node[corecell,text width=4.82cm,minimum height=1.42cm] (s2_rank) at (8.89,4.78)
  {\textbf{Parallel GPU Rollout Lexicographic Order}\\
   Perturbed forward-dynamics survival:\\
   \((\pi_{\mathrm{traj}},\,\pi_{\mathrm{roll}},\,\chi_{\mathrm{feas}},\,\mathrm{FM})\)};

\node[align=center,font=\sffamily\fontsize{7.5}{8.7}\selectfont,text=black!85] at (8.89,3.54)
  {Selected grasp \(g^*\) \& reference \(q^{\mathrm{ref}}(t)\)\\
   across acquisition through withdrawal};

\draw[flow] (in_pose.south) -- (8.89,8.46);
\draw[flow] (s2_motion.south) -- (s2_rank.north);

\draw[flow] (5.38,5.68) -- (6.20,5.68);
\node[elabel] at (5.79,6.12) {\(q_g,\mathcal C_u\)\\\(X_{OH}\)};

\draw[dexgroup] (12.40,3.10) rectangle (17.78,8.46);
\node[dexbadge,anchor=north west] at (12.56,8.32) {STAGE 3};
\node[font=\sffamily\fontsize{8.1}{9.1}\selectfont\bfseries,text=dexdeep!92!black,anchor=north] at (15.09,7.88)
  {Banded GPU Contact-Aware Solver};

\node[corecell,text width=4.82cm,minimum height=1.42cm] (s3_opt) at (15.09,6.49)
  {\textbf{Paired-Knot GPU Gauss--Newton}\\
   Object Newton--Euler, RNEA torques,\\
   smoothed cones \& \(O(Tn_b^3)\) block Cholesky};

\node[cell,text width=4.82cm,minimum height=1.28cm] (s3_exec) at (15.09,4.71)
  {\textbf{Force-Aware Impedance \& Schedules}\\
   Feedforward \(\tau^*\) + pose retargeting;\\
   bimanual separation \(d_{HH},d_{OO}\)};

\node[align=center,font=\sffamily\fontsize{7.5}{8.7}\selectfont,text=black!85] at (15.09,3.54)
  {Co-optimized \((q^*,\dot q^*,\tau^*,\{f_i^*\})\)\\
   for dynamic \& bimanual transport};

\draw[flow] (in_sched.south) -- (15.09,8.46);
\draw[flow] (s3_opt.south) -- (s3_exec.north);

\draw[flow] (11.58,5.68) -- (12.40,5.68);
\node[elabel] at (11.99,6.12) {\(g^*,q^{\mathrm{ref}}\)};

\draw[rtband] (0.00,-0.14) rectangle (17.78,2.30);
\node[fill=dexblue,text=white,font=\sffamily\fontsize{7.0}{7.8}\selectfont\bfseries,rounded corners=1.4pt,inner xsep=4.5pt,inner ysep=1.6pt,anchor=north west] at (0.16,2.16)
  {SHARED GPU KINEMATICS, SDF \& WRENCH-LP PRIMITIVES \;|\; ONLINE SAFETY FILTER (RTX GPU \& 8\,GB ORIN NX)};

\node[rtcard,text width=5.24cm,minimum height=1.20cm] (rt_kin) at (2.90,0.78)
  {\textbf{Batched GPU Kinematics \& SDFs}\\
   Contact Jacobians \(J_i(q)\), gravity \(\tau_g(q)\),\\
   swept collision spheres \& link hulls};

\node[rtcard,text width=5.24cm,minimum height=1.20cm] (rt_gate) at (8.89,0.78)
  {\textbf{Visuotactile Acquisition Gate}\\
   Post-closure RGB-D capture \(d_{xy}\le\delta_{xy}\)\\
   and opposing fingertip taxel thresholds};

\node[rtcard,text width=5.24cm,minimum height=1.20cm] (rt_cbf) at (14.88,0.78)
  {\textbf{Online Tilt, Barrier \& Wrench Filter}\\
   Geodesic \(\SO(3)\) cone, null-space\\
   CLF--CBF \& 7-vertex wrench LP (\(\lambda\!\ge\!1\))};

\draw[flow] (rt_gate.east) -- (rt_cbf.west);
\draw[rtflow] (2.69,2.30) -- (2.69,3.10);
\node[elabel,text=dexblue!90!black] at (3.72,2.70) {\(J_i(q),\tau_g(q),\mathcal W_T\)};

\draw[rtflow] (8.89,2.30) -- (8.89,3.10);
\node[elabel,text=dexblue!90!black] at (9.82,2.70) {\(d(q,\mathcal O),X_{OH}\)};

\draw[rtflow] (15.09,2.30) -- (15.09,3.10);
\node[elabel,text=dexblue!90!black] at (16.12,2.70) {\(\Delta q_{\mathrm{safe}},\lambda\ge 1\)};

\end{tikzpicture}}\\[5pt]
\resizebox{.98\linewidth}{!}{\input{figures/overview_gallery.tex}}
\caption{\textbf{GPU-Accelerated Task-Driven Whole-Body Grasp, Contact-Aware Motion, and Online Safety Architecture.} Top: Three parallelized synthesis stages share GPU full-chain contact Jacobians \(J_i(q)\), gravity torques \(\tau_g(q)\), swept-sphere signed-distance geometry, and the polyhedral task-wrench LP with the closed-loop runtime safety filter (bottom). \textbf{Stage~1} executes batched GPU SDF contact closure on coupled finger transmissions, solves batched arm IK, and certifies reached-posture task-wrench capacity \(\lambda_T(q_g,\mathcal W_T)\ge 1\) within actuator effort limits via a batched GPU interior-point LP. \textbf{Stage~2} enforces task receptacle release clearance \(z_{\mathrm{rel}}\) and path-wide waypoint wrench capacity (\(\lambda_{\mathrm{path}}\ge 1\)), generates coupled GPU arm--hand trajectories, and orders candidates lexicographically over parallel GPU perturbed rollouts by \((\pi_{\mathrm{traj}},\,\allowbreak\pi_{\mathrm{roll}},\,\allowbreak\chi_{\mathrm{feas}},\,\allowbreak\mathrm{FM})\). \textbf{Stage~3} co-optimizes whole-body motion, object dynamics, and unilateral contact forces in \(O(Tn_b^3)\) work via a banded GPU paired-knot block-Cholesky solver. Bottom panels (a)--(c): Posture-certified whole-body grasps on xArm7--L6, Franka--LEAP, and Franka--Ability.}
\label{fig:overview}
\vspace{2pt}
\end{figure*}

\section{Related Work}
\label{sec:related}
Grasp mechanics distinguishes contact-level wrench capability from the forces a particular hand can realize~\cite{kerr1986,rimon2019}. Ferrari and Canny quantify grasp quality through wrench-space geometry~\cite{ferrari1992}; Roa and Su\'{a}rez review criteria based on contact locations and hand configuration~\cite{roa2015}. Grasp-force optimization distributes contact loads under balance and friction constraints~\cite{buss1996}, and linear matrix inequality formulations incorporate joint-effort limits when testing a specified object wrench~\cite{han2000}.

These quality criteria evaluate a given grasp; grasp synthesis searches over contact geometry and hand posture to find one. GraspIt! combines articulated hand models, collision detection, and wrench-space quality evaluation~\cite{miller2004}, while hand-posture subspaces reduce the dimension of grasp search~\cite{ciocarlie2009}. Task-oriented hand-pose synthesis aligns achievable and desired wrench sets through a differentiable grasp-wrench boundary estimator~\cite{chen2024task}. FIRMGrasp uses the lower-tail conditional value-at-risk (CVaR) of a friction prior to compute a risk-adjusted wrench margin for grasp synthesis and ranking. Its arm--hand variant also checks arm reachability and fixture collisions~\cite{enweremFIRMRobustGraspSynthesis2026}. Within its ranking hierarchy, \dexreach{} instead scores robustness deterministically at the reached arm posture by the maximum fractional reduction in nominal friction under which every prescribed task wrench remains feasible within actuator effort bounds (\Cref{sec:capacity,sec:ranking}).

Optimization-based grasp generators accelerate candidate synthesis on the GPU or across articulated chains, yet terminate evaluation at the static grasp pose or an initial lift. Bilevel optimization in BODex embeds a lower-level force-closure quadratic program inside upper-level gradient descent to synthesize thousands of floating-hand grasps in parallel on the GPU, leaving arm IK and motion planning to downstream stages~\cite{bodex}. Differentiable min-weight synthesis in FRoGGeR approximates the Ferrari--Canny quality criterion to optimize collision-free precision postures across a coupled arm--hand chain, stopping at static grasp selection without planning transport or placement~\cite{frogger}. Batched energy minimization in GraspKit optimizes either floating-hand or fixed-base arm--hand configurations, plans pre-grasp, closure, and 8~cm perturbed-lift trajectories, and scores candidates via parallel simulation rollouts~\cite{graspkit}. None of these pipelines certifies actuator-rated task-wrench capacity at a re-closed arm posture or ranks candidates by collision-free placement, release, and withdrawal (\Cref{sec:grasp-generators}).

Differentiable contact simulation and generative learning likewise synthesize multifingered grasps from object geometry before accounting for full-arm posture and transfer loads. Differentiable physics in Fast-Grasp'D optimizes floating-hand contact configurations~\cite{turpin2023}, contact-map representations in GenDexGrasp transfer grasp priors across hand morphologies~\cite{li2023gendex}, and large-scale simulator-validated corpora such as DexGraspNet and DexGraspNet~2.0 train generative policies for isolated objects and cluttered scenes~\cite{dexgraspnet,zhang2025dgn2}. Recent generative pipelines append arm reachability downstream: EquiDexFlow jointly samples wrist poses, finger configurations, contacts, and contact forces via \(\SE(3)\)-equivariant flow matching before filtering by arm IK and fixture collisions~\cite{enweremEquiDexFlowContactGroundedSE32026}, while GraspGen-X conditions diffusion sampling on a gripper swept-volume representation and pairs point-cloud proposals with cuRobo arm planning and Newton lift simulation~\cite{graspgenx,curobo,newton} (\Cref{sec:graspgenx}). Because post-hoc IK filtering neither adapts finger closure to the reached arm posture nor tests full-chain effort limits, \dexreach{} re-closes the hand at the IK solution, recomputes full-body contact Jacobians, and solves actuator-rated task-wrench LPs under gravity (\Cref{sec:capacity}).

Executing a manipulation transfer requires collision-free trajectories satisfying end-effector and load constraints across acquisition, transport, placement, and withdrawal. Sampling-based planners such as RRT-Connect and asymptotically optimal variants search configuration space for feasible or low-cost paths~\cite{kuffner2000,karaman2011}, whereas trajectory optimizers such as CHOMP and TrajOpt refine smoothness and continuous-time obstacle clearance locally~\cite{zucker2013,schulman2014}, evaluated systematically across manipulation benchmarks such as MotionBenchMaker~\cite{motionbenchmaker}. Task Space Regions enforce end-effector pose manifolds~\cite{berenson2011}, and logic-geometric programming couples discrete mode sequences with geometric nonlinear programming~\cite{toussaint2015}. Classical manipulation planners, however, treat the grasp as fixed or kinematic; \dexreach{} couples transfer trajectory planning directly to grasp ranking while verifying actuator-rated task-wrench capacity at waypoints, hover, and release (\Cref{sec:waypoints}).

GPU motion generation accelerates batched kinematic and dynamic queries, while coupled arm--hand planners extend search across the full configuration vector. Parallelized kinematics, collision-free IK, trajectory optimization, and differentiable recursive Newton--Euler inverse dynamics in cuRobo and cuRoboV2 supply fast single-chain motion primitives~\cite{curobo,curobov2}, though without contact-wrench synthesis or grasp selection. CAMP plans collision-free trajectories for a complete arm--hand system between prescribed start and goal configurations in confined scenes via feasible hand fibers, layered hand search with local arm relaxation, and endpoint-preserving movement primitives~\cite{camp2026}. Our coupled arm--hand motion generator addresses the same fixed-boundary query while leaving intermediate finger posture continuous and unconstrained within joint limits (\Cref{sec:coupled}), forming a sub-component of \dexreach{} alongside whole-body grasp synthesis and transfer selection (\Cref{sec:camp}).

Multi-arm manipulation separates high-level task allocation from contact-feasible motion generation. Conflict-based multi-arm planners such as cuArms jointly solve object assignment, scheduling, and collision-free arm routing~\cite{cuarms}, whereas bimanual benchmarks such as RoboTwin~2.0 specify randomized dual-arm object-placement tasks in shared receptacles~\cite{robotwin2}. Accepting a prescribed arm assignment and serial or concurrent phase schedule, \dexreach{} synthesizes goal-filtered grasps and enforces inter-arm clearance and coupled contact dynamics across both manipulators (\Cref{sec:dual-schedule,sec:robotwin}).

Contact-rich dexterous planners and learned acquisition primitives manipulate objects toward target states without certifying arm-reached transfer grasps. Sampling-based graph search in Jacta generates in-hand and whole-body contact demonstrations for reinforcement learning~\cite{jacta2024}, while GOTT pairs a closed-loop contact-acquisition primitive with a pose-conditioned tracking policy to follow prescribed object trajectories across hand morphologies without full-arm collision planning~\cite{gott2026}. In contrast, \dexreach{} selects an actuator-feasible grasp from object geometry, robot kinematics, and prescribed task wrenches before planning full-arm reorientation or relocation trajectories (\Cref{sec:jacta,sec:gott}).

Uncertainty-aware grasp and manipulation controllers, including our own prior work, act on beliefs over pose, geometry, or contact parameters at execution time; \dexreach{} complements reactive safety filtering by evaluating parameter and pose perturbations during offline selection through perturbed forward-dynamics transport rollouts (\Cref{sec:ranking}). VNB-Grasp optimizes finger actions from a fixed pre-grasp arm configuration using Gaussian-mixture beliefs over object pose and contact parameters with a smooth CVaR surrogate~\cite{enweremVariationalNeuralBeliefParameterizations2026a}. Grasp Distance Fields filters negative-gradient velocity feedback toward realized grasp configurations through a control barrier and Lyapunov quadratic program that holds risk-adjusted force closure relative to hold onset~\cite{enweremGraspDistanceFields2026}. Risk-constrained belief-space model predictive path integral (MPPI) control optimizes joint velocities under latent-geometry uncertainty and a CVaR horizon safety margin for an established grasp~\cite{enweremRiskConstrainedBeliefSpaceOptimization2026a}. Belief-informed hybrid control combines joint-limited IK references with torque-limited impedance feedback under a parameter posterior and an expected target-set decrease constraint~\cite{enwerem2026beliefinformedhybrid}.

With a selected grasp and a collision-free arm path in hand, the remaining problem is to plan the contact forces alongside the motion. The operational-space formulation relates robot actuation to task-space motion and force dynamics~\cite{khatib1987}. Contact-implicit trajectory optimization jointly determines motion and contact forces through complementarity constraints without a prescribed mode ordering~\cite{posa2013contact}. For a prescribed contact schedule, including the object state in a whole-body controller couples robot motion and contact forces through the object dynamics~\cite{sleiman2021unified}. In the contact-constrained trajectory optimization of \dexreach{}, the schedule specifies when each selected hand contact and each table support is active. Given the schedule, the optimizer computes robot and object trajectories and contact forces subject to object dynamics, friction, and actuator-effort limits.

During physical execution, pre-grasp object displacements and moving workspace obstacles can invalidate an offline trajectory reference. Control barrier function (CBF) quadratic programs enforce real-time collision avoidance on articulated manipulators~\cite{ames2019cbf,singletary2022manipulation}, yet purely geometric barrier filters neglect transport orientation bounds and friction-cone wrench feasibility. For closed-loop execution, \dexreach{} reuses its full-chain kinematics, signed-distance collision spheres, and polyhedral task-wrench LP inside an online safety filter coupled with post-closure visuotactile grasp verification (\Cref{sec:runtime-safety}); a companion study~\cite{enweremTaskWrenchSafetyFilter2026} establishes the coupled control Lyapunov function (CLF) and CBF synthesis, shared-autonomy teleoperation experiments, and multi-embodiment reactive ablations.

\section{Problem Formulation}
\label{sec:problem}
We consider a fixed-base single- or multi-arm dexterous system manipulating one or more rigid objects in a workspace containing static support surfaces and obstacle set \(\mathcal O\subset\R^3\). Throughout this work, whole-body grasp planning denotes certifying end-effector contacts across the complete articulated chain from base or torso through fingers under kinematic reachability, full-chain contact Jacobians, gravity torques, actuator effort bounds, and obstacle clearance. Given object geometries, initial and reference object poses, and prescribed contact schedules, we synthesize certified grasps and contact-consistent trajectories offline and filter joint increments online under live sensing and moving obstacles \(\mathcal O_t\).

Let \(q=(q_a,q_h)\in\R^n\) denote the full configuration vector, partitioned into arm coordinates \(q_a\) and hand coordinates \(q_h\) across all active manipulators. Underactuated or mechanically coupled follower joints satisfy affine transmission relations \(q_f=k_fq_s+c_f\) driven by \(n_a\le n\) independent actuator coordinates, where \(q_s\) denotes the actuated source joint and \(k_f,c_f\in\R\) are fixed coupling constants.

For each candidate hand contact \(i\) at link-fixed material point \(\phi_i(q)\in\R^3\), the translational contact Jacobian \(J_i(q)=\partial\phi_i/\partial q\in\R^{3\times n}\) maps configuration velocities to world-frame contact velocities, while its transpose maps the world-frame force \(f_i\in\R^3\) applied by the hand onto the object into generalized joint efforts~\cite{murray1994,kerr1986}. Projecting configuration-space static balance \(\sum_i J_i(q)^\top f_i + \tau_{g,\mathrm{full}}(q)\) through the affine coupling Jacobian into the \(n_a\) driven coordinates yields the actuator effort vector \(\tau\in\R^{n_a}\) with projected gravity torque \(\tau_g(q)\in\R^{n_a}\). Each robot model specifies a nominal ready arm posture \(q_a^{\mathrm{ready}}\), open and closed hand preshapes, actuator torque bounds \(\lvert\tau_j\rvert\leq\tau_{\max,j}\) for \(j\in\{1,\dots,n_a\}\), and fingertip force caps \(\norm{f_i}\leq f_{\mathrm{cap},i}\) (with \(\tau_{\max,j}=\infty\) or \(f_{\mathrm{cap},i}=\infty\) whenever unspecified).

\begin{figure*}[t]
\centering
\resizebox{.98\linewidth}{!}{\input{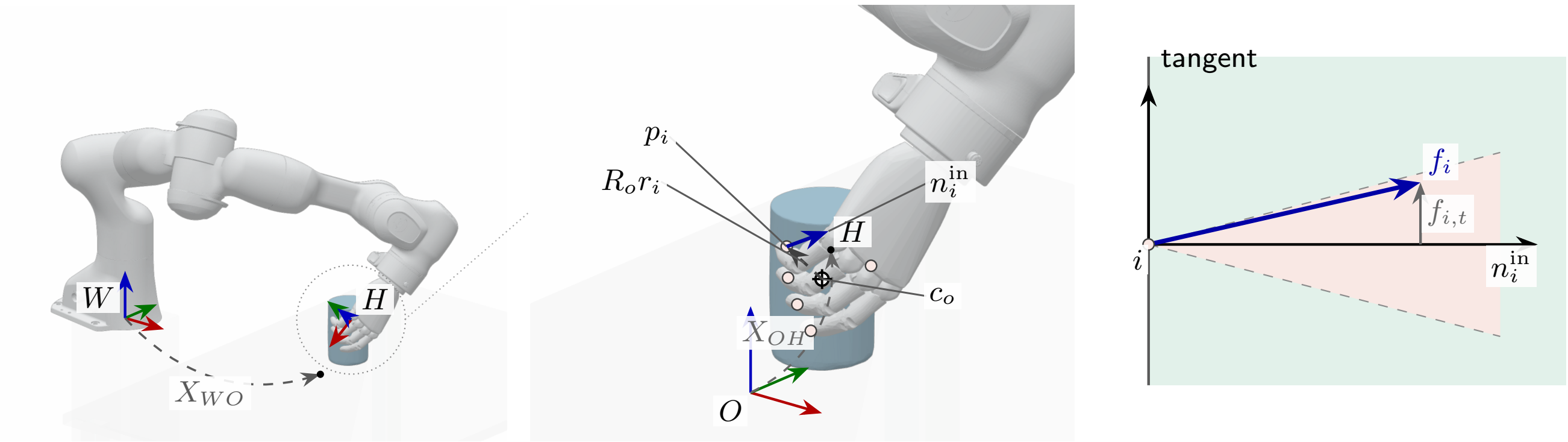}}
\caption{\textbf{Whole-Body Contact Frames and Friction-Cone Conventions.} (a) Reached manipulator configuration illustrating world frame \(W\), object pose \(X_{WO}\in\SE(3)\), and hand-grasp frame \(H\). (b) Object frame \(O\) at origin \(p_o=c_o-R_oc_o^{\mathrm{local}}\), center of mass \(c_o\), fixed grasp offset \(X_{OH}\) (\(X_{WH}=X_{WO}X_{OH}\)), contact points \(p_i\) with world-frame lever arms \(R_or_i=p_i-c_o\), and inward normal \(n_i^{\mathrm{in}}\). (c) Planar cross-section of the unilateral Coulomb cone \(\mathcal F_i\) along \(n_i^{\mathrm{in}}=-n_i^{\mathrm{out}}\), showing contact force \(f_i\) applied to the object (\(f_{i,n}\ge 0\), \(\norm{f_{i,t}}\le\mu f_{i,n}\)) against equal-and-opposite link reaction \(-f_i\).}
\label{fig:contact-frames}
\vspace{2pt}
\end{figure*}

Rigid transforms \(X_{AB}\in\SE(3)\) map coordinates from frame \(B\) to frame \(A\) among the world frame \(W\), object frame \(O\), and hand-grasp frame \(H\), with \(X_{WH}=X_{WO}X_{OH}\) (\Cref{fig:contact-frames}). Each rigid object \(o\) has mass \(m_o>0\), world-frame center of mass (COM) \(c_o\in\R^3\), rotation \(R_o\in\SO(3)\), body-frame inertia \(I_o^O\in\R^{3\times3}\) about \(c_o\), and full dynamic state \(x_o=(c_o,R_o,\dot c_o,\omega_o)\); with object-frame COM coordinates \(c_o^{\mathrm{local}}\in\R^3\), the origin of \(O\) lies at \(p_o=c_o-R_oc_o^{\mathrm{local}}\), defining \(X_{WO}=(R_o,p_o)\). A candidate grasp \(g=(q_g,\mathcal C_u,X_{OH})\) specifies a collision-free reached configuration \(q_g\), fixed relative pose \(X_{OH}\), and usable point contacts \(i\in\mathcal C_u\) with world position \(p_i=c_o+R_or_i\), body-frame COM offset \(r_i\in\R^3\), and inward object surface normal \(n_i^{\mathrm{in}}=-n_i^{\mathrm{out}}\). Under friction coefficient \(\mu>0\), each contact force \(f_i\) (in newtons, with Euclidean norm \(\norm{\cdot}\) and moments in newton-meters) lies in the unilateral Coulomb friction cone \(\mathcal F_i=\{f_i\in\R^3 : f_{i,n}\ge 0,\;\norm{f_{i,t}}\le \mu f_{i,n}\}\), where \(f_{i,n}=(n_i^{\mathrm{in}})^\top f_i\) and \(f_{i,t}=f_i-f_{i,n}n_i^{\mathrm{in}}\).

Under quasi-static object rotation, a prescribed translational acceleration \(a\in\R^3\) and external disturbance wrench \(w_{\mathrm{ext}}=(f_{\mathrm{ext}},\tau_{\mathrm{ext}})\) about \(c_o\) impose the world-frame required wrench \(w_W(a,w_{\mathrm{ext}})=(m_o(a+g_0e_z)-f_{\mathrm{ext}},-\tau_{\mathrm{ext}})\), where \(g_0=9.81\)~m/s\(^2\) and \(e_z\) points vertically upward. Rotating into \(O\) and normalizing moments by the characteristic lever arm \(L=\max\bigl(\max_{i\in\mathcal C_u}\norm{r_i},\,10^{-3}\text{ m}\bigr)\) yields the dimensionally homogeneous object-frame demand \(w(a,w_{\mathrm{ext}})=\bigl(R_o^\top(m_o(a+g_0e_z)-f_{\mathrm{ext}}),\,-L^{-1}R_o^\top\tau_{\mathrm{ext}}\bigr)\in\R^6\).

We approximate the task wrench space by a finite demand set \(\mathcal W_T=\{w(a,w_{\mathrm{ext}}):a\in\mathcal A,\,w_{\mathrm{ext}}\in\mathcal E\}\). Nominal relocation samples \(\mathcal A=\{0\}\cup\{\pm a_{\max}e_x,\pm a_{\max}e_y,\pm a_{\max}e_z\}\) along the world axes with \(a_{\max}=2\)~m/s\(^2\) and \(\mathcal E=\{0\}\), yielding \(\lvert\mathcal W_T\rvert=7\) wrench demands. Defining signed robot--workspace clearance \(d(q,\mathcal O)\) and minimum wrench-scale capacity \(\lambda_T(q,\mathcal W_T)\) (\Cref{sec:capacity}), \Cref{prob:dexreach} formalizes the three coupled synthesis and control problems.

\begin{problem}[Whole-Body Grasp Synthesis, Trajectory Optimization, and Online Safety Filtering]
\label{prob:dexreach}
Given an arm--hand system with configuration \(q=(q_a,q_h)\in\R^n\), affine joint-coupling maps, actuator bounds \((\tau_{\max},f_{\mathrm{cap}})\), static support surfaces and workspace obstacles \(\mathcal O\subset\R^3\), and rigid objects \(\{o\}\) with initial poses \(X_{WO}(0)\), masses \(m_o\), body-frame inertias \(I_o^O\), and friction coefficient \(\mu\):
\begin{list}{\arabic{enumi})}{\usecounter{enumi}\setlength{\leftmargin}{1.35em}\setlength{\labelwidth}{1.1em}\setlength{\labelsep}{0.25em}\setlength{\itemsep}{1.5pt}\setlength{\topsep}{2pt}\setlength{\parsep}{0pt}}
  \item \textbf{Whole-Body Grasp and Transfer Synthesis}: Given a task-wrench demand set \(\mathcal W_T\) and reference object pose trajectory \(X_{WO}^{\mathrm{ref}}(t)\), compute a reached grasp \(g=(q_g,\mathcal C_u,X_{OH})\) and reference trajectory \(q^{\mathrm{ref}}(t)\) satisfying obstacle clearance \(d(q^{\mathrm{ref}}(t),\mathcal O)>0\), reached-posture wrench capacity \(\lambda_T(q_g,\mathcal W_T)\ge 1\), and minimum checked path capacity \(\lambda_{\mathrm{path}}\ge 1\) across acquisition, transport, placement, release, and withdrawal.
  \item \textbf{Contact-Constrained Trajectory Optimization}: Given a prescribed contact-mode schedule \(\sigma(t)\) over hand contacts and support surfaces, compute optimal joint, object-state, and contact-force trajectories \((q^*(t),\{x_o^*(t)\},\{f_i^*(t)\})\) satisfying Newton--Euler rigid-body dynamics, active contact kinematics, unilateral Coulomb cones \(f_i^*(t)\in\mathcal F_i\), actuator torque bounds \(\lvert\tau(t)\rvert\le\tau_{\max}\), and inter-arm separation.
  \item \textbf{Online Safety Filtering and Grasp Verification}: At each control period \(\Delta t\), verify post-closure visuotactile object acquisition before lift and map a nominal joint increment and live sensed obstacles \(\mathcal O_t\) into a hardware-admissible increment \(\Delta q_{\mathrm{safe}}\in[\ell_{\mathrm{hw}},u_{\mathrm{hw}}]\) enforcing barrier clearances \(h_k(q_t+\Delta q_{\mathrm{safe}},t+\Delta t)\ge m_k\) with margins \(m_k>0\), task-axis tilt bound \(\theta(q_t+\Delta q_{\mathrm{safe}})\le\theta_{\max}\), and dynamic wrench capacity \(\lambda\ge\lambda_{\mathrm{safe}}=1\).
\end{list}
\end{problem}
\Cref{sec:planning,sec:execution,sec:runtime-safety} solve subproblems~1--3 sequentially through two-stage grasp synthesis and simulation-verified transfer ranking (\Cref{sec:planning}), banded GPU Gauss--Newton contact optimization (\Cref{sec:execution}), and online task-wrench safety filtering with visuotactile acquisition verification (\Cref{sec:runtime-safety}).

\section{Whole-Body Grasp Certification and Trajectory Selection}
\label{sec:planning}
Evaluating arm inverse kinematics across thousands of raw surface proposals is intractable when most hand poses fail geometric closure or static wrench balance, yet floating-hand screening alone cannot certify full-chain torque feasibility at the configuration the arm reaches. To amortize inverse kinematics while guaranteeing whole-body actuation validity, \Cref{alg:autograsp} decomposes grasp certification into two stages. Hand-level screening holds the arm at its nominal ready posture \(q_a^{\mathrm{ready}}\), simulates coupled-actuator finger closure at each candidate pose (\Cref{sec:closure}), and solves the actuation-limited task-wrench LP (\Cref{sec:capacity}) so only load-capable proposals advance to batched arm IK (\Cref{sec:selection}). Reached-posture certification then re-closes the hand from the solved arm configuration \(q_a\), recomputes load-bearing contacts and full-chain contact Jacobians under the reached gravity torque \(\tau_g(q_g)\), and evaluates worst-case wrench capacity \(\lambda_T\) and friction margin \(\mathrm{FM}\).

\Cref{alg:autograsp} summarizes two-stage certification and trajectory-verified selection over surface proposals \(\mathcal P\) and certified grasps \(\mathcal G\) (\Cref{tab:alg-params} lists numerical discretization and stopping parameters). A candidate is task-feasible (\(\chi_{\mathrm{feas}}(g)=1\)) when every wrench-scale LP across \(\mathcal W_T\) converges with \(\lambda_T\ge 1\); converged candidates with \(\lambda_{\mathrm{floor}}\le\lambda_T<1\) (\(\lambda_{\mathrm{floor}}=0.6\)) are retained only as fallbacks (\(\chi_{\mathrm{feas}}=0\), \(\mathrm{FM}=-\infty\)) ranked strictly below all task-feasible grasps. Signed clearance \(d(q,\mathcal O)\) separates the robot from workspace obstacles \(\mathcal O\) (including \(o\) during open-hand IK), and \(d_{\mathrm{support}}\) measures minimum open-hand elevation above the support plane. Proposals are drawn in deterministic seed rounds \(s_r\) derived from \(s_0\), terminating once sufficient task-feasible candidates accumulate (\Cref{tab:alg-params}).

\begin{algorithm}[t]
\caption{Whole-Body Grasp Certification and Trajectory-Verified Selection}
\label{alg:autograsp}
\begin{algorithmic}[1]
\Require \(o,\;X_{WO},\;\mathcal W_T,\;\mu,\;\tau_{\max},\;f_{\mathrm{cap}},\;q_a^{\mathrm{ready}},\;s_0\)
\Ensure ordered \(\{(g,q^{\mathrm{ref}}(t)):g\in\mathcal G\}\) under \(\mathcal R(g)\)
\State \(\mathcal G\leftarrow\varnothing\)
\For{rounds \(r=0,1,\dots\) until the stopping rule holds}
    \State \(\mathcal P\leftarrow\textsc{Propose}(o,X_{WO},s_r)\)
    \State \(\mathcal P\leftarrow\{X_{OH}\in\mathcal P:d_{\mathrm{support}}(X_{OH})>0\;\land\;\textsc{SweepClear}(X_{OH})\}\)
    \ForAll{\(X_{OH}\in\mathcal P\)}
        \State \((q_h,\mathcal C_u)\leftarrow\textsc{Close}(q_a^{\mathrm{ready}},X_{OH},o)\);\; \(\tau_{g,0}\leftarrow\tau_g(q_a^{\mathrm{ready}},q_h)\)
        \State \(\lambda_T\leftarrow\textsc{Capacity}(\mathcal C_u,\mathcal W_T,\tau_{\max},f_{\mathrm{cap}},\tau_{g,0})\)
        \If{\(\lambda_T<\lambda_{\mathrm{floor}}\)} \textbf{continue}
        \EndIf
        \State \(q_a\leftarrow\textsc{IK}(X_{WO}X_{OH})\)
        \If{\(q_a=\varnothing\) or \(d(q_a,\mathcal O)\leq0\)} \textbf{continue}
        \EndIf
        \State \((q_h,\mathcal C_u)\leftarrow\textsc{Close}(q_a,X_{OH},o)\);\quad \(q_g\leftarrow(q_a,q_h)\)
        \State \(\lambda_T\leftarrow\textsc{Capacity}(\mathcal C_u,\mathcal W_T,\tau_{\max},f_{\mathrm{cap}},\tau_g(q_g))\)
        \If{\(\lambda_T<\lambda_{\mathrm{floor}}\)} \textbf{continue}
        \EndIf
        \State \(\mathcal G\leftarrow\mathcal G\cup\{g\}\)
    \EndFor
\EndFor
\State \(\mathrm{FM}(g)\leftarrow1-\mu_{\mathrm{req}}(g)/\mu\) for top task-feasible \(g\in\mathcal G\) by \(\lambda_T\)
\State \((q^{\mathrm{ref}}(t),\pi_{\mathrm{traj}}(g))\leftarrow\textsc{PlanTransfer}(g)\) for \(g\in\mathcal G\) ordered by \((\chi_{\mathrm{feas}},\mathrm{FM})\)
\State \(\pi_{\mathrm{roll}}(g)\leftarrow\textsc{PerturbedRollouts}(g,q^{\mathrm{ref}})\) for planned \(g\) (\(\pi_{\mathrm{traj}}=2\))
\State Sort \(\mathcal G\) lexicographically by \(\mathcal R(g)=(\pi_{\mathrm{traj}},\pi_{\mathrm{roll}},\chi_{\mathrm{feas}},\mathrm{FM})\)
\State \Return \(\{(g,\,q^{\mathrm{ref}}(t)):g\in\mathcal G\}\)
\end{algorithmic}
\end{algorithm}

\subsection{Surface Proposals and Coupled-Actuator Closure}
\label{sec:closure}
To align finger closing arcs with opposing object geometry, candidate hand poses are generated from oriented surface points on \(o\). At each sampled point with outward normal \(n_s\), the hand approach axis aligns with \(-n_s\) across discrete wrist-roll angles paired with the embodiment's open preshape and thumb abduction, discarding steep upward approaches from below the support plane (\Cref{tab:alg-params}). Ray-cast translation along \(-n_s\) locates initial surface proximity, from which discrete standoff backoffs along \(n_s\) are retained whenever the open hand clears the support surface and its rigid open-to-closed sweep intersects the object boundary.

At fixed arm posture, batched actuator-space closure advances independent source coordinates \(q_s\) toward the closed preshape while maintaining affine follower couplings \(q_f=k_fq_s+c_f\). Signed-distance queries over dense link-surface samples detect object, table, and self-contact, refined by bisection to enforce sub-millimeter stopping tolerance and cap penetration at 1~mm (\Cref{tab:alg-params}). Contact on an articulated link freezes its proximal drives while distal independent joints continue closing; contact on any link of a mechanically coupled finger freezes its shared source actuator, and incipient self-penetration freezes both participating links.

From the terminal link proximities, contact filtering extracts the load-bearing subset \(\mathcal C_u\) by retaining links with positive inward-normal closing velocity (pressing contacts) alongside stationary palm or proximal links capable of bracing opposing finger loads, while excluding contacts whose friction cones admit no positive vertical force component. The resulting contacts \(\mathcal C_u\) and their host links enter both actuation-wrench certification (\Cref{sec:capacity}) and contact-constrained trajectory optimization (\Cref{sec:execution}).

\subsection{Polyhedral Force Closure and Actuation-Wrench Capacity}
\label{sec:capacity}
To certify wrench feasibility under linear actuator effort bounds, we inner-approximate each unilateral Coulomb cone \(\mathcal F_i\) by an \(n_e\)-sided polyhedral cone (\(n_e=8\)) with edge generators \(e_{ie}=n_i^{\mathrm{in}}+\mu(\cos\theta_e t_{i,1}+\sin\theta_e t_{i,2})\) for \(\theta_e=2\pi e/n_e\), \(e\in\{0,\dots,n_e-1\}\), and orthonormal tangents \(t_{i,1},t_{i,2}\)~\cite{rimon2019}. Each usable contact exerts \(f_i=\sum_e\alpha_{ie}e_{ie}\) with \(\alpha_{ie}\ge 0\). Stacking forces \(f_i\) and length-normalized moments \((r_i\times f_i)/L\) forms the grasp wrench matrix \(W(q)\). Solving the min-weight LP~\cite{frogger} \(l^*=\max_{\alpha,l} l\) subject to \(W\alpha=0\), \(\mathbf 1^\top\alpha=1\), and \(\alpha\ge l\mathbf 1\) certifies positively spanning wrenches whenever \(l^*>0\); centering \(W\) by the \(\alpha\)-weighted mean wrench forms \(W_c\), whose smallest singular value yields the Ferrari--Canny lower bound \(Q=l^*\sigma_{\min}(W_c)\)~\cite{ferrari1992}. Closure accepts candidates meeting the minimum contact count with \(Q>0\) and penetration at most 1~mm.

Force closure (\(Q>0\)) ignores gravitational joint loads and finite actuator ratings. For each prescribed task wrench \(w\in\mathcal W_T\), we therefore certify the maximum actuator-feasible wrench scale via the LP
\begin{equation}
\label{eq:capacity}
\begin{aligned}
\lambda^*(w)=\max_{\alpha\geq0,\,\lambda}\quad &\lambda\\
\text{subject to}\quad A_w\alpha&=\lambda w,\qquad 0\leq\lambda\leq\lambda_{\mathrm{cap}},\\
-\tau_{\max}&\leq D(q)\alpha+\tau_g(q)\leq\tau_{\max},\\
S\alpha&\leq f_{\mathrm{cap}},
\end{aligned}
\end{equation}
where \(\alpha\) stacks all cone-edge coefficients, \(A_w\) maps \(\alpha\) to the object-frame wrench, and \(D(q)\) rotates contact reactions into world coordinates and projects them through the full-chain contact Jacobians \(J_i(q)^\top\) and affine transmission map into the \(n_a\) driven coordinates alongside projected gravity torque \(\tau_g(q)\) and bounds \(\tau_{\max}\). Matrix \(S\) enforces fingertip force caps \(f_{\mathrm{cap}}\) with edge-norm entries \(\sqrt{1+\mu^2}\). Hand-level screening evaluates \eqref{eq:capacity} at \((q_a^{\mathrm{ready}},q_h)\); reached-posture certification re-evaluates \eqref{eq:capacity} at \(q_g=(q_a,q_h)\).

Worst-case task-wrench capacity across the demand set is \(\lambda_T(q,\mathcal W_T)=\min_{w\in\mathcal W_T}\lambda^*(w)\). Adding nonnegative slack variables \(\xi\) to the balance and effort constraints guarantees primal feasibility across batched GPU primal-dual interior-point solves~\cite{boyd2004} to a \(10^{-9}\) relative primal-dual gap tolerance (assigning \(\lambda^*(w)=0\) if \(\mathbf 1^\top\xi>10^{-6}\), with CPU simplex/interior-point fallback in HiGHS~\cite{highs} for unconverged instances; \Cref{tab:alg-params}). For task-feasible grasps (\(\lambda_T\ge 1\)), bisection over \(\mu'\in[0,\mu]\) locates the minimum required friction \(\mu_{\mathrm{req}}=\min\{\mu'\in[0,\mu]:\lambda_T(\mu')\ge 1\}\), defining the normalized friction margin \(\mathrm{FM}=1-\mu_{\mathrm{req}}/\mu\in[0,1]\).

\subsection{Posture Selection and Multi-Phase Transfer Generation}
\label{sec:selection}
Proposals surviving hand-level screening enter batched collision-free arm IK~\cite{curobo,curobov2} with fingers open (\(d(q_a,\mathcal O)>0\)), selecting among collision-free solutions the minimizer of
\begin{equation}
\label{eq:ik-posture}
C(q_a)=\sum_{j=1}^{n_{\mathrm{arm}}} k_j(q_j-\bar q_j)^2+\gamma_{\mathrm{lim}}\,\mathbb{I}\bigl[\min_j\delta_j(q_a)\le\delta_{\mathrm{lim}}\bigr],
\end{equation}
where \(k_j\) weights deviation from ready coordinates \(\bar q_j=(q_a^{\mathrm{ready}})_j\) and \(\gamma_{\mathrm{lim}}\) penalizes normalized joint-limit clearance \(\delta_j(q_a)=\min(q_j-q_{j,\min},q_{j,\max}-q_j)/\Delta q_j\) below \(\delta_{\mathrm{lim}}\) across joint span \(\Delta q_j=q_{j,\max}-q_{j,\min}\) (\Cref{tab:alg-params}). Selected configurations advance to reached-posture re-closure and wrench certification.

\begin{figure*}[t]
\centering
\resizebox{\linewidth}{!}{\input{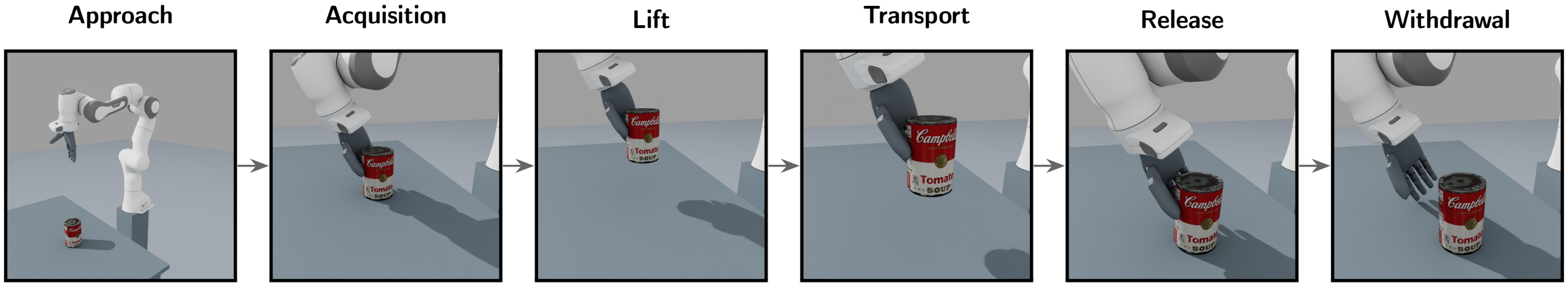}}
\caption{\textbf{Multi-Phase Whole-Body Transfer Trajectory.} Keyframes on Franka--Ability transferring YCB \texttt{tomato\_soup\_can} across approach, grasp acquisition, vertical lift, horizontal transport, placement release, and post-release withdrawal.}
\label{fig:motion-sequence}
\end{figure*}

Multi-phase transfer trajectories \(q^{\mathrm{ref}}(t)\) are synthesized backward from \(q_g\) (\Cref{fig:motion-sequence}). Holding \(q_a\) fixed, the hand opens to the widest collision-free fractional interpolation between \(q_h^{\mathrm{open}}\) and \(q_h^{\mathrm{grasp}}\), and the wrist retracts 0.10~m along a straight Cartesian segment (testing nominal and upward/baseward fallback axes) to establish a pregrasp configuration. Joint-space interpolation or collision-free trajectory optimization~\cite{curobo,curobov2} against the object signed-distance field and convex hull connects \(q_a^{\mathrm{ready}}\) to the pregrasp. Forward execution concatenates approach, pregrasp-to-grasp insertion, finger closure, a 0.10~m vertical lift, transport, placement descent, release 3~mm above the support plane, and collision-checked withdrawal (\Cref{tab:alg-params}). Cartesian segments track 5~mm damped differential-IK steps, switching to pose-constrained trajectory optimization whenever step norms exceed \(0.2\)~rad, and enforce 1~mm clearance across support surfaces, self-collision, and pre-capture links.

\subsection{Trajectory-Verified Lexicographic Grasp Selection}
\label{sec:ranking}
Static wrench capacity at \(q_g\) guarantees neither the existence of a collision-free full-transfer path nor object retention when contact friction, object mass, and initial pose deviate from nominal planning values. \dexreach{} therefore ranks certified grasps over the complete transfer and perturbed forward-dynamics rollouts (trajectory-verified ranking).

Candidates in \(\mathcal G\) are visited in decreasing order of \((\chi_{\mathrm{feas}},\mathrm{FM})\) to synthesize complete approach-through-withdrawal trajectories (\Cref{sec:selection}), assigning trajectory tier \(\pi_{\mathrm{traj}}(g)=2\) on full transfer feasibility, \(1\) if untried after the planning budget is met (\Cref{tab:alg-params}), and \(0\) on motion failure. Each trajectory-feasible candidate (\(\pi_{\mathrm{traj}}=2\)) then undergoes \(M=4\) perturbed forward-dynamics transport rollouts seeded deterministically from \(s_0\), sampling friction uniformly over \([0.6,1.0]\mu\), object mass over \([1.0,1.5]m_o\), and planar initial-pose offsets within 5~mm and \(5^\circ\). Rollout survival \(\pi_{\mathrm{roll}}(g)\in\{0,\tfrac{1}{M},\dots,1\}\) records the fraction of rollouts retaining the object through a 0.3~s post-transport dwell (independent of downstream test perturbations).

Verified candidates are ordered lexicographically by the four-tuple
\begin{equation}
\label{eq:lex-rank}
\mathcal R(g)=\bigl(\pi_{\mathrm{traj}}(g),\;\pi_{\mathrm{roll}}(g),\;\chi_{\mathrm{feas}}(g),\;\mathrm{FM}(g)\bigr),
\end{equation}
prioritizing complete collision-free transfer feasibility first, perturbed dynamic retention second, nominal actuation-wrench certification third, and worst-case friction margin fourth (realized numerically via a strictly monotone bounded scalarization \(\kappa(g)\); \Cref{tab:alg-params}). Three controlled ablations isolate individual components of \(\mathcal R(g)\) during evaluation (\Cref{sec:matched-protocol,sec:single-results,sec:ten-rollout-protocol}): \emph{static-capacity ranking} orders \(\mathcal G\) solely by \(\lambda_T(q_g,\mathcal W_T)\); \emph{friction-margin ranking} orders \(\mathcal G\) solely by \(\mathrm{FM}(g)\); and \emph{simulated-transfer reranking} evaluates up to 100 capacity-ordered candidates across eight perturbed full-transfer rollouts, ordering by withdrawal completion rate with \(\lambda_T\) breaking ties.

\subsection{Path-Certified Object Waypoint Tracking}
\label{sec:waypoints}
Prescribed intermediate or terminal object orientations constrain the hand trajectory to the \(\SE(3)\) pose manifold
\begin{equation}
\label{eq:fixed-grasp}
X_{WH}^{\mathrm{ref}}(t)=X_{WO}^{\mathrm{ref}}(t)X_{OH},
\end{equation}
while finger configuration \(q_h\) and object-frame contacts remain invariant. Unless the terminal waypoint specifies an approach hover, transit ends at elevation \(\max(h_{\mathrm{lift}},h_{\mathrm{rel}}+0.01~\mathrm{m})\) above placement for lift height \(h_{\mathrm{lift}}\) and release height \(h_{\mathrm{rel}}\). Consecutive waypoints are interpolated along shortest \(\SO(3)\) geodesics (\(\le 0.025\)~rad steps) within 2~mm and 0.01~rad pose tolerance via damped differential IK or pose-constrained trajectory optimization (\Cref{tab:alg-params}). Because gravitational and inertial wrench projections rotate with both arm and object posture during transit, \eqref{eq:capacity} is evaluated across all waypoint endpoints, placement hover, and release, accepting \(q^{\mathrm{ref}}(t)\) only when path-wide capacity \(\lambda_{\mathrm{path}}=\min_k\lambda_k\) satisfies \(\lambda_{\mathrm{path}}\ge 1\).

\subsection{Receptacle and Goal-Pose Clearance Filtering}
\label{sec:placement}
A grasp collision-free at acquisition can still collide with receptacle walls or previously placed objects at the destination. Prior to transfer motion generation, goal-pose filtering rigidly transforms palm and finger collision spheres by \(X_{WO}^{\mathrm{goal}}X_{OH}\) and discards candidates whose \(h_{\mathrm{clr}}\)-inflated spheres penetrate workspace or receptacle geometry above 0.1~mm. Inside bounded containers (\Cref{sec:robotwin}), the filter scans release elevations \(z_{\mathrm{rel}}\in[2,100]\)~mm above the receptacle floor across top-ranked candidates (\Cref{tab:alg-params}), retaining the lowest \(z_{\mathrm{rel}}\) admitting both inflated sphere clearance and collision-free arm IK at release and a 50~mm rim hover before running path-certified transfer generation.

\subsection{Free-Posture Coupled Arm--Hand Motion Generation}
\label{sec:coupled}
Locking finger joints during arm transit over-constrains the distal swept volume in tight passages. Between prescribed full-body boundary configurations \(q_{\mathrm{start}},q_{\mathrm{goal}}\in\R^n\), our coupled arm--hand motion generator optimizes \(q(t)=(q_a(t),q_h(t))\) jointly with intermediate finger posture free within joint bounds. To capture phalanx geometry accurately as hand shape varies, distal link spheres are refined offline via greedy set cover over 6~mm convex-hull surface samples (\Cref{tab:alg-params}).

To traverse narrow passages where straight configuration-space lines collide, batched B-spline trajectory optimization~\cite{curobo,curobov2} runs from structured multi-schedule seeds pairing linear and staged proximal/distal arm interpolations with five hand-preshape timing profiles (linear, early, late, and mid-horizon holds; \Cref{tab:alg-params}). Whenever the initial optimization round yields no collision-free path, batched bidirectional RRT~\cite{kuffner2000} generates palm-cleared arm paths paired with the five hand schedules to warm-start a second B-spline batch alongside full-configuration RRT search and randomized multi-round restarts within the planning budget. Candidate paths are resampled at \(\le 0.01\)~rad per joint, verified against dense 6~mm visual-and-collision convex hulls for environment and non-adjacent self-clearance, and pruned via greedy shortcutting.

\subsection{Distributed-Pad Modeling for Parallel-Jaw Grippers}
\label{sec:parallel-jaw}
Planar parallel-jaw pads resist torsional moments through distributed surface traction that a single point contact per finger under-represents. We partition each inner pad into a \(2\times 2\) principal-axis grid, assigning an independent Coulomb cone to the farthest opposing-normal contact sample within each contacting cell. Proposals draw antipodal planar patch pairs within jaw aperture \(w_{\max}\) across discrete approach angles, polarities, and insertion depths (\Cref{tab:alg-params}). Certified parallel-jaw candidates are ordered directly by pad-contact geometry and center-of-mass overhang:
\begin{equation}
\label{eq:jaw-score}
\kappa_{\mathrm{jaw}}=c_{\mathrm{pad}}\,c_{\mathrm{align}}\,\exp(-\ell/30~\mathrm{mm})\,c_{\mathrm{hang}}+10^{-3}\tanh(\mathrm{FM}),
\end{equation}
where \(c_{\mathrm{pad}}\) is the minimum contacting cell fraction across both pads, \(c_{\mathrm{align}}\) is mean normal alignment with the closing axis, \(\ell\) is horizontal COM offset from the closing line, and \(c_{\mathrm{hang}}=\operatorname{clamp}(\tfrac12+h/20~\mathrm{mm},0,1)\) penalizes closing-line elevation \(h\) below \(c_o\).

\subsection{Decoupled Floating-Hand Baseline}
\label{sec:baselines}
To isolate posture-coupled certification and trajectory-verified selection (\Cref{sec:matched-protocol,sec:checked-pool}), a decoupled baseline executes lines~3--11 of \Cref{alg:autograsp} through open-hand arm IK while omitting reached-posture re-closure, full-chain wrench re-evaluation, transfer motion screening, and perturbed rollouts, ranking IK-reachable candidates directly by floating-hand capacity \(\lambda_T(q_a^{\mathrm{ready}},q_h)\).

\section{Contact-Constrained Trajectory Optimization and Online Safety Filtering}
\label{sec:execution}
Kinematic reference tracking regulates contact preload only indirectly by commanding joint-position offsets into effort-saturated PD drives (\Cref{sec:squeeze}). Under high transport accelerations or concurrent bimanual motion, we co-optimize whole-body configurations, rigid-body object trajectories, and unilateral contact forces across a prescribed mode schedule \(\sigma(t)\) spanning insertion through placement hold (\Cref{sec:executor,sec:solver}), tracked via impedance feedforward (\Cref{sec:feedback,sec:dual-schedule}). During physical execution, the same kinematic, collision, and wrench-LP primitives drive visuotactile acquisition verification and online safety filtering (\Cref{sec:runtime-safety}).

\subsection{Static Grasp-Force Optimization}
\label{sec:squeeze}
A solution of \eqref{eq:capacity} maximizes the supported wrench scale while leaving individual contact loads free, which can assign zero normal force to redundant contacts. To establish a distributed preload, we maximize the minimum normal force supporting the stationary object in world coordinates. With world-frame contact points \(p_i\), world-frame inward normals \(n_{i,W}^{\mathrm{in}}=R_o n_i^{\mathrm{in}}\), and coupled actuator-space material-point Jacobians \(J_i^{\mathrm a}(q)\), the static preload linear program is
\begin{equation}
\label{eq:balanced}
\begin{aligned}
t^*=\max_{f,t}\quad &t\\
\text{subject to}\quad \sum_{i\in\mathcal C_u}f_i&=m_og_0e_z,\\
\sum_{i\in\mathcal C_u}(p_i-c_o)\times f_i&=0,\\
f_i\in\mathcal K_i(\mu),\qquad (n_{i,W}^{\mathrm{in}})^\top f_i&\geq t,\\
\left|\sum_{i\in\mathcal C_u}(J_{i,j}^{\mathrm a})^{\top}f_i\right|&\leq\tfrac12\tau_{\max,j},\quad j\in\mathcal H,
\end{aligned}
\end{equation}
where \(\mathcal H\) indexes driven hand coordinates and the \(\tfrac12\tau_{\max,j}\) cap reserves headroom for a twofold preload gain (\(\gamma_g=2\)). Each cone \(\mathcal K_i(\mu)\) is an inscribed four-sided pyramid requiring \(u_i^{(m)\top}f_i\leq(\mu\cos\tfrac{\pi}{4})(n_{i,W}^{\mathrm{in}})^\top f_i\) across four unit tangents \(u_i^{(m)}\) (\(0.495\,(n_{i,W}^{\mathrm{in}})^\top f_i\) at \(\mu=0.7\)). A second linear program in HiGHS~\cite{highs} maximizes \(\sum_{i\in\mathcal C_u}(n_{i,W}^{\mathrm{in}})^\top f_i\) subject to \(t\geq0.99t^*\), yielding the static preload torque \(\tau_{\mathrm{sq}}=\sum_{i\in\mathcal C_u}(J_i^{\mathrm a})^\top f_i^*\). If \(t^*\leq0\), \(\tau_{\mathrm{sq}}\) falls back to \(\sum_{i\in\mathcal C_u}(J_i^{\mathrm a})^\top(f_i^n n_{i,W}^{\mathrm{in}})\) using the normal loads \(f_i^n\) from the limiting wrench of \eqref{eq:capacity}.

Under kinematic execution, effort-saturated joint PD drives apply contact preload through hand-reference offsets. Driven coordinate \(j\) uses stiffness \(k_{p,j}=\tau_{\max,j}/s_j\) (\(s_j=0.02\)~rad on arm joints, 0.2~rad on hand joints) and damping \(k_{d,j}=\zeta k_{p,j}\) (\(\zeta=0.1\)~s on arm joints, 0.05~s on hand joints). Fingertip force caps map to equivalent joint torque bounds \(\tau_{\max,j}=f_{\mathrm{cap},i}\norm{J_{i,\cdot j}}\) on the first associated finger link with \(\norm{J_{i,\cdot j}}>0.1\)~mm/rad. Hand joint offsets \(\Delta q_{\mathrm{sq},j}=\operatorname{clip}(\gamma_g\tau_{\mathrm{sq},j}/k_{p,j},-0.2,0.2)\)~rad (\(\gamma_g=2\), zero on arm joints) ramp in over 0.5~s, hold for 0.5~s, and persist through transport and placement; force-aware execution replaces \(\Delta q_{\mathrm{sq}}\) with optimized torque feedforward (\Cref{sec:feedback}).

\subsection{Object Dynamics and Contact Constraints}
\label{sec:executor}
A prescribed mode \(\sigma(t)\) specifies active hand contacts \(\mathcal C_o(\sigma)\) and support points \(\mathcal S_o(\sigma)\) for each object, with touchdown and release times for each contact. Every usable contact of the grasp enters the schedule with its robot link. All hand contacts of an object touch down together at the end of the closure, and their minimum normal force ramps up over the preload phase. Table support sustains the object through the hold before lift and resumes after placement once the object is within 3~mm of its start height.

We model robot kinematics by \(\dot q=v\) with joint-velocity input \(v\), and collect each object's world-frame center-of-mass pose and spatial twist into \(x_o=(c_o,R_o,\dot c_o,\omega_o)\). Stacking active objects and candidate contacts forms the system state and control vectors
\begin{equation}
\label{eq:state-input}
x=\bigl(q,\{x_o\}_o\bigr),\qquad
u=\bigl(v,\{f_i\}_{i\in\cup_o(\mathcal C_o\cup\mathcal S_o)}\bigr).
\end{equation}
Discretizing the optimization horizon at \(\Delta t=0.1\)~s knots (every 6 cycles of the 60~Hz tracking controller; \Cref{sec:feedback}) treats knot configurations and object states as decision variables, approximates joint rates by finite differences, and clamps unscheduled contact forces to zero.

Object motion obeys Newton--Euler rigid-body dynamics,
\begin{equation}
\label{eq:object-dynamics}
\begin{aligned}
m_o(\ddot c_o-g)&=\sum_{i\in\mathcal C_o\cup\mathcal S_o}f_i,\\
I_o\dot\omega_o+\omega_o\times(I_o\omega_o)&=\sum_{i\in\mathcal C_o\cup\mathcal S_o}(R_or_i)\times f_i,
\end{aligned}
\end{equation}
with gravity \(g=-g_0e_z\), object-frame contact offset \(r_i\), world-frame inertia \(I_o=R_oI_o^OR_o^\top\), and rotation kinematics \(\dot R_o=[\omega_o]_\times R_o\). Contact forces \(f_i\) act on the object while equal and opposite reactions \(-f_i\) load the contacting robot links.

During active contact modes, hand material points move without slip relative to the object while active support contacts remain stationary:
\begin{equation}
\label{eq:contact-velocity}
\begin{aligned}
J_i(q)v&=\dot c_o+\omega_o\times R_or_i, &&i\in\mathcal C_o(\sigma),\\
\dot c_o+\omega_o\times R_or_s&=0, &&s\in\mathcal S_o(\sigma),
\end{aligned}
\end{equation}
transcribed between consecutive active knots by equating hand-point and object-point displacements for \(i\in\mathcal C_o(\sigma)\) and enforcing zero object-point displacement for \(s\in\mathcal S_o(\sigma)\).

Touchdown position matching establishes contact for the subsequent closed-contact condition. For hand material point \(\phi_i(q)\), touchdown time \(t_i\), and initial support-point height \(z_{s,0}=e_z^\top(c_o(0)+R_o(0)r_s)\), we impose
\begin{equation}
\label{eq:touchdown}
\begin{aligned}
\phi_i(q(t_i))&=c_o(t_i)+R_o(t_i)r_i,\\
e_z^\top(c_o+R_or_s)&=z_{s,0},\quad s\in\mathcal S_o(\sigma).
\end{aligned}
\end{equation}
By default, the support equality anchors the selected point to its initial height. Before hand-contact touchdown, object-frame outward normal \(n_i^{\mathrm{out}}\) defines the local non-penetration condition
\begin{equation}
\label{eq:precontact}
\bigl(\phi_i(q)-c_o-R_or_i\bigr)^\top R_on_i^{\mathrm{out}}\geq0,
\qquad t<t_i.
\end{equation}
Testbed and self-collision checks prevent unintended contacts elsewhere.

For normal and tangential force components \(f_{i,n}\) and \(f_{i,t}\), active contacts satisfy a smoothed friction cone. Active hand contacts also maintain a prescribed normal-force floor:
\begin{equation}
\label{eq:friction}
\begin{aligned}
\mu_i f_{i,n}-\sqrt{\norm{f_{i,t}}^2+\epsilon^2}&\geq0,\\
f_{i,n}&\geq f_{\min,i}(t),\quad i\in\mathcal C_o(\sigma).
\end{aligned}
\end{equation}
Apex smoothing \(\epsilon=0.001\)~N makes \eqref{eq:friction} differentiable for Gauss--Newton optimization in place of the polyhedral cones of \Cref{sec:capacity}. Support contacts use friction 0.7, force components obey a 30~N bound, and the hand normal-force floor \(f_{\min,i}(t)\) ramps during closure to \(\max(t^*,0.3~\text{N})\) (using 0.3~N whenever \(t^*\leq0\)).

Let \(\mathcal C=\bigcup_o\mathcal C_o(\sigma)\) denote the scheduled hand-contact set. Evaluating recursive Newton--Euler inverse dynamics (RNEA)~\cite{featherstone2008} under external link reactions \(-f_i\) bounds actuator efforts by
\begin{equation}
\label{eq:torque}
\begin{aligned}
\tau&=\operatorname{RNEA}\bigl(q,\dot q,\ddot q,\{-f_i\}_{i\in\mathcal C}\bigr),\\
-\tau_{\max}&\leq\tau\leq\tau_{\max},
\end{aligned}
\end{equation}
mapped to driven coordinates via the embodiment's coupling matrix while table-support forces act solely on the objects. Quasi-static RNEA (default) sets \(\dot q=\ddot q=0\) to capture gravity and contact wrenches, whereas full RNEA includes finite-difference joint velocities and accelerations; object motion obeys full dynamic equations \eqref{eq:object-dynamics} under both models.

In bimanual tasks, knotwise separation inequalities couple the per-object trajectories through the minimum Euclidean distance \(d_{HH}(q)\) across opposing palm and fingertip link-origin pairs and the inter-object center-of-mass distance \(d_{OO}(c_1,c_2)\):
\begin{equation}
\label{eq:clearance}
\begin{aligned}
d_{HH}(q)&\geq d_{HH}^{\min},\\
d_{OO}(c_1,c_2)=\norm{c_1-c_2}&\geq d_{OO}^{\min},
\end{aligned}
\end{equation}
with defaults \(d_{HH}^{\min}=0.08\)~m and \(d_{OO}^{\min}=0.10\)~m.

Collecting all knot variables into \(z\in[\underline z,\overline z]\), where \([\underline z,\overline z]\) encodes joint-position and force box bounds, yields the constrained nonlinear least-squares program
\begin{equation}
\label{eq:objective}
\begin{aligned}
\min_{\underline z\leq z\leq\overline z}\quad J(z)&=\tfrac12\sum_k\norm{r_k(z)}^2,\\
\text{subject to}\quad a(z)&=0,\qquad b(z)\geq0.
\end{aligned}
\end{equation}
Stage residuals \(r_k(z)\) penalize object position (weight 400), object orientation (40), object and joint velocity (0.05), contact force (0.001), finite-difference joint acceleration smoothness (0.5), and nominal joint-reference deviation (1.0). Equality constraints \(a(z)\) stack initial conditions, multiple-shooting dynamics defects, and active contact/support kinematics; inequality constraints \(b(z)\) stack smoothed friction cones, normal-force floors, effort and joint-rate bounds, pre-touchdown non-penetration, and bimanual clearances \eqref{eq:clearance}.

\subsection{Paired-Knot Block-Tridiagonal GPU Solver}
\label{sec:solver}
Multiple-shooting transcription~\cite{bock1984} retains independent object states at every knot \(k\) and enforces finite-interval defects for \eqref{eq:object-dynamics} over \(\Delta t\). Linear and angular velocity defects satisfy \(m_o(\dot c_{o,k+1}-\dot c_{o,k})/\Delta t=\sum_i f_{i,k}+m_og\) and \(I_{o,k}(\omega_{o,k+1}-\omega_{o,k})/\Delta t=\sum_i(R_{o,k}r_i)\times f_{i,k}-\omega_{o,k}\times(I_{o,k}\omega_{o,k+1})\), treating the gyroscopic term linearly implicitly while advancing \(c_{o,k+1}=c_{o,k}+\dot c_{o,k+1}\Delta t\) and \(R_{o,k+1}=\exp([\omega_{o,k+1}\Delta t]_\times)R_{o,k}\). Characteristic force, moment, velocity, and effort scales normalize all constraint rows before forming the Powell--Hestenes--Rockafellar augmented Lagrangian~\cite{nocedal2006}
\begin{equation}
\label{eq:al}
\begin{aligned}
\mathcal L_\rho(z)=J(z)&+\nu^\top a(z)+\tfrac{\rho}{2}\norm{a(z)}^2\\
&+\tfrac{\norm{\max(0,\eta-\rho b(z))}^2-\norm{\eta}^2}{2\rho},
\end{aligned}
\end{equation}
with equality multipliers \(\nu\), nonnegative inequality multipliers \(\eta\ge 0\), and penalty \(\rho>0\) updated across outer iterations until scaled constraint violation falls below \(0.01\) (\Cref{tab:alg-params}).

Completing the square expresses \(\mathcal L_\rho(z)\), up to an additive multiplier constant, as \(\tfrac12\norm{r_\rho(z)}^2\). Each inner solve executes box-projected Levenberg--Marquardt Gauss--Newton steps~\cite{nocedal2006},
\begin{equation}
\label{eq:gn}
\bigl(\mathcal J^\top\mathcal J+\beta_{\mathrm{LM}} D_{\mathrm{LM}}\bigr)\Delta z
=-\mathcal J^\top r_\rho,
\end{equation}
with Jacobian \(\mathcal J=\partial r_\rho/\partial z\), diagonal scaling \(D_{\mathrm{LM}}\), and damping \(\beta_{\mathrm{LM}}>0\) (\Cref{tab:alg-params}). Active box-bound coordinates \(z_j\in\{\underline z_j,\overline z_j\}\) with outward-pointing gradients are clamped during the linear solve.

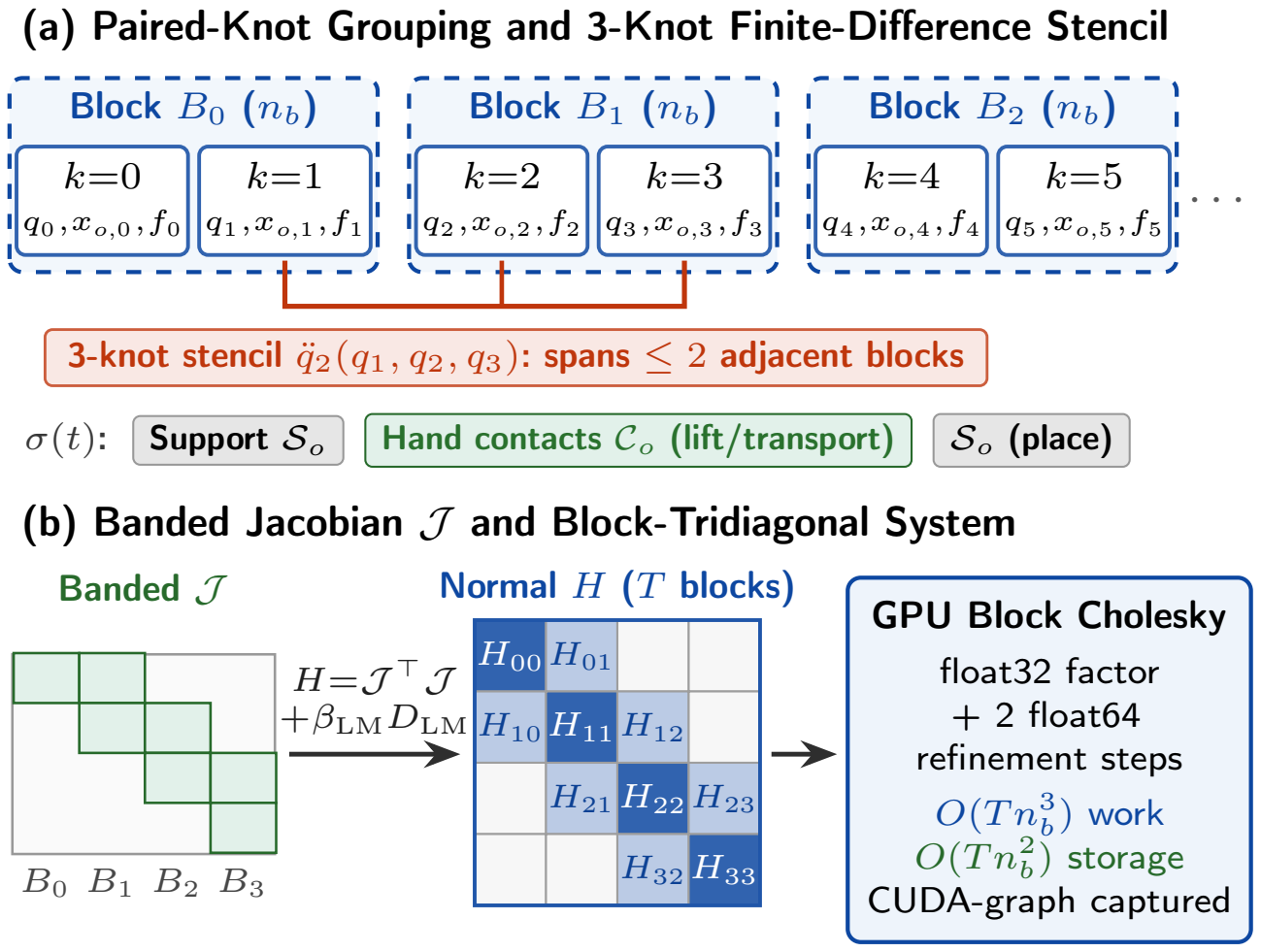
\begin{figure}[!t]
\centering
\resizebox{\linewidth}{!}{\begin{tikzpicture}[x=1cm,y=1cm,>=Stealth,font=\sffamily\fontsize{7.6}{8.8}\selectfont,
  knot/.style={draw=dexblue!85,line width=.75pt,rounded corners=1.8pt,fill=white,minimum width=1.16cm,minimum height=0.76cm,align=center,inner sep=1.0pt},
  blkbox/.style={draw=dexblue,line width=.82pt,dashed,rounded corners=2.6pt,fill=dexbluepale!75},
  schedbar/.style={rounded corners=1.4pt,inner xsep=3.2pt,inner ysep=1.8pt,font=\sffamily\fontsize{6.9}{7.8}\selectfont\bfseries},
  matcell/.style={draw=black!38,line width=.4pt,minimum width=0.50cm,minimum height=0.50cm,inner sep=0pt},
  diagcell/.style={matcell,fill=dexblue!85,text=white,font=\sffamily\fontsize{6.8}{7.4}\selectfont\bfseries},
  offcell/.style={matcell,fill=dexblue!28,text=dexblue!92!black,font=\sffamily\fontsize{6.6}{7.2}\selectfont\bfseries},
  zerocell/.style={matcell,fill=black!3},
  jcell/.style={draw=dexgreen!85!black,line width=.5pt,fill=oursmint,minimum width=0.46cm,minimum height=0.35cm,inner sep=0pt}
]
\path[use as bounding box] (-0.06,-0.08) rectangle (8.70,6.42);

\node[anchor=west,font=\sffamily\fontsize{8.3}{9.3}\selectfont\bfseries,text=black] at (-0.04,6.22)
  {(a) Paired-Knot Grouping and 3-Knot Finite-Difference Stencil};

\draw[blkbox] (0.00,4.52) rectangle (2.58,5.88);
\draw[blkbox] (2.80,4.52) rectangle (5.38,5.88);
\draw[blkbox] (5.60,4.52) rectangle (8.18,5.88);

\node[font=\sffamily\fontsize{7.5}{8.4}\selectfont\bfseries,text=dexblue] at (1.29,5.66) {Block \(B_0\) (\(n_b\))};
\node[font=\sffamily\fontsize{7.5}{8.4}\selectfont\bfseries,text=dexblue] at (4.09,5.66) {Block \(B_1\) (\(n_b\))};
\node[font=\sffamily\fontsize{7.5}{8.4}\selectfont\bfseries,text=dexblue] at (6.89,5.66) {Block \(B_2\) (\(n_b\))};

\node[knot] (k0) at (0.65,5.02) {\textbf{\(k{=}0\)}\\[-0.5pt]\fontsize{5.8}{6.6}\selectfont \(q_0,\!x_{o,0},\!f_0\)};
\node[knot] (k1) at (1.93,5.02) {\textbf{\(k{=}1\)}\\[-0.5pt]\fontsize{5.8}{6.6}\selectfont \(q_1,\!x_{o,1},\!f_1\)};
\node[knot] (k2) at (3.45,5.02) {\textbf{\(k{=}2\)}\\[-0.5pt]\fontsize{5.8}{6.6}\selectfont \(q_2,\!x_{o,2},\!f_2\)};
\node[knot] (k3) at (4.73,5.02) {\textbf{\(k{=}3\)}\\[-0.5pt]\fontsize{5.8}{6.6}\selectfont \(q_3,\!x_{o,3},\!f_3\)};
\node[knot] (k4) at (6.25,5.02) {\textbf{\(k{=}4\)}\\[-0.5pt]\fontsize{5.8}{6.6}\selectfont \(q_4,\!x_{o,4},\!f_4\)};
\node[knot] (k5) at (7.53,5.02) {\textbf{\(k{=}5\)}\\[-0.5pt]\fontsize{5.8}{6.6}\selectfont \(q_5,\!x_{o,5},\!f_5\)};
\node[font=\sffamily\fontsize{9.5}{10.5}\selectfont\bfseries,text=black!65] at (8.46,5.02) {\(\cdots\)};

\draw[dexred,line width=1.0pt] (1.93,4.60) -- (1.93,4.28) -- (4.73,4.28) -- (4.73,4.60);
\draw[dexred,line width=.9pt] (3.45,4.60) -- (3.45,4.28);
\node[fill=losssalmon,draw=dexred!80,line width=.55pt,rounded corners=1.5pt,inner xsep=4.5pt,inner ysep=2.0pt,
      font=\sffamily\fontsize{7.2}{8.2}\selectfont\bfseries,text=dexred] at (3.55,3.92)
  {3-knot stencil \(\ddot q_2(q_1,q_2,q_3)\): spans \(\le 2\) adjacent blocks};

\node[anchor=west,font=\sffamily\fontsize{7.2}{8.0}\selectfont\bfseries,text=black!78] at (-0.02,3.34) {\(\sigma(t)\):};
\node[schedbar,fill=black!10,draw=black!40,anchor=west] (sb1) at (0.86,3.34) {Support \(\mathcal S_o\)};
\node[schedbar,fill=oursmint,draw=dexgreen!85!black,text=dexgreen!90!black,anchor=west] (sb2) at ([xshift=0.14cm]sb1.east) {Hand contacts \(\mathcal C_o\) (lift/transport)};
\node[schedbar,fill=black!10,draw=black!40,anchor=west] (sb3) at ([xshift=0.14cm]sb2.east) {\(\mathcal S_o\) (place)};

\node[anchor=west,font=\sffamily\fontsize{8.3}{9.3}\selectfont\bfseries,text=black] at (-0.04,2.74)
  {(b) Banded Jacobian \(\mathcal J\) and Block-Tridiagonal System};

\node[font=\sffamily\fontsize{7.4}{8.2}\selectfont\bfseries,text=dexgreen!85!black] at (0.94,2.30) {Banded \(\mathcal J\)};
\begin{scope}[shift={(0.02,0.44)}]
  \draw[draw=black!40,fill=black!2,line width=.5pt] (0,0) rectangle (1.84,1.40);
  \node[jcell,anchor=south west] at (0.00,1.05) {};
  \node[jcell,anchor=south west] at (0.46,1.05) {};
  \node[jcell,anchor=south west] at (0.46,0.70) {};
  \node[jcell,anchor=south west] at (0.92,0.70) {};
  \node[jcell,anchor=south west] at (0.92,0.35) {};
  \node[jcell,anchor=south west] at (1.38,0.35) {};
  \node[jcell,anchor=south west] at (1.38,0.00) {};
  \node[font=\sffamily\fontsize{6.8}{7.4}\selectfont\bfseries,text=black!72] at (0.23,-0.20) {\(B_0\)};
  \node[font=\sffamily\fontsize{6.8}{7.4}\selectfont\bfseries,text=black!72] at (0.69,-0.20) {\(B_1\)};
  \node[font=\sffamily\fontsize{6.8}{7.4}\selectfont\bfseries,text=black!72] at (1.15,-0.20) {\(B_2\)};
  \node[font=\sffamily\fontsize{6.8}{7.4}\selectfont\bfseries,text=black!72] at (1.61,-0.20) {\(B_3\)};
\end{scope}

\draw[->,line width=.95pt,draw=black!82] (1.96,1.14) -- (3.16,1.14);
\node[font=\sffamily\fontsize{6.8}{7.8}\selectfont\bfseries,align=center,text=black!88] at (2.56,1.54) {\(H{=}\mathcal J^\top\mathcal J\)\\[-0.5pt]\(+\beta_{\mathrm{LM}}D_{\mathrm{LM}}\)};

\node[font=\sffamily\fontsize{7.4}{8.2}\selectfont\bfseries,text=dexblue] at (4.26,2.30) {Normal \(H\) (\(T\) blocks)};
\begin{scope}[shift={(3.26,0.08)}]
  \foreach \r in {0,1,2,3} {
    \foreach \c in {0,1,2,3} {
      \pgfmathtruncatemacro{\diff}{abs(\r-\c)}
      \pgfmathsetmacro{\xx}{\c*0.50+0.25}
      \pgfmathsetmacro{\yy}{(3-\r)*0.50+0.25}
      \ifnum\diff=0
        \node[diagcell] at (\xx,\yy) {\(H_{\r\r}\)};
      \else\ifnum\diff=1
        \node[offcell] at (\xx,\yy) {\(H_{\r\c}\)};
      \else
        \node[zerocell] at (\xx,\yy) {};
      \fi\fi
    }
  }
  \draw[draw=dexblue!92,line width=.75pt] (0,0) rectangle (2.00,2.00);
\end{scope}

\draw[->,line width=.95pt,draw=black!82] (5.34,1.14) -- (5.80,1.14);

\node[draw=dexblue,line width=.82pt,rounded corners=2.6pt,fill=dexbluepale,
      text width=2.58cm,align=center,inner xsep=3.5pt,inner ysep=4.5pt,anchor=west] at (5.86,1.10)
  {\textbf{\fontsize{7.6}{8.6}\selectfont GPU Block Cholesky}\\[2.5pt]
   \fontsize{7.2}{8.6}\selectfont
   float32 factor + 2 float64\\
   refinement steps\\[2.5pt]
   \textcolor{dexblue}{\textbf{\(O(T n_b^3)\)} work}\\
   \textcolor{dexgreen!85!black}{\textbf{\(O(T n_b^2)\)} storage}\\
   CUDA-graph captured};

\end{tikzpicture}}
\caption{\textbf{Paired-Knot Sparsity of the Contact-Aware Trajectory Solver.} (a) Grouping multiple-shooting knots into pairs \(B_0,B_1,\dots\) under contact schedule \(\sigma(t)\) confines the three-knot acceleration stencil \(\ddot q_k\) to two adjacent blocks. (b) Colored reverse-mode differentiation yields a two-block-wide banded Jacobian \(\mathcal J\) and a block-tridiagonal normal matrix \(H=\mathcal J^\top\mathcal J+\beta_{\mathrm{LM}}D_{\mathrm{LM}}\) factored in \(O(Tn_b^3)\) work.}
\label{fig:banded-solver}
\end{figure}

Because three-point finite-difference joint acceleration \(\ddot q_k\) couples three consecutive knots and no residual spans further, grouping consecutive knots into paired blocks \(B_0,\dots,B_{T-1}\) of fixed width \(n_b\) confines every residual to at most two adjacent blocks (\Cref{fig:banded-solver}). Colored reverse-mode differentiation~\cite{griewank2008} recovers the two-block-wide banded Jacobian directly without forming a dense horizon matrix. Solving the resulting block-tridiagonal normal system via GPU block Cholesky factorization (float32 factorization with two float64 iterative refinement steps captured inside CUDA graphs, reusing batched kinematics and differentiable RNEA~\cite{curobo,curobov2}) requires \(O(Tn_b^3)\) arithmetic work and \(O(Tn_b^2)\) storage while retaining all dynamics and contact equalities in \eqref{eq:al}.

\subsection{Feedforward and Initial-Pose Retargeting}
\label{sec:feedback}
When an observed or perturbed initial object pose departs from the nominal planning pose by a planar translation \(\Delta p_0\) and yaw \(\psi\) about world \(z\), initial-pose retargeting rigidly transforms each planned hand target \((p_t,R_t)\) via \(p'_t=R_z(\psi)(p_t-c_t)+c_t+\Delta p_0\) and \(R'_t=R_z(\psi)R_t\). Pivot \(c_t\) equals the nominal object origin \(p_o\) prior to closure and tracks the hand-transported object origin throughout lift, transport, shifted placement, release, and withdrawal. Joint-limited damped inverse kinematics tracks \((p'_t,R'_t)\) for up to 300 iterations while preserving the planned finger trajectory \(q_h^{\mathrm{ref}}(t)\) and static preload \(\tau_{\mathrm{sq}}\), flagging any step exceeding 1~mm translation error or 1~mrad local rotation error. When paired with contact-constrained trajectory optimization over \([t_{\mathrm{ins}},t_{\mathrm{place}}]\), the pose offset updates initial object state, contact geometry, support heights, and arm references prior to optimization, while withdrawal references are retargeted to the same offset.

Let the binary selection matrix \(\Pi_a\in\{0,1\}^{n_a\times n}\) extract the \(n_a\) independently driven coordinates from \(q\) while coupled followers obey \(q_f=k_f q_s+c_f\). Over \([t_{\mathrm{ins}},t_{\mathrm{place}}]\), force-aware execution commands effort-saturated joint impedance control with feedforward torque \(\tau^*\in\R^{n_a}\):
\begin{equation}
\label{eq:feedforward}
\tau_{\mathrm{cmd}}=\tau^*+K_p\Pi_a(q^*-q)+K_d\Pi_a(\dot q^*-\dot q),
\end{equation}
using diagonal gain matrices \(K_p,K_d\in\R^{n_a\times n_a}\) populated by \(k_{p,j},k_{d,j}\) from \Cref{sec:squeeze}. On gravity-compensated manipulators (and in simulated evaluations with link gravity compensated; \Cref{sec:protocol,tab:protocol-details}), subtracting unloaded gravity torques \(\tau_g(q^*)\) from \eqref{eq:torque} isolates contact-wrench feedforward under quasi-static RNEA and adds robot inertial and Coriolis efforts under full RNEA. During finger opening at release, terminal contact feedforward ramps linearly to zero before kinematic tracking resumes for withdrawal.

\subsection{Bimanual Dual-Object Scheduling}
\label{sec:dual-schedule}
Bimanual single-object-per-arm relocation coordinates workspace access through either serial or concurrent timing. Under serial scheduling, the right arm initiates approach only after the left arm completes withdrawal (\(t_{R,\mathrm{start}}\geq t_{L,\mathrm{end}}\)). Inactive joints hold their ready or terminal withdrawal posture, and right-arm planning treats both the stationary left arm and the placed first object as obstacles.

Concurrent scheduling aligns phase boundaries across approach, insertion, closure, lift, transport, placement, release, and withdrawal by linearly resampling each phase \(p\) of both per-arm trajectories to \(T_p=\max\bigl((n_p^L-1)\Delta t_L,(n_p^R-1)\Delta t_R\bigr)\) at step \(\Delta t=\min(\Delta t_L,\Delta t_R)\), for per-arm sample counts \(n_p^L,n_p^R\). When per-arm trajectories are synthesized independently to isolate scheduling and dynamic-coupling effects (\Cref{sec:pairs,sec:dual-results}), kinematic plans enforce no inter-arm separation. Multi-object contact-constrained trajectory optimization merges both arm--hand references into \(q\) and jointly optimizes all active object states, hand-contact forces, support forces, and inter-arm clearances \eqref{eq:clearance}.

\subsection{Visuotactile Grasp Verification and Online Safety Filtering}
\label{sec:runtime-safety}
During physical execution, unmodeled pre-closure object shifts and moving workspace obstacles require closed-loop verification before lift and at every control cycle \(\Delta t\). From post-closure wrist pose \((p_g,R_g)\) and nominal hand-frame object offset \(p_o^{\mathrm{loc}}\), the expected capture center is \(p_{\mathrm{pocket}}=p_g+R_g p_o^{\mathrm{loc}}\). Visuotactile grasp verification gates lift on a post-closure RGB-D object-position estimate \(p_o\) and peak baseline-subtracted responses \(r_f\) across \(n_f\) fingertip taxel arrays \(T_f\):
\begin{equation}
\label{eq:acq-gates}
\begin{aligned}
d_{xy} &= \norm{(p_o - p_{\mathrm{pocket}})_{xy}}_2 \le \delta_{xy},\\
r_f &= \max_{u,v}\max\bigl(T_f(u,v) - B_{0,f}(u,v),\, 0\bigr),
\end{aligned}
\end{equation}
where \(B_{0,f}\) is the per-taxel open-hand median baseline. Detections violating \(d_{xy}\le\delta_{xy}\) or lacking contact (\(\max_f r_f < \underline r\)) abort acquisition and reopen the fingers without an empty lift. Opposing thumb and finger contact (\(r_{\mathrm{thumb}}\ge\overline r\) and \(\max_{f\ne\mathrm{thumb}} r_f\ge\overline r\)) confirms acquisition and updates the horizontal object center to \(\tfrac12(p_{\mathrm{pocket}}+p_o)_{xy}\) (instantiated on the five \(12\times 6\) RealHand L6 arrays in \Cref{sec:hardware} with \(\delta_{xy}=85\)~mm, \(\underline r=4.5\), and \(\overline r=8.0\) taxel units).

Once acquisition is confirmed, the online safety filter reuses the embodiment kinematics, collision spheres, and polyhedral task-wrench LP \eqref{eq:capacity} at every cycle \(\Delta t\). Live obstacles \(\mathcal{O}_t=\mathcal{O}_{\mathrm{hard},t}\cup\mathcal{O}_{\mathrm{adv},t}\) are partitioned into hard collision barriers \(\mathcal{O}_{\mathrm{hard},t}\) (indexed by \(\mathcal{I}_{\mathrm{hard}}\)) and soft perimeter obstacles \(\mathcal{O}_{\mathrm{adv},t}\). Given state \(q_t=(q_{a,t},q_{h,t})\) and a nominal command, the filter computes a minimally modified arm increment \(\Delta q_{a,\mathrm{safe}}\) (with \(\Delta q=(\Delta q_{a,\mathrm{safe}},0)\)) inside the discrete-time safe set
\begin{equation}
\label{eq:safe-set}
\begin{aligned}
\mathcal{C}_{\mathrm{safe}}(t) = \bigl\{&\Delta q_a\in[\ell_{\mathrm{hw}},u_{\mathrm{hw}}] :\\
& h_k(q_t+\Delta q, t+\Delta t)\ge m_k\;\forall k\in\mathcal{I}_{\mathrm{hard}},\\
& \theta(q_t+\Delta q)\le\theta_{\max},\\
& \lambda\bigl(R_o(q_t+\Delta q), a_{\mathrm{dyn}}(\Delta q_a)\bigr)\ge\lambda_{\mathrm{safe}}\bigr\}.
\end{aligned}
\end{equation}
Box bounds \([\ell_{\mathrm{hw}},u_{\mathrm{hw}}]\) embed joint reserves, tracking-lead caps, and velocity limits prior to optimization so no post-solve clipping occurs. Here \(h_k\) and \(m_k\) denote signed link--obstacle distances and clearance margins, \(\theta(q_t+\Delta q)\) bounds object upright-tilt deviation within \(\theta_{\max}\) for orientation-constrained transport, and \(\lambda\ge\lambda_{\mathrm{safe}}=1\) certifies task-wrench feasibility under candidate orientation \(R_o(q_t+\Delta q)\) and step-induced object acceleration \(a_{\mathrm{dyn}}(\Delta q_a)\). Each cycle chains geodesic \(\SO(3)\) tilt-cone projection (\(\theta\le\theta_{\max}\)) with a coupled task-space Control Lyapunov Function--Control Barrier Function (CLF--CBF) quadratic program steering proximal links around moving obstacles within the grasp-frame null space. Batched 7-vertex task-wrench LPs \eqref{eq:capacity} then attenuate steps whenever \(\lambda<\lambda_{\mathrm{safe}}\) before continuous-arc swept-segment collision verification; complete derivations and cross-embodiment ablations appear in~\cite{enweremTaskWrenchSafetyFilter2026}.

\section{Experiments}
\label{sec:experiments}
We organize the evaluation around four scientific questions mapped to the comparison groups in \Cref{tab:exp-roadmap}: (i) how posture-coupled actuation-wrench certification and trajectory-verified selection affect end-to-end manipulation across embodiments; (ii) how the synthesis and free-posture coupled motion formulations compare against published grasp generators and arm--hand motion planners under shared physics validators; (iii) under which dynamic and bimanual coupling regimes paired-knot contact-aware trajectory optimization outperforms kinematic tracking; and (iv) how parallel solver scaling, depth-based 3D reconstruction, visuotactile acquisition verification, and online safety filtering perform across workstation GPUs and an 8~GB embedded module. Algorithm hyperparameters, embodiment registration, simulator metadata, and complementary evaluations appear in \Cref{app:protocol,app:complementary}; supplementary videos are available on the project website.

\begin{table*}[t]
\centering
\caption{Overview of Experimental Evaluations}
\label{tab:exp-roadmap}
\small
\setlength{\tabcolsep}{4pt}
\begin{tabularx}{\textwidth}{@{}>{\raggedright\arraybackslash}p{.20\textwidth}>{\raggedright\arraybackslash}p{.22\textwidth}Y>{\raggedright\arraybackslash}p{.19\textwidth}@{}}
\toprule
Evaluation Group & Assemblies Tested & Benchmark Cohort \& Comparator & Results\\
\midrule
Matched 177-object transfers & Franka--Ability, Franka--LEAP, xArm7--LEAP, A7--L6 left & 177 EGAD/YCB/DexGraspNet objects (1,593 transfers/robot) vs.\ decoupled floating-hand \& static-capacity ranking; 24-object decomposition & \Cref{fig:matched177-summary,fig:matched177-stills}, \Cref{tab:matched177,tab:checked-pool}\\
External grasp generators & xArm7--LEAP, Franka--LEAP, Kinova--Allegro, UR10e--Shadow & 24-object cohort vs.\ BODex \& FRoGGeR (plus 10-rollout perturbed protocol, GOTT lift settings, and xArm7--LEAP YCB breakdown in \Cref{app:complementary}) & \Cref{fig:external-comparisons,fig:baseline-stills}, \Cref{tab:grasp-generators}, \Cref{app:complementary}\\
External planners \& tasks & UR10e--ARX X5/Surge, UR10e--Shadow, Kinova--Allegro, dual Franka--Ability & GraspGen-X with cuRobo (Newton, 17 HOPE objects); CAMP (6 constrained tasks); Jacta cube turn; RoboTwin 2.0 Place Dual Shoes & \Cref{fig:external-comparisons,fig:arx-x5-isaac,fig:stills}, \Cref{tab:graspgenx,tab:camp}\\
Manipulation capabilities & Single-arm, dual Franka--Ability, A7--L6, G1--Dex3, Kinova--Allegro & Transit reorientation, dual-hand shared object, serial/concurrent pairs, key insertion, humanoid loaded hold, depth registration, 1,000-object sweep & \Cref{tab:capabilities,tab:key-insertion}, \Cref{fig:capability-stills,fig:key-insertion}, \Cref{sec:onboarding}\\
Force-aware execution & Franka--LEAP, xArm7--L6, Franka--Ability, dual A7--L6 & Perturbed single-arm transfers, transport acceleration sweep (2--8~m/s\(^2\)), dual-arm serial vs.\ concurrent contact-aware trajectory optimization & \Cref{sec:fixed-grasp}, \Cref{tab:single,tab:pose,tab:acceleration,tab:dual,tab:dual-perturbed,tab:repeated}, \Cref{fig:selection-summary,fig:acceleration-summary,fig:execution-summary}\\
Physical execution \& compute scaling & Dual A7--L6, xArm7--LEAP, Franka--LEAP & Depth 3D reconstruction, visuotactile grasp verification, closed-loop orientation-constrained manipulation around moving obstacles, and GPU/CPU scaling & \Cref{fig:teaser,fig:hardware-system,fig:hw-relocation,fig:compute-scaling}, \Cref{tab:hardware-validation,tab:orin-sensed,tab:device-repeat,tab:runtime}\\
\bottomrule
\end{tabularx}
\end{table*}

\subsection{Matched Transfer Protocol}
\label{sec:matched-protocol}
Every comparator shares a fixed 177-object benchmark, identical downstream trajectory execution, and a common NVIDIA Isaac Lab~\cite{isaaclab} validator so observed differences isolate grasp synthesis and selection. The benchmark comprises 49 EGAD shapes~\cite{morrison2020} (scaled so each largest oriented-box extent equals a 75~mm aperture and each smallest extent does not exceed 60~mm), 28 physical-scale YCB objects~\cite{calli2015}, and 100 DexGraspNet objects~\cite{dexgraspnet} stratified by class and dataset scale, with nominal mass equal to mesh volume times 500~kg/m\(^3\). Objects outside a hand's graspable range remain in the denominator as planning failures.

Across all studies, we evaluate twelve arm--hand embodiments spanning seven arm platforms (7-DoF Franka Panda, UFactory xArm7, Kinova Gen3, and RealHand A7; 6-DoF FAIRINO FR3 and Universal Robots UR10e; and the 10-DoF Unitree G1 waist-and-right-arm chain) and eight end-effectors (PSYONIC Ability Hand~\cite{akhtar2016ability}, 16-DoF LEAP Hand~\cite{shaw2023}, 11-joint / 6-actuated-DoF RealHand L6, 16-DoF Wonik Allegro Hand, 24-joint Shadow Hand with 18 planned coordinates on UR10e, ARX X5 parallel-jaw gripper, five-finger Surge Hand, and 7-DoF Unitree Dex3-1). On the 177-object benchmark, we test four assemblies: Franka--Ability, Franka--LEAP, xArm7--LEAP, and the A7--L6 left arm (right arm locked at ready posture), starting objects at \((0.5,0)\)~m in the root frame for the first three assemblies and at \((0.4915,0.0191)\)~m on the 0.7644~m tabletop datum for A7--L6, under a 200~mm horizontal transfer along world \(y\) at friction \(\mu=0.7\).

Planning ran across three independent seed initializations, scheduling the top three candidates per object and initialization (1,593 scheduled transfers per method and assembly; missing candidates remain in the denominator). Each scheduled transfer executed once at nominal friction and mass, counting as completed through withdrawal upon satisfying all placement, settling, and clearance gates of \Cref{tab:protocol-details}. We report object-paired completion differences (\%) with 95\% percentile bootstrap confidence intervals (CIs) over 10,000 object resamples~\cite{efron1979}.

Four controlled conditions separate posture-coupled generation from trajectory-verified selection. \dexreach{} certifies grasps at the reached arm posture (\Cref{sec:planning}) and orders them lexicographically by \(\mathcal R(g)\) (\Cref{sec:ranking}, using Isaac Lab for the four perturbed transport rollouts). Static-capacity ranking orders the identical posture-certified pool \(\mathcal G\) by \(\lambda_T(q_g,\mathcal W_T)\) alone. The decoupled baseline (\Cref{sec:baselines}) generates floating-hand grasps ranked by \(\lambda_T(q_a^{\mathrm{ready}},q_h)\), whereas the trajectory-verified floating-hand pool (\Cref{sec:checked-pool}) passes those floating-hand candidates through full transfer generation and four-rollout perturbed transport verification. All conditions shared identical meshes, seeds, validator tolerances, and pinned cuRobo kinematics~\cite{curobo} across RTX 4070, RTX 4090, and RTX 5090 GPUs.

\subsection{Transfers on the 177-Object Benchmark}
\label{sec:matched177}
\begin{figure*}[t]
\centering
\includegraphics[width=\linewidth]{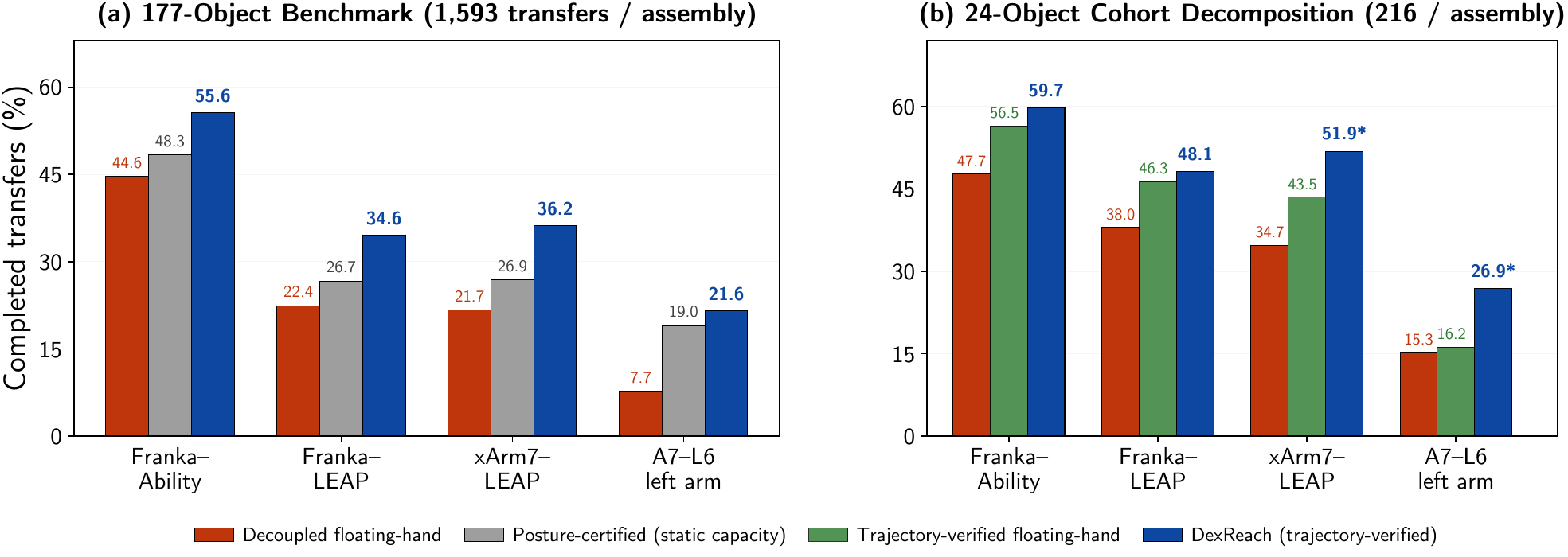}
\caption{\textbf{Matched Transfer Completion and Factor Decomposition.} (a) Percentage of 1,593 scheduled 200~mm transfers completed through withdrawal on the 177-object benchmark (all object-paired 95\% CIs of \dexreach{} over both baselines strictly positive). (b) Decomposition on the stratified 24-object cohort (216 transfers/assembly) separating trajectory-verified selection on floating-hand candidates from posture-coupled generation (\dexreach{}; * denotes paired 95\% CI over the trajectory-verified floating-hand pool strictly above zero).}
\label{fig:matched177-summary}
\end{figure*}

\begin{figure*}[t]
\centering
\setlength{\fboxrule}{0.8pt}
\setlength{\fboxsep}{0pt}
\subfloat[Franka--Ability]{\fbox{\includegraphics[width=0.236\textwidth]{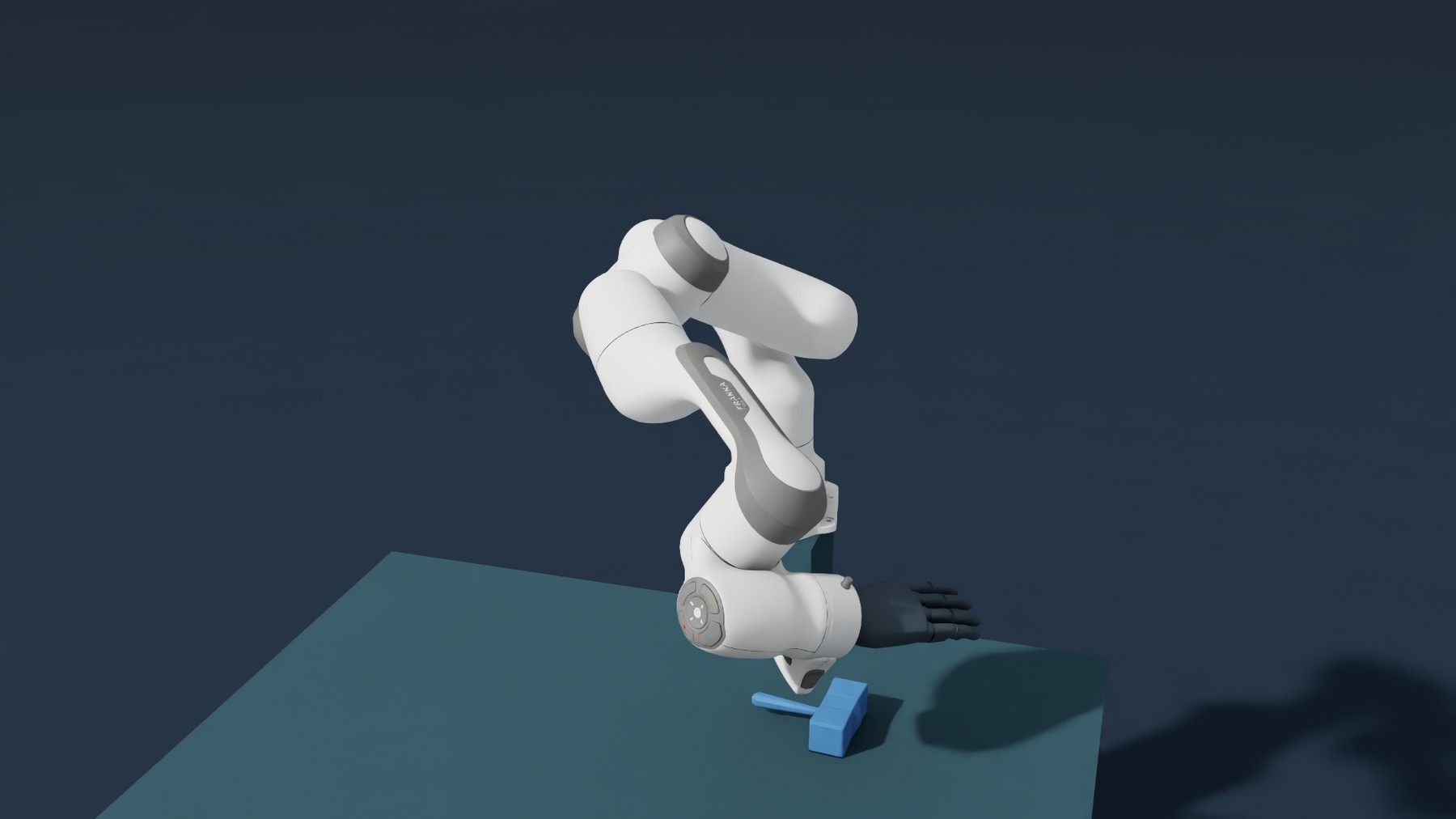}}}\hfill
\subfloat[Franka--LEAP]{\fbox{\includegraphics[width=0.236\textwidth]{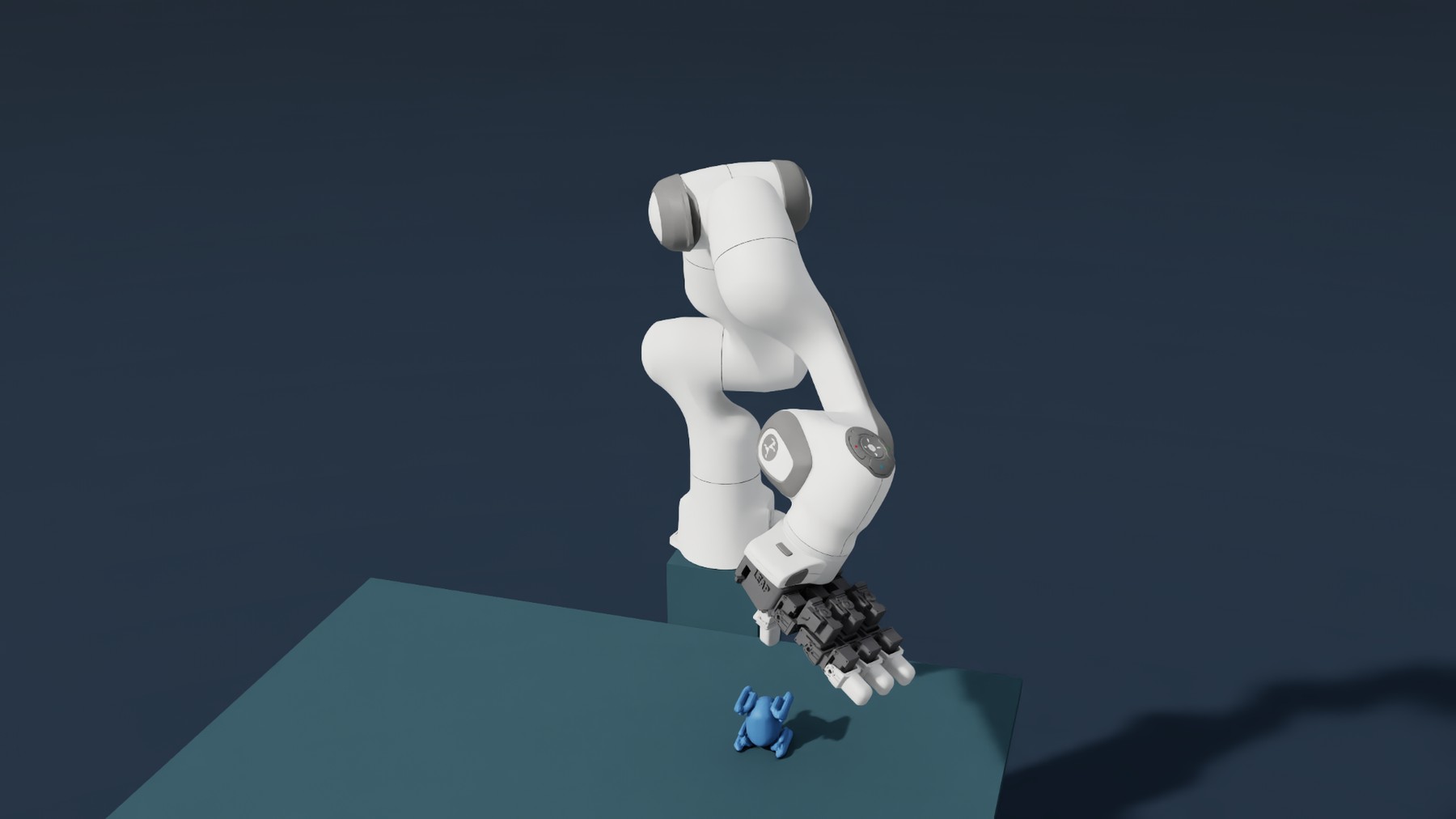}}}\hfill
\subfloat[xArm7--LEAP]{\fbox{\includegraphics[width=0.236\textwidth]{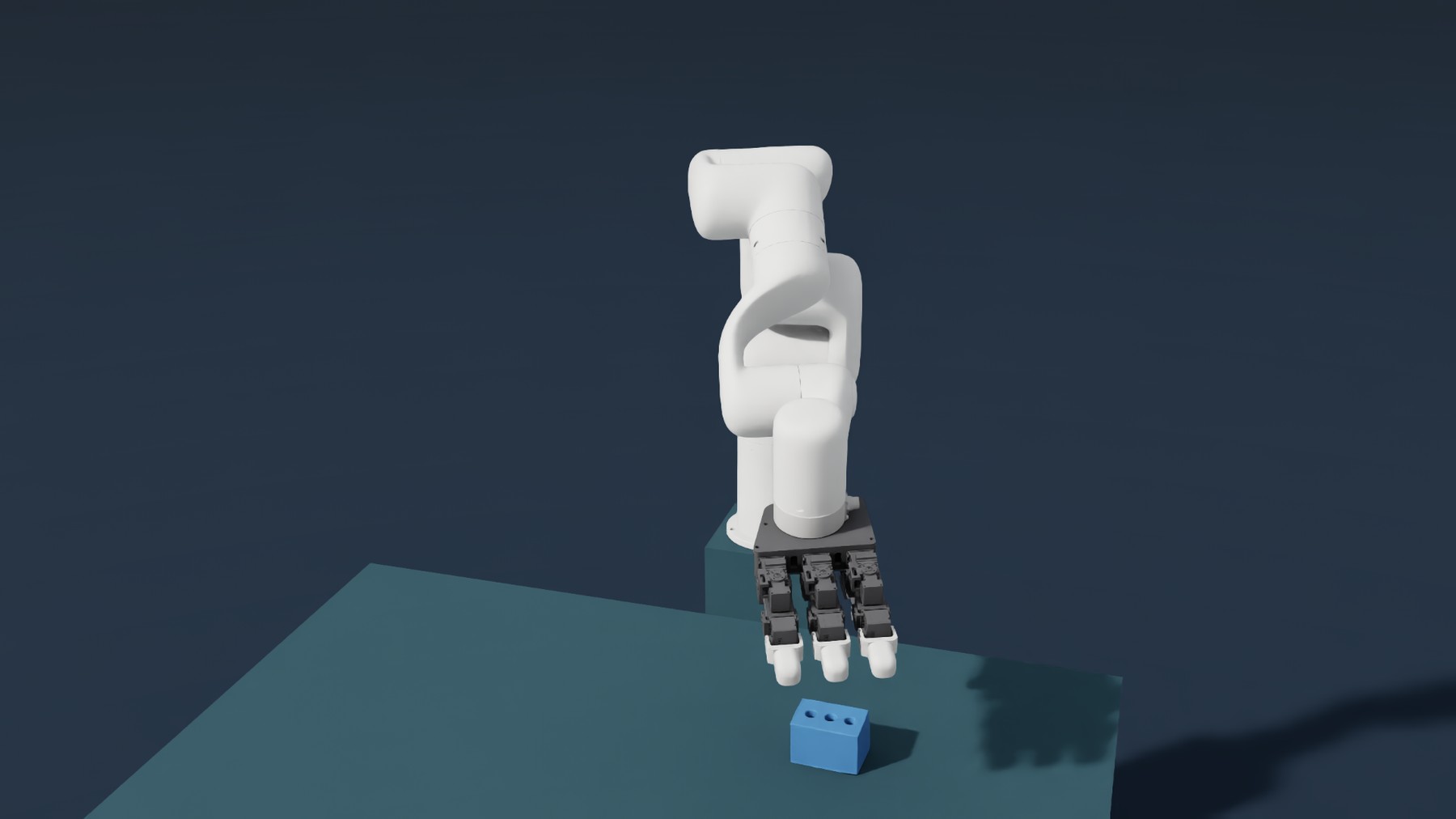}}}\hfill
\subfloat[A7--L6 Left Arm]{\fbox{\includegraphics[width=0.236\textwidth]{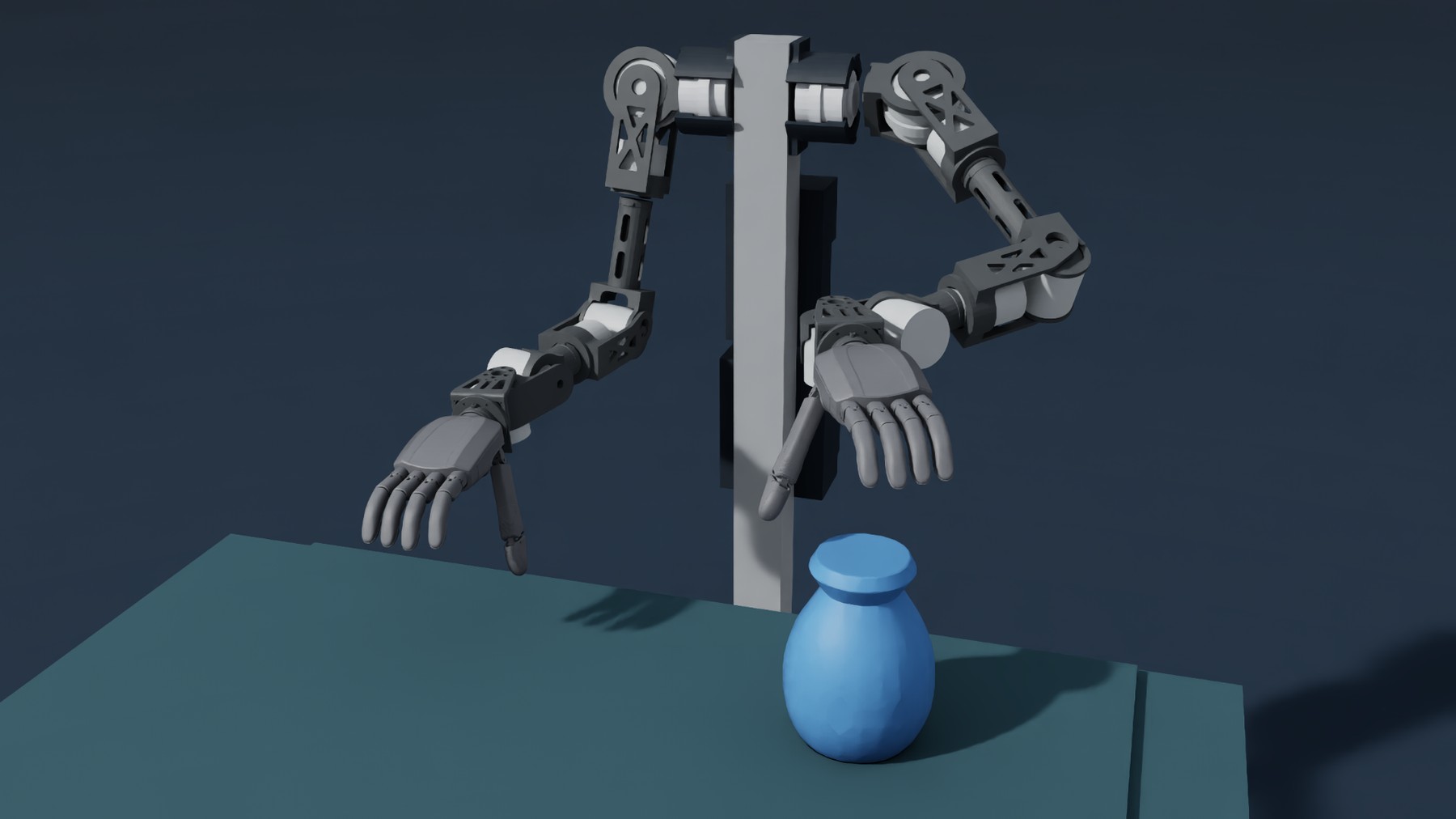}}}
\caption{\textbf{Post-Withdrawal States on the 177-Object Benchmark.} Top-ranked \dexreach{} transfers after 200~mm transport, placement, release, settling, and withdrawal (\(\mu=0.7\)): (a) Franka--Ability on DexGraspNet \texttt{hammer} (6.75~mm terminal error), (b) Franka--LEAP on \texttt{EGAD\_C4} (1.48~mm), (c) xArm7--LEAP on YCB \texttt{foam\_brick} (4.14~mm), and (d) A7--L6 left arm on DexGraspNet \texttt{jar} (1.28~mm).}
\label{fig:matched177-stills}
\end{figure*}

\dexreach{} completed more transfers through withdrawal than both the decoupled floating-hand baseline and static-capacity ranking across every embodiment (\Cref{fig:matched177-summary}a, \Cref{fig:matched177-stills,tab:matched177}). Out of 1,593 scheduled transfers per assembly, \dexreach{} vs.\ decoupled completions reached 885 vs.\ 711 on Franka--Ability, 551 vs.\ 357 on Franka--LEAP, 577 vs.\ 345 on xArm7--LEAP, and 344 vs.\ 122 on the A7--L6 left arm, yielding 10.9\%, 12.2\%, 14.6\%, and 13.9\% completion gains (24\%, 54\%, 67\%, and 182\% relative) with every 95\% bootstrap CI strictly positive (\Cref{tab:matched177}).

Holding the posture-certified pool \(\mathcal G\) fixed isolates the gain from trajectory-verified selection: ordering \(\mathcal G\) by \(\mathcal R(g)\) exceeded static-capacity ranking by 7.2\% on Franka--Ability, 7.9\% on Franka--LEAP, 9.4\% on xArm7--LEAP, and 2.6\% on the A7--L6 left arm (minimum single-seed 95\% lower bound 0.2\%). On the kinematically restrictive A7--L6 left arm, posture-coupled generation alone raised completion from 122 (decoupled) to 302 (static capacity), accounting for most of the total improvement.

\begin{table}[t]
\centering
\caption{Transfers Completed on the 177-Object Benchmark}
\label{tab:matched177}
\footnotesize
\setlength{\tabcolsep}{2pt}
\resizebox{\linewidth}{!}{%
\begin{tabular}{@{}lrrrll@{}}
\toprule
Assembly & \dexreach{} & Decoupled & Static Cap. & vs.\ Decoupled & vs.\ Static Cap.\\
\midrule
Franka--Ability & \cellcolor{oursmint}\textbf{885} & 711 & 770 & 10.9 [8.3, 13.6] & 7.2 [5.3, 9.3]\\
Franka--LEAP & \cellcolor{oursmint}\textbf{551} & 357 & 425 & 12.2 [9.3, 15.2] & 7.9 [5.5, 10.4]\\
xArm7--LEAP & \cellcolor{oursmint}\textbf{577} & 345 & 428 & 14.6 [11.6, 17.6] & 9.4 [7.0, 11.7]\\
A7--L6 left arm & \cellcolor{oursmint}\textbf{344} & 122 & 302 & 13.9 [10.9, 17.1] & 2.6 [1.3, 4.0]\\
\bottomrule
\end{tabular}}
\par\smallskip\noindent{\footnotesize Completed transfers through withdrawal out of 1,593 (177 objects \(\times\) 3 seeds \(\times\) 3 grasps). Static Cap.\ orders the posture-certified pool by \(\lambda_T\) alone. Paired differences (\%) list 95\% object-bootstrap CIs; mint marks \dexreach{}.}
\end{table}

\subsection{Separating Posture-Coupled Generation From Trajectory Ranking}
\label{sec:checked-pool}
To separate posture-coupled generation from trajectory-verified selection when starting from floating-hand candidates, we evaluated the trajectory-verified floating-hand pool on a stratified 24-object cohort (8 EGAD, 8 YCB, and 8 DexGraspNet objects, three seeds, 216 scheduled transfers per assembly), applying identical transfer planning and four-rollout perturbed transport verification to decoupled floating-hand grasps.

Trajectory and rollout verification raised floating-hand completion by 8.8\% on Franka--Ability, 8.3\% on Franka--LEAP, and 8.8\% on xArm7--LEAP (\Cref{fig:matched177-summary}b, \Cref{tab:checked-pool}), closing 73\% and 82\% of the cohort gap on the two Franka assemblies (\dexreach{} remained 3.2\% and 1.9\% ahead, with CIs spanning zero). On the more wrist- and workspace-constrained xArm7--LEAP and A7--L6 left arm, posture-coupled generation yielded statistically significant gains beyond verified floating-hand pools of 8.3\% [0.5\%, 17.1\%] and 10.6\% [4.6\%, 17.1\%], whereas verifying floating-hand candidates alone improved A7--L6 completion by only 0.9\%.

\begin{table}[t]
\centering
\caption{Cohort Factor Decomposition on 24 Objects}
\label{tab:checked-pool}
\footnotesize
\setlength{\tabcolsep}{3pt}
\begin{tabular}{@{}lrrrl@{}}
\toprule
Assembly & \dexreach{} & Decoupled & Verified FH & Difference\\
\midrule
Franka--Ability & \cellcolor{oursmint}\textbf{129} & 103 & 122 & 3.2 [\textminus{}2.3, 10.2]\\
Franka--LEAP & \cellcolor{oursmint}\textbf{104} & 82 & 100 & 1.9 [\textminus{}4.6, 8.8]\\
xArm7--LEAP & \cellcolor{oursmint}\textbf{112} & 75 & 94 & 8.3 [0.5, 17.1]\\
A7--L6 left arm & \cellcolor{oursmint}\textbf{58} & 33 & 35 & 10.6 [4.6, 17.1]\\
\bottomrule
\end{tabular}
\par\smallskip\noindent{\footnotesize Completions out of 216 (24 objects \(\times\) 3 seeds \(\times\) 3 grasps). Verified FH applies \dexreach{} transfer planning and perturbed rollout ranking to floating-hand grasps; Difference reports \dexreach{} minus Verified FH (\% [95\% CI]).}
\end{table}

\subsection{External Grasp Generators}
\label{sec:grasp-generators}
\begin{figure*}[t]
\centering
\includegraphics[width=\linewidth]{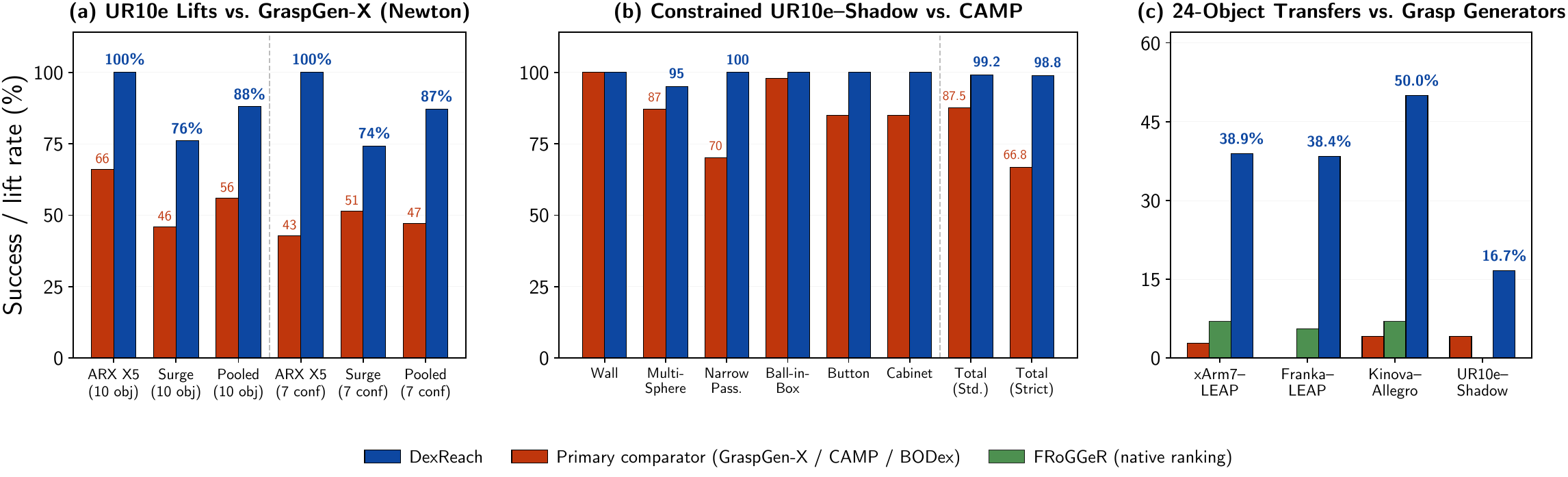}
\caption{\textbf{Comparisons Against External Grasp Generators and Motion Planners.} (a) UR10e lift rates in NVIDIA Newton against GraspGen-X with cuRobo across ten HOPE evaluation objects (50 trials/gripper) and seven held-out confirmation objects (35 trials/gripper). (b) Success rates across six constrained UR10e--Shadow arm--hand motion tasks (100 frozen trials/task) against CAMP under standard and strict self-contact checks. (c) Transfer completion rates on the 24-object cohort against natively ranked BODex and FRoGGeR under shared transfer planning and validation.}
\label{fig:external-comparisons}
\end{figure*}

To isolate grasp-pool feasibility from simulation-based reranking, we compared \dexreach{} (using deterministic friction-margin ranking without perturbed rollouts) against BODex~\cite{bodex} and FRoGGeR~\cite{frogger} under an identical downstream transfer planner and Isaac Lab validator on the 24-object cohort across xArm7--LEAP, Franka--LEAP, Kinova Gen3--Allegro, and UR10e--Shadow (\Cref{fig:external-comparisons}c, \Cref{tab:grasp-generators}).

\begin{figure*}[t]
\centering
\setlength{\fboxrule}{0.8pt}
\setlength{\fboxsep}{0pt}
\subfloat[BODex, xArm7--LEAP]{\fbox{\includegraphics[width=0.190\textwidth]{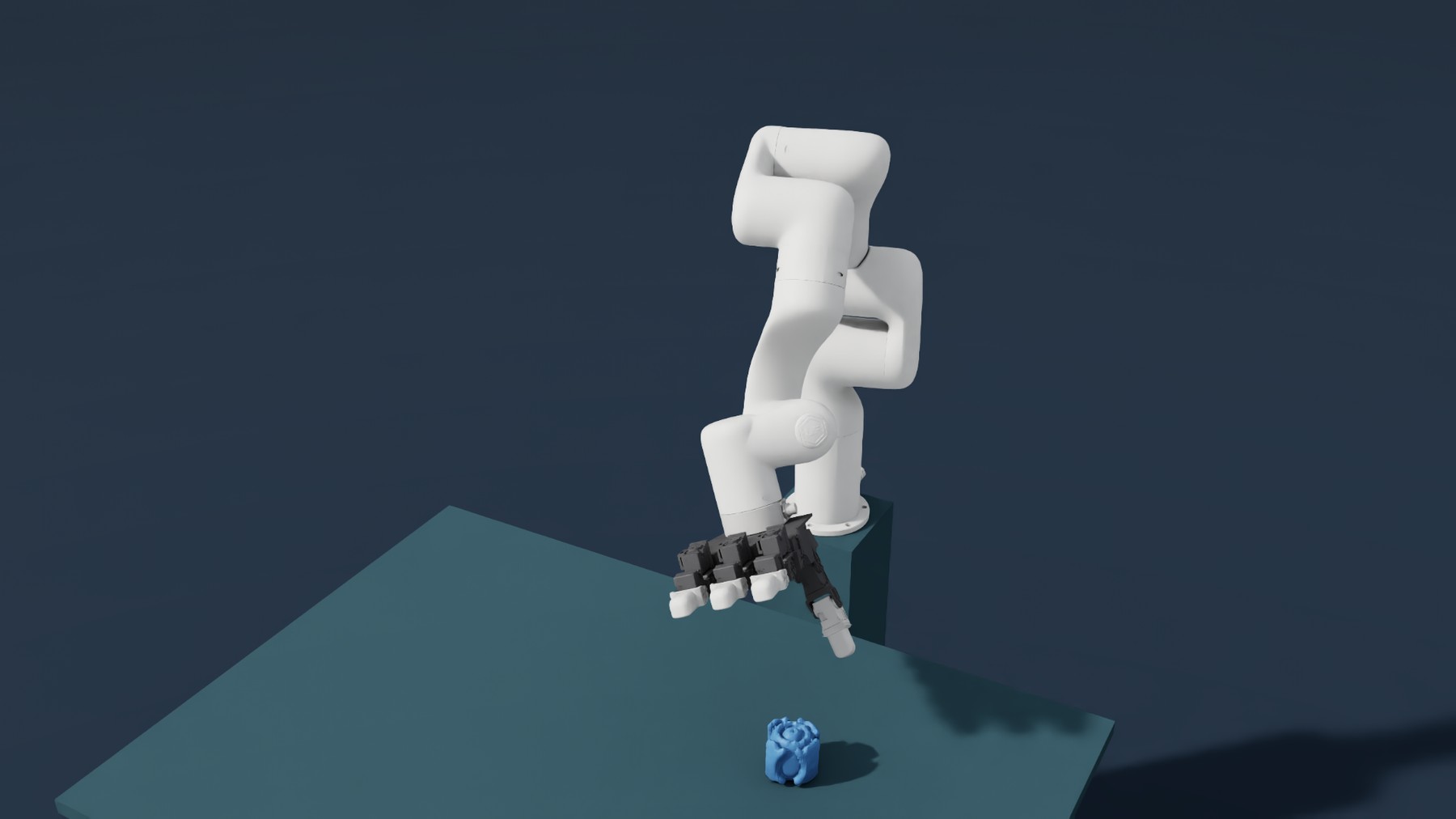}}}\hfill
\subfloat[FRoGGeR, Franka--LEAP]{\fbox{\includegraphics[width=0.190\textwidth]{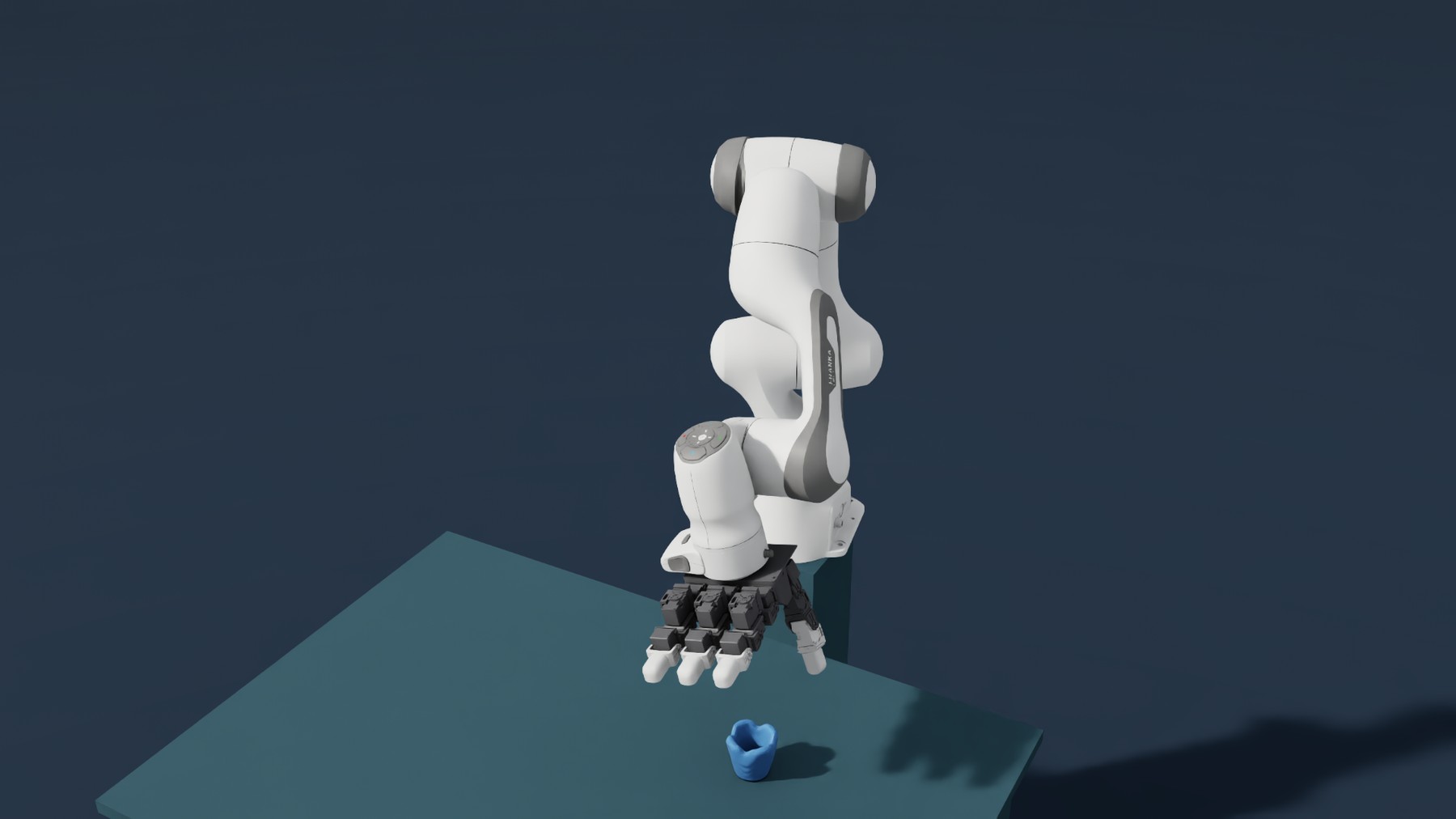}}}\hfill
\subfloat[BODex, Kinova--Allegro]{\fbox{\includegraphics[width=0.190\textwidth]{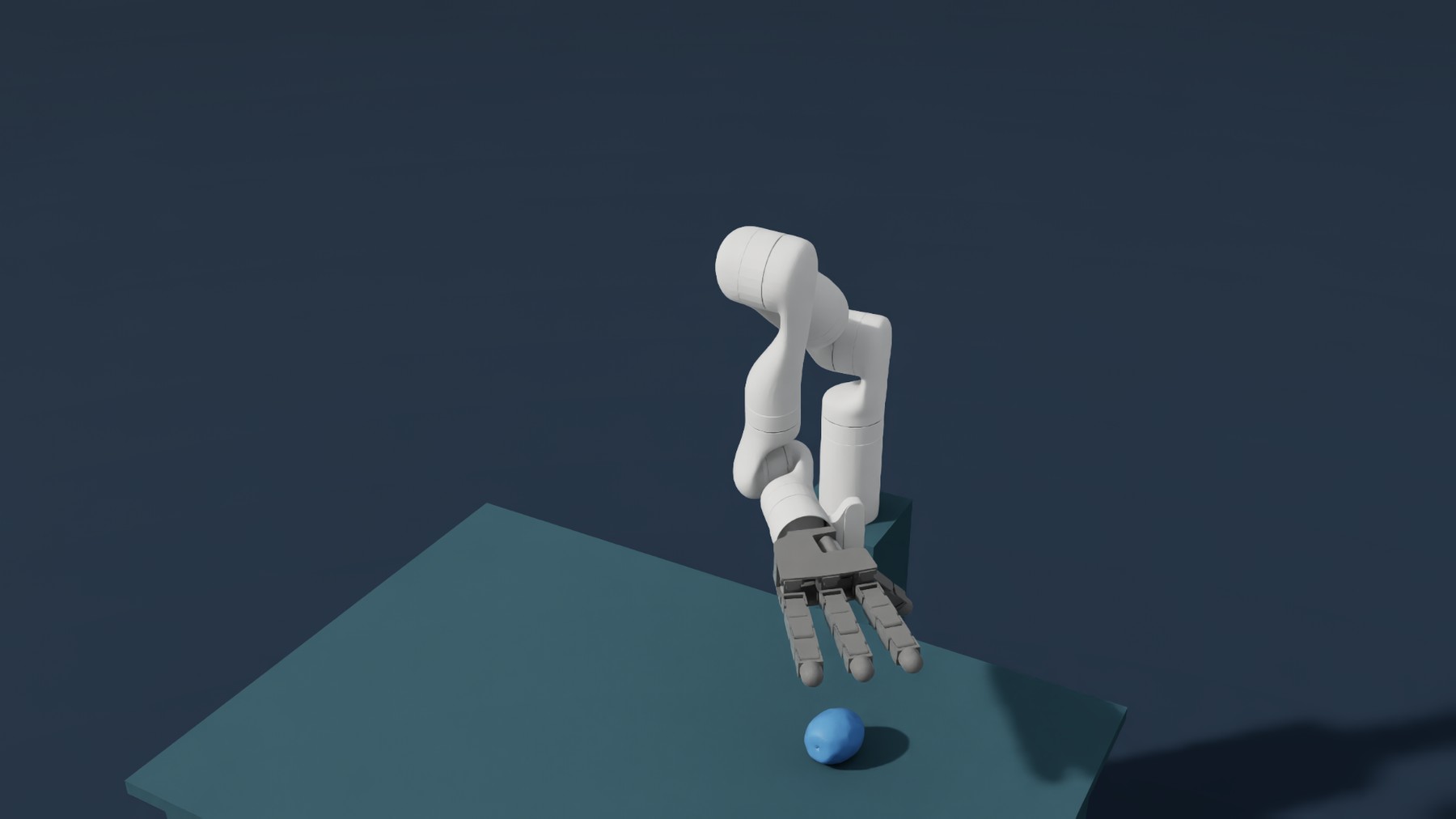}}}\hfill
\subfloat[BODex, UR10e--Shadow]{\fbox{\includegraphics[width=0.190\textwidth]{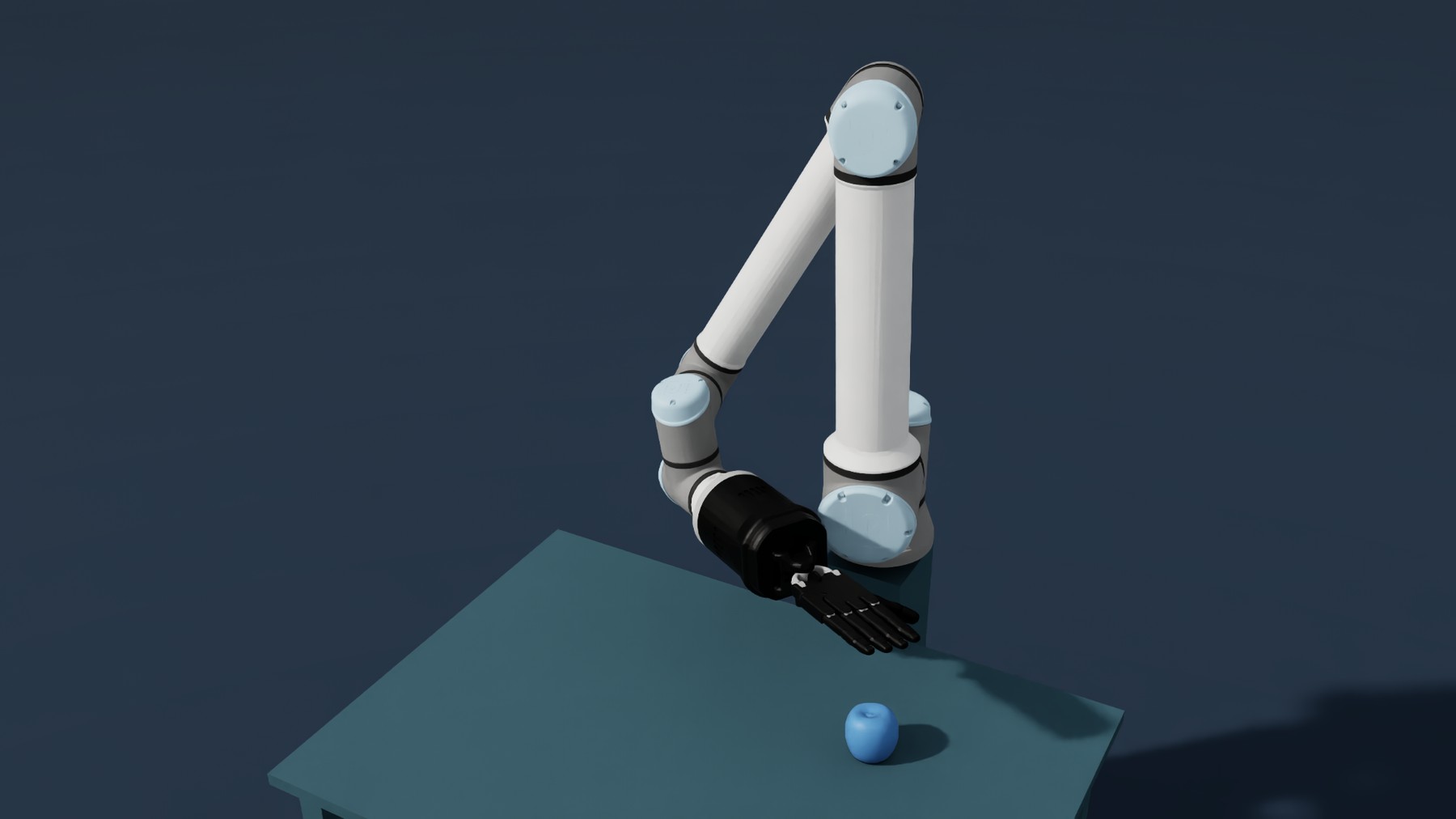}}}\hfill
\subfloat[GOTT-Setting Lift]{\fbox{\includegraphics[width=0.190\textwidth]{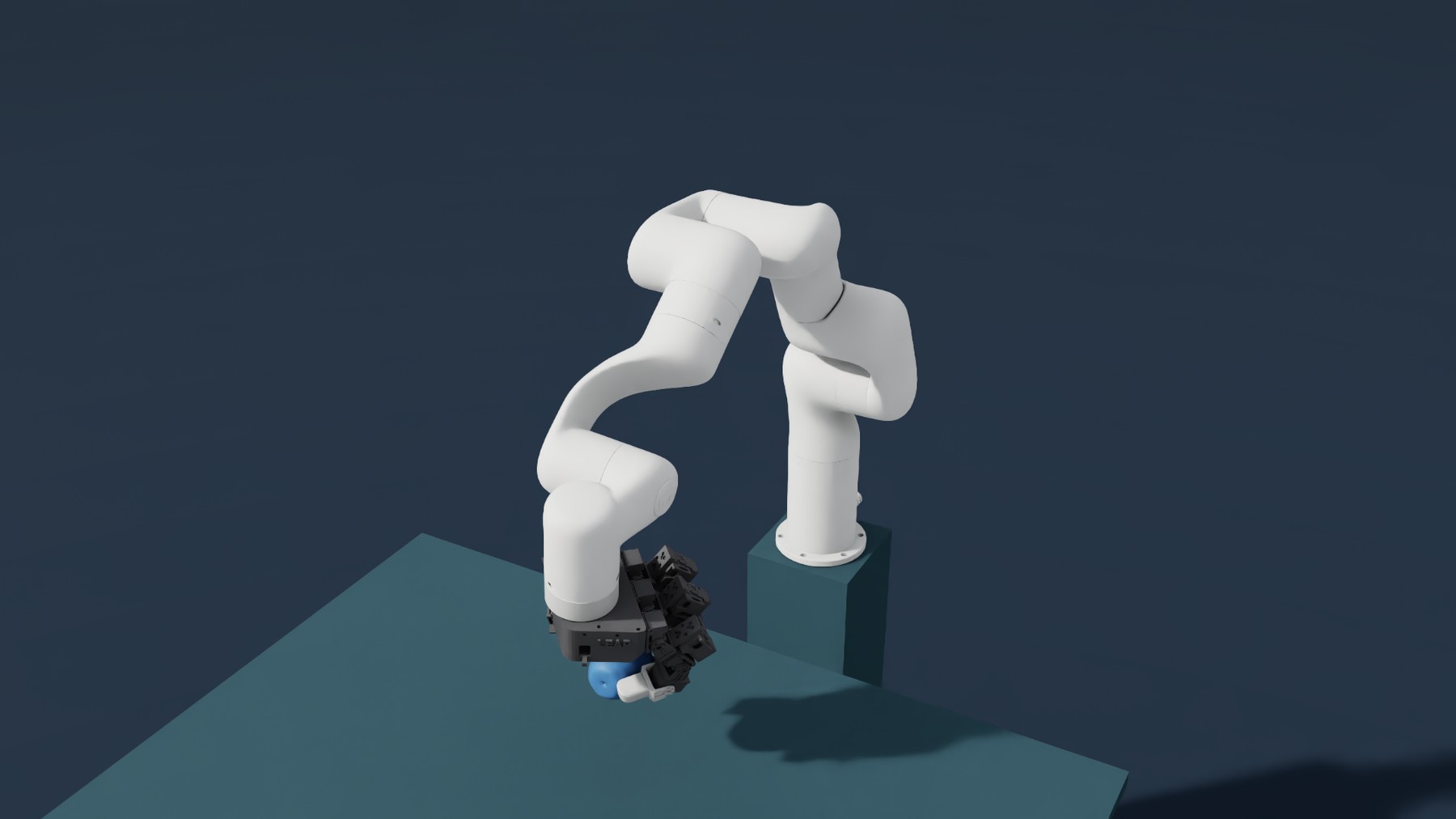}}}
\caption{\textbf{Representative \dexreach{} Completions on External-Generator Benchmarks.} (a)--(d) Top-ranked \dexreach{} transfers (friction-margin ranking) completing through withdrawal on trials where the external baseline failed: (a) xArm7--LEAP on \texttt{EGAD\_A6} (12.8~mm error; BODex unreached), (b) Franka--LEAP on \texttt{EGAD\_B1} (7.2~mm; FRoGGeR drop), (c) Kinova--Allegro on \texttt{EGAD\_A0} (16.0~mm; BODex unreached), and (d) UR10e--Shadow on YCB \texttt{apple} (16.9~mm; BODex unreached). (e) xArm7--LEAP holding \texttt{EGAD\_A0} across all seven load directions under GOTT lift settings (\Cref{sec:gott}).}
\label{fig:baseline-stills}
\end{figure*}

Across all seven assembly--generator pairs, \dexreach{} outperformed both external generators with every 95\% bootstrap CI strictly positive (\Cref{tab:grasp-generators}). Under shared transfer motion planning, the decoupled baseline remained within four completions of \dexreach{} on every row, indicating that gains over BODex and FRoGGeR arise primarily from collision-free reachability screening and multi-phase transfer synthesis (\Cref{sec:discussion}). Most external failures occurred before physics execution: for BODex (1,200 seeds/object, median 38.1~s/object), open-hand arm IK reached only 189/2,946 LEAP, 188/2,625 Allegro, and 90/2,330 Shadow grasps, leaving 195/216 scheduled xArm7--LEAP transfers without a grasp-acquisition trajectory; for FRoGGeR (up to 40 grasps/object; median 110--129~s CPU on LEAP/Allegro, 2.4~h on Shadow), grasp-acquisition motion planning failed on 52/72 Franka--LEAP, 55/72 xArm7--LEAP, 53/72 Allegro, and 67/72 Shadow transfers, with 288/920 Allegro and 822/873 Shadow candidates exceeding 1~mm hand self-penetration (\Cref{fig:baseline-stills}).

\begin{table}[t]
\centering
\caption{External Grasp Generators on the 24-Object Cohort}
\label{tab:grasp-generators}
\footnotesize
\setlength{\tabcolsep}{2.2pt}
\resizebox{\linewidth}{!}{%
\begin{tabular}{@{}llcrrrl@{}}
\toprule
Assembly & Gen. & Seeds & \dexreach{} & Decoup. & Gen. & Diff.\ [95\% CI]\\
\midrule
xArm7--LEAP & BODex & 3 & \cellcolor{oursmint}\textbf{84/216} & 80/216 & 6/216 & 36.1 [20.4, 51.9]\\
xArm7--LEAP & FRoGGeR & 1 & \cellcolor{oursmint}\textbf{28/72} & 25/72 & 5/72 & 31.9 [16.7, 47.2]\\
Franka--LEAP & FRoGGeR & 3 & \cellcolor{oursmint}83/216 & \textbf{86/216} & 12/216 & 32.9 [20.8, 45.8]\\
Kinova--Allegro & BODex & 1 & \cellcolor{oursmint}\textbf{36/72} & 34/72 & 3/72 & 45.8 [30.6, 61.1]\\
 & FRoGGeR & 1 & \cellcolor{oursmint}\textbf{36/72} & 34/72 & 5/72 & 43.1 [27.8, 59.7]\\
UR10e--Shadow & BODex & 1 & \cellcolor{oursmint}12/72 & \textbf{13/72} & 3/72 & 12.5 [2.8, 23.6]\\
 & FRoGGeR & 1 & \cellcolor{oursmint}12/72 & \textbf{13/72} & 0/72 & 16.7 [5.6, 29.2]\\
\bottomrule
\end{tabular}}
\par\smallskip\noindent{\footnotesize Completed top-3 transfers out of 216 (3 seeds) or 72 (1 seed). \dexreach{} uses deterministic friction-margin ranking (no rollout check); external generators use native scores. Diff.\ reports \dexreach{} minus generator (\%).}
\end{table}

Cross-ranking frozen single-seed pools confirms pool validity outweighs post-hoc scoring order. Applying reached-posture certification retained only 7/189 IK-reached BODex xArm7--LEAP grasps and 54/960, 58/920, and 6/873 FRoGGeR grasps on Franka--LEAP, Allegro, and Shadow. Re-scoring FRoGGeR pools by \(\mathrm{FM}\) or \(\lambda_T\) raised completion from 4 to 11--13 of 72 on Franka--LEAP (9.7\% to 12.5\% gain) and from 5 to 12 of 72 on Kinova--Allegro (9.7\% gain), whereas scoring \dexreach{} pools with native BODex or FRoGGeR metrics still outperformed external pools by 23.6\% to 29.2\%. Halving surface samples twice (128 to 32 on RTX 5090) lowered xArm7--LEAP completion from 28/72 to 15/72 (median synthesis 14.17 to 11.20~s), and scheduling ten candidates instead of three solved 14 vs.\ 13 objects; ten-rollout perturbed comparisons (8.6\% to 41.6\% margins) and GOTT-setting lifts appear in \Cref{app:complementary}.

\subsection{External Planners and Tasks}
\label{sec:external}
Four published baselines evaluate individual stages of the manipulation pipeline (\Cref{fig:stills}): GraspGen-X with cuRobo for cross-gripper grasp-and-lift synthesis, CAMP for constrained arm--hand motion generation, Jacta for non-prehensile in-hand rotation, and RoboTwin~2.0 for bimanual container placement.

\subsubsection{GraspGen-X With cuRobo}
\label{sec:graspgenx}
GraspGen-X~\cite{graspgenx} samples diffusion grasp proposals from point clouds, plans arm trajectories with cuRobo, and validates a 50~mm lift in NVIDIA Newton~\cite{newton}. To compare both methods under an identical physics validator across the ARX X5 parallel-jaw gripper and five-finger Surge Hand on UR10e, we substituted \dexreach{}'s approach, insertion, and lift synthesis inside GraspGen-X's evaluation harness while holding robot models, collision spheres, Newton contact parameters (object friction 10, finger friction 3), arm gains, velocity-mode closure, and five seed initializations per object fixed. GraspGen-X used its upstream defaults (200 samples, up to 80 above score 0.7, goal set 40); \dexreach{} used 128 surface points, four wrist rolls, planning friction 0.7, \(\mathrm{FM}\) ranking on Surge, and \(\kappa_{\mathrm{jaw}}\) \eqref{eq:jaw-score} on ARX X5 over repaired watertight planning meshes while Newton simulated identical upstream meshes.

\begin{figure*}[t]
\centering
\setlength{\fboxrule}{0.8pt}
\setlength{\fboxsep}{0pt}
\subfloat[Approach (\texttt{GranolaBars})]{\fbox{\includegraphics[width=0.238\textwidth]{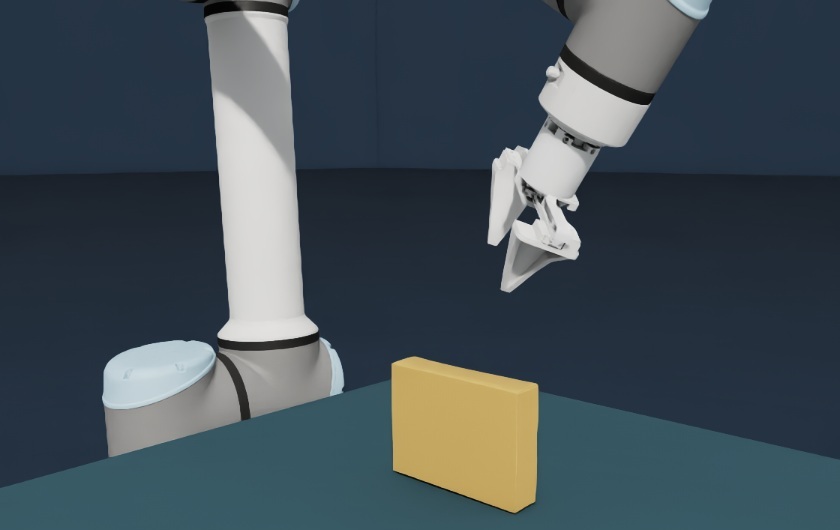}}}\hfill
\subfloat[Lifted Hold (\texttt{GranolaBars})]{\fbox{\includegraphics[width=0.238\textwidth]{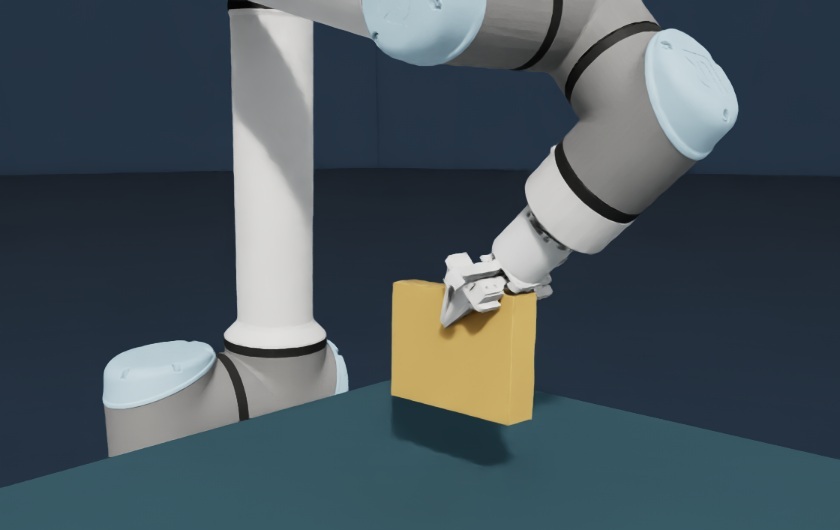}}}\hfill
\subfloat[Jaw Closure (\texttt{Mustard})]{\fbox{\includegraphics[width=0.238\textwidth]{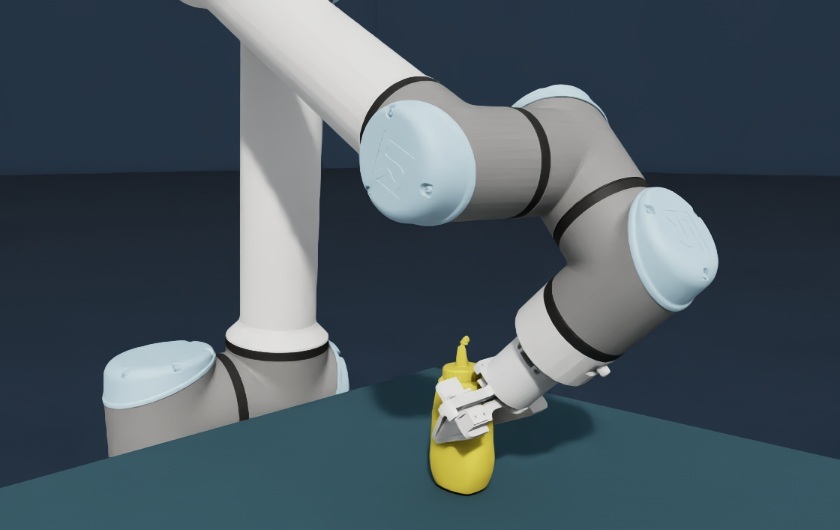}}}\hfill
\subfloat[Lifted Hold (\texttt{Mustard})]{\fbox{\includegraphics[width=0.238\textwidth]{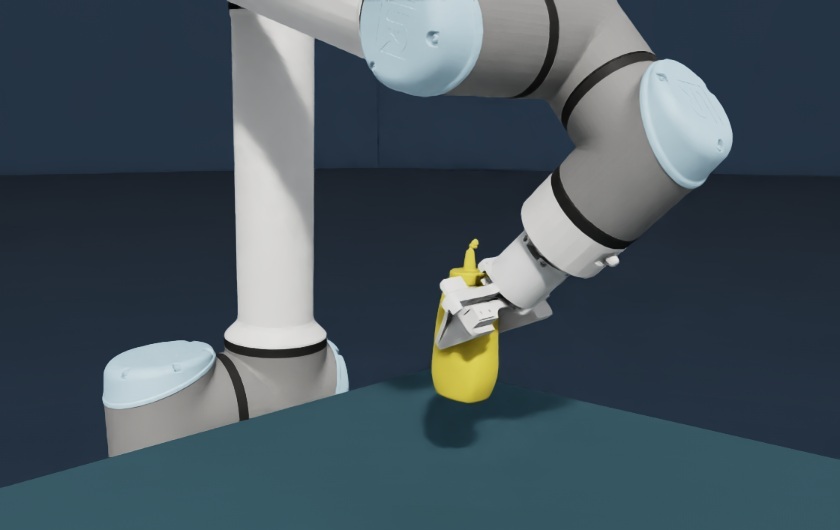}}}
\caption{\textbf{Distributed-Pad Parallel-Jaw Lifts on UR10e--ARX X5.} Recorded NVIDIA Newton states rendered in Isaac Lab (\Cref{tab:graspgenx}): (a,~b) approach and settled lift on \texttt{GranolaBars} (0.947~kg; 85.9~mm settled rise), and (c,~d) closure and settled lift on \texttt{Mustard} (0.818~kg; 96.4~mm settled rise).}
\label{fig:arx-x5-isaac}
\end{figure*}

\dexreach{} achieved higher lift rates on both grippers across evaluation and held-out confirmation sets (\Cref{fig:external-comparisons}a, \Cref{fig:arx-x5-isaac}, \Cref{tab:graspgenx}): 50/50 vs.\ 33/50 (ARX X5) and 38/50 vs.\ 23/50 (Surge) on ten HOPE evaluation objects (88/100 vs.\ 56/100 pooled; \(\Delta=0.32\) [0.20, 0.46]), and 35/35 vs.\ 15/35 (ARX X5) and 26/35 vs.\ 18/35 (Surge) on seven confirmation objects (61/70 vs.\ 33/70 pooled; \(\Delta=0.40\) [0.13, 0.66]). Because GraspGen-X found valid cuRobo arm plans on 96/100 evaluation trials yet failed 40 lifts, the margin reflects contact placement and wrench stability; all ARX X5 lifts and 27/38 \dexreach{} (20/23 GraspGen-X) Surge lifts remained above 50~mm through the 0.5~s settle window.

\begin{table}[t]
\centering
\caption{Cross-Gripper UR10e Lifts Against GraspGen-X in Newton}
\label{tab:graspgenx}
\small
\setlength{\tabcolsep}{3pt}
\begin{tabular}{@{}lrrl@{}}
\toprule
Gripper & GraspGen-X & \dexreach{} & Difference [95\% CI]\\
\midrule
\multicolumn{4}{@{}l}{\emph{Evaluation, ten HOPE objects}}\\
ARX X5 & 33/50 & \cellcolor{oursmint}\textbf{50/50} & 0.34 [0.14, 0.56]\\
Surge Hand & 23/50 & \cellcolor{oursmint}\textbf{38/50} & 0.30 [0.16, 0.46]\\
Pooled & 56/100 & \cellcolor{oursmint}\textbf{88/100} & 0.32 [0.20, 0.46]\\
\midrule
\multicolumn{4}{@{}l}{\emph{Confirmation, seven HOPE objects}}\\
ARX X5 & 15/35 & \cellcolor{oursmint}\textbf{35/35} & 0.57 [0.26, 0.86]\\
Surge Hand & 18/35 & \cellcolor{oursmint}\textbf{26/35} & 0.23 [\textminus0.20, 0.63]\\
Pooled & 33/70 & \cellcolor{oursmint}\textbf{61/70} & 0.40 [0.13, 0.66]\\
\bottomrule
\end{tabular}
\par\smallskip\noindent{\footnotesize Trials exceeding 50~mm rise across 5 seeds/object on one RTX 4070 (unplanned trials count as failures); 95\% CIs use 10,000 object bootstrap resamples.}
\end{table}

\subsubsection{Constrained Arm--Hand Motion (CAMP)}
\label{sec:camp}
CAMP~\cite{camp2026} connects prescribed full-body start and goal configurations in confined workspaces. Because official CAMP code and scene assets were unreleased, we reimplemented CAMP from its published equations, Algorithm~1, and specifications, adapting its six tasks (originally UR7e--LinkerHand, 0.85~m reach) to UR10e--Shadow (1.3~m reach, 18 planned coordinates) with automated zero-penetration MuJoCo~\cite{todorov2012mujoco} endpoint screening across 1,200 boundary states; reported CAMP metrics evaluate this reimplementation on rebuilt tasks. \dexreach{} solved the identical boundary queries via free-posture coupled motion generation (\Cref{sec:coupled}), with parameters tuned on held-out development scenes.

Both planners ran on 100 SHA-256-frozen trials per task under a 120~s wall-clock budget on one exclusive RTX 5090 with synchronized GPU timing (including shortcutting and failed calls). Success required return within budget, endpoint joint and fingertip errors at most 0.01~rad and 5~mm, and independent MuJoCo convex-hull penetration at most 1~mm (plus zero robot--robot hull contact under a strict self-contact check).

\dexreach{} solved 595/600 queries (99.2\%) against 525/600 (87.5\%) for CAMP (11.67\% margin; \Cref{fig:external-comparisons}b, \Cref{tab:camp}): both succeeded on 523, \dexreach{} alone on 72, CAMP alone on 2, and neither on 3, with two extra \dexreach{} seeds reproducing 595/600 on the identical five Multi-Sphere failures. Zero \dexreach{} paths collided in MuJoCo (0.04~mm max contact across 1,785 paths) versus 30 collisions and 45 search timeouts for CAMP, and under strict self-contact checking \dexreach{} held 593/600 vs.\ 401/600 (32.0\% margin). Mean solve time spanned 0.60--3.54~s across five tasks vs.\ 1.84--19.56~s for CAMP (22.31~s on Multi-Sphere Avoidance due to 79 full-configuration RRT fallbacks). Compared with published UR7e--LinkerHand rates (84.2--98.5\%), our CAMP reimplementation matched or exceeded published rates on three tasks while trailing on Narrow Passage (full-arm slot confinement), Display Button Press (knot-only bezel constraint), and Multi-Sphere Avoidance (arm sphere hull under-approximation), with faster GPU-batched RRT timings than the original CPU report.

\begin{table}[t]
\centering
\caption{Constrained UR10e--Shadow Motion Generation Against CAMP}
\label{tab:camp}
\small
\setlength{\tabcolsep}{3pt}
\resizebox{\linewidth}{!}{%
\begin{tabular}{@{}lrrrr@{}}
\toprule
& \multicolumn{2}{c}{CAMP} & \multicolumn{2}{c}{\dexreach{}}\\
Task & Success & Time (s) & Success & Time (s)\\
\midrule
Wall Traversal & 100 & 1.84 & 100 & \cellcolor{oursmint}\textbf{0.62}\\
Multi-Sphere Avoidance & 87 & \textbf{2.47} & \cellcolor{oursmint}\textbf{95} & 22.31\\
Narrow Passage & 70 & 19.56 & \cellcolor{oursmint}\textbf{100} & \cellcolor{oursmint}\textbf{2.00}\\
Ball-in-Box Pregrasp & 98 & 14.55 & \cellcolor{oursmint}\textbf{100} & \cellcolor{oursmint}\textbf{0.60}\\
Display Button Press & 85 & 11.79 & \cellcolor{oursmint}\textbf{100} & \cellcolor{oursmint}\textbf{0.98}\\
Cabinet Cylinder Pregrasp & 85 & 17.99 & \cellcolor{oursmint}\textbf{100} & \cellcolor{oursmint}\textbf{3.54}\\
\midrule
Total & 525/600 & & \cellcolor{oursmint}\textbf{595/600} & \\
Total, two extra seeds & & & 595/600 each & \\
\bottomrule
\end{tabular}}
\par\smallskip\noindent{\footnotesize Successes out of 100 frozen trials/task and mean wall time across all trials (120~s cap, RTX 5090, MuJoCo convex-hull check \(\le 1\)~mm). CAMP denotes our reimplementation on rebuilt UR10e--Shadow scenes.}
\end{table}

\begin{figure*}[t]
\centering
\setlength{\fboxrule}{0.8pt}
\setlength{\fboxsep}{0pt}
\subfloat[Wall Traversal]{\fbox{\includegraphics[width=.186\textwidth]{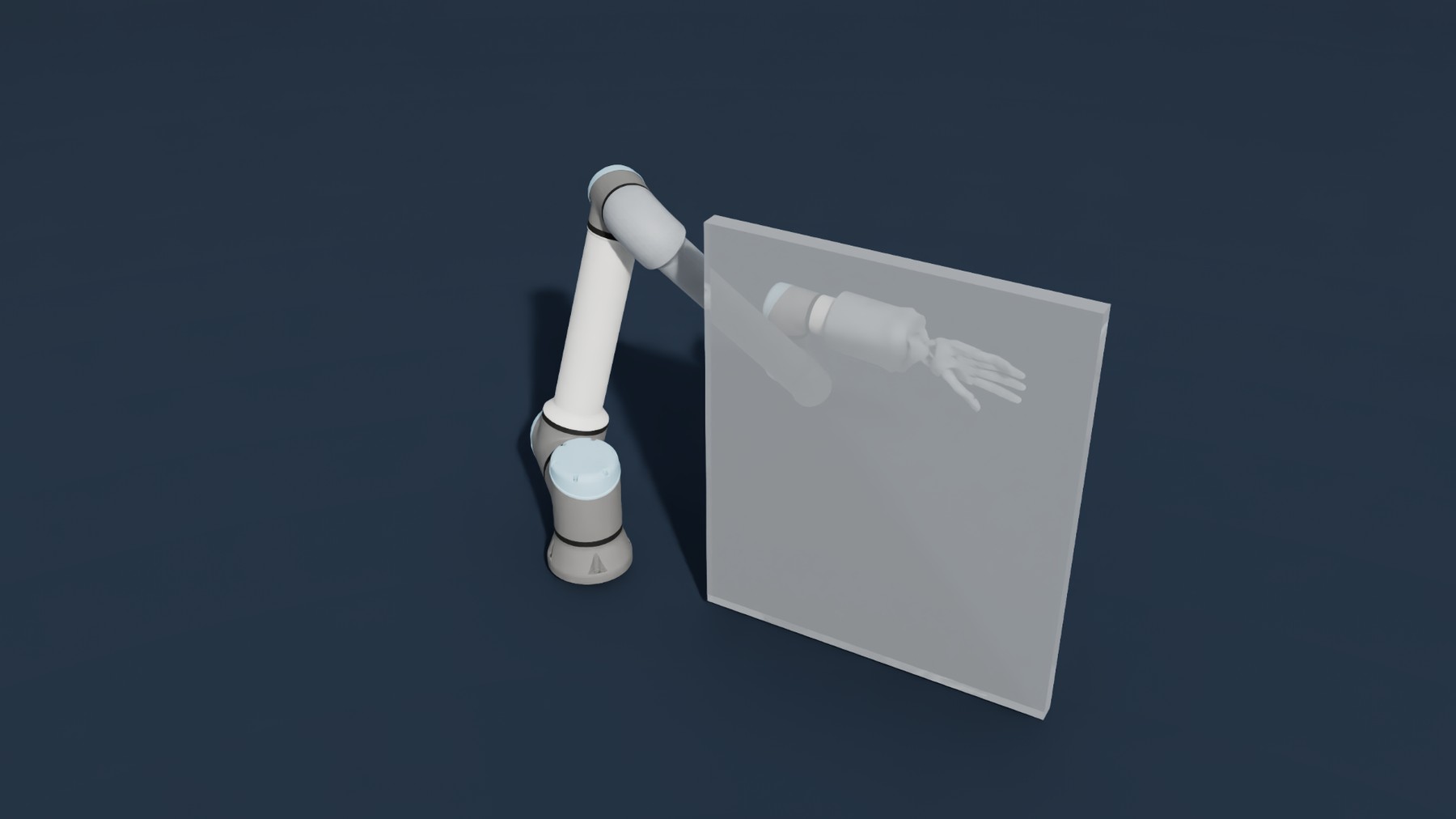}}}\hfill
\subfloat[Multi-Sphere Avoidance]{\fbox{\includegraphics[width=.186\textwidth]{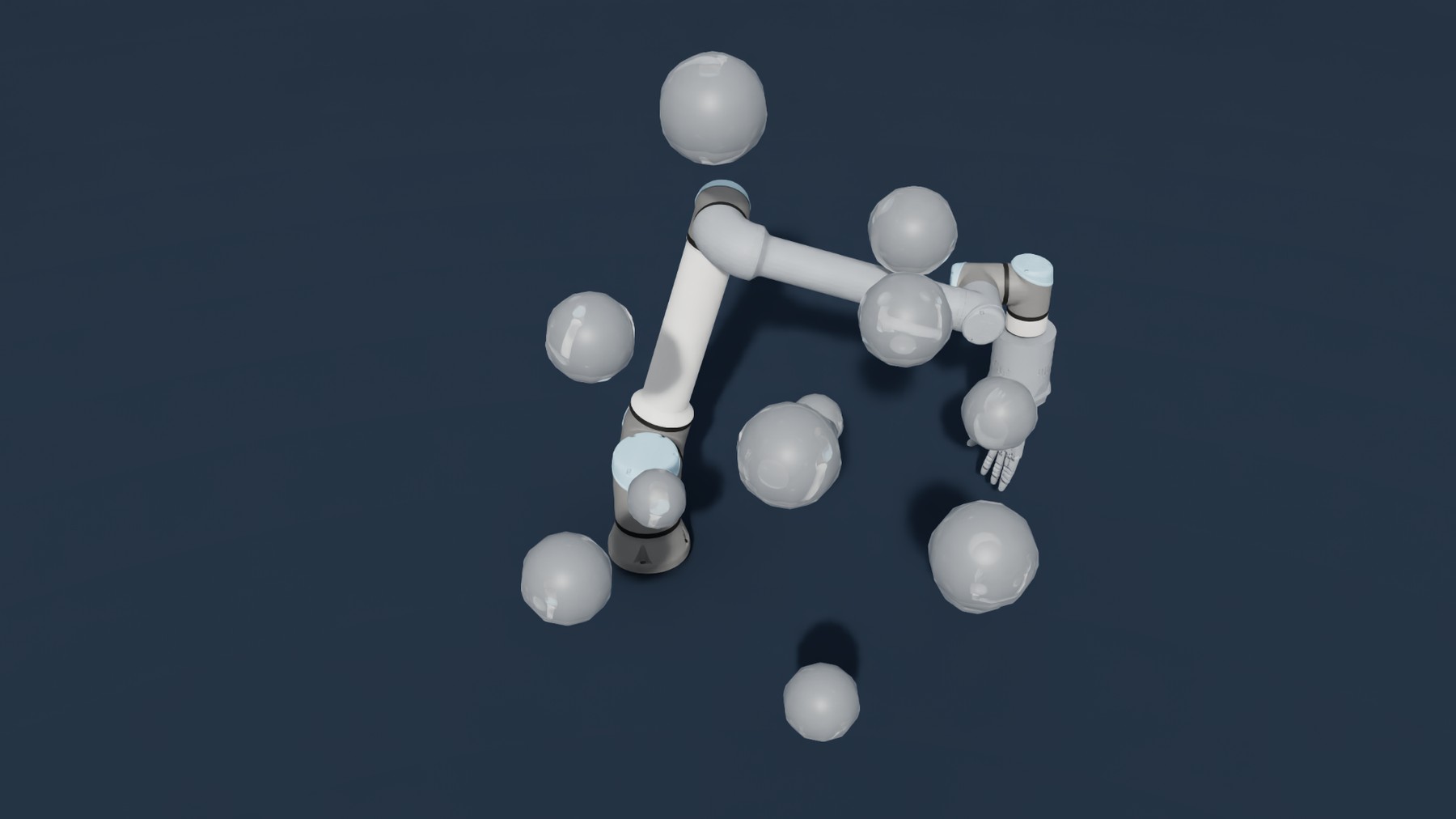}}}\hfill
\subfloat[Narrow Passage]{\fbox{\includegraphics[width=.186\textwidth]{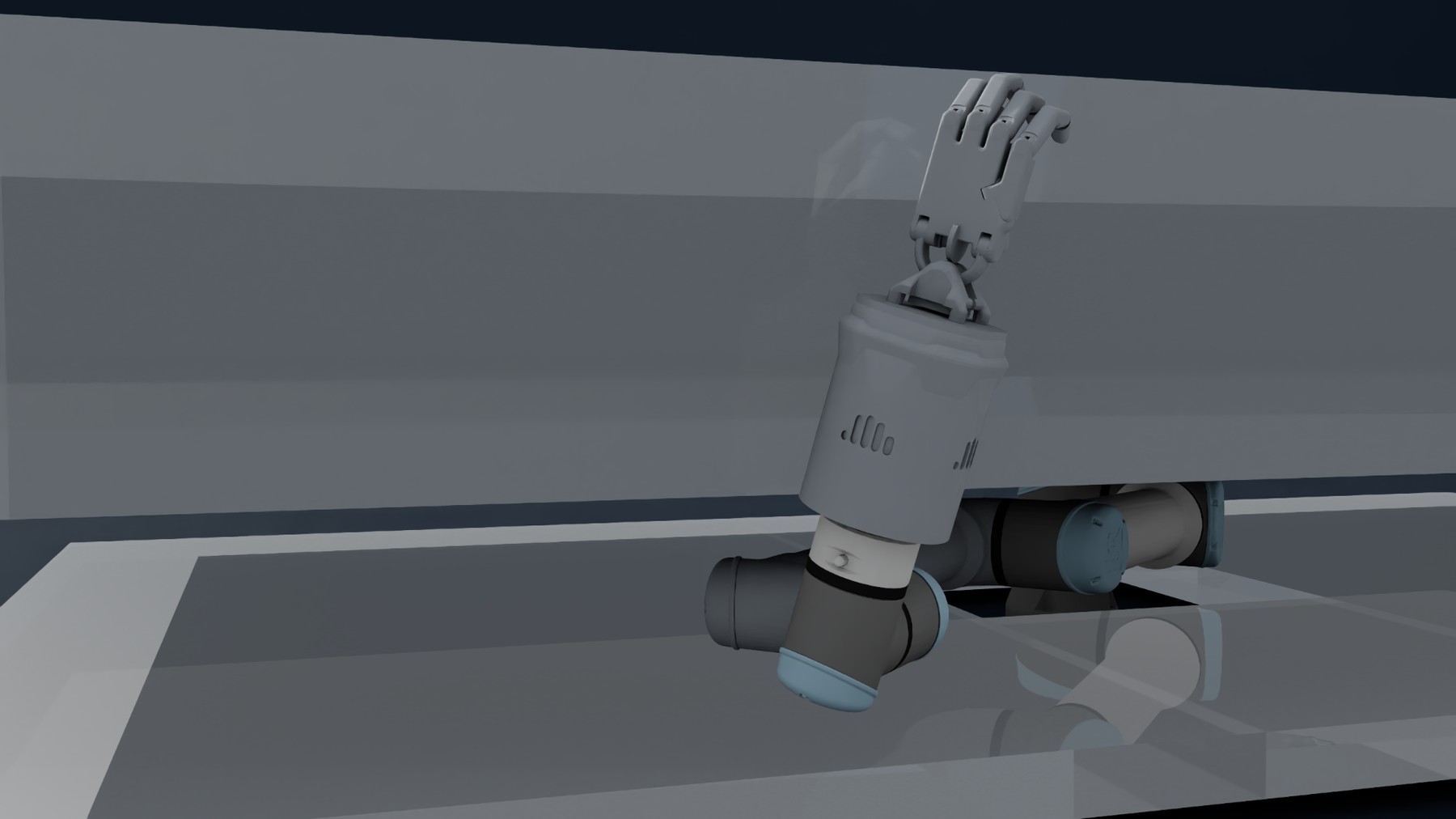}}}\hfill
\subfloat[Jacta Cube Turn]{\fbox{\includegraphics[width=.186\textwidth]{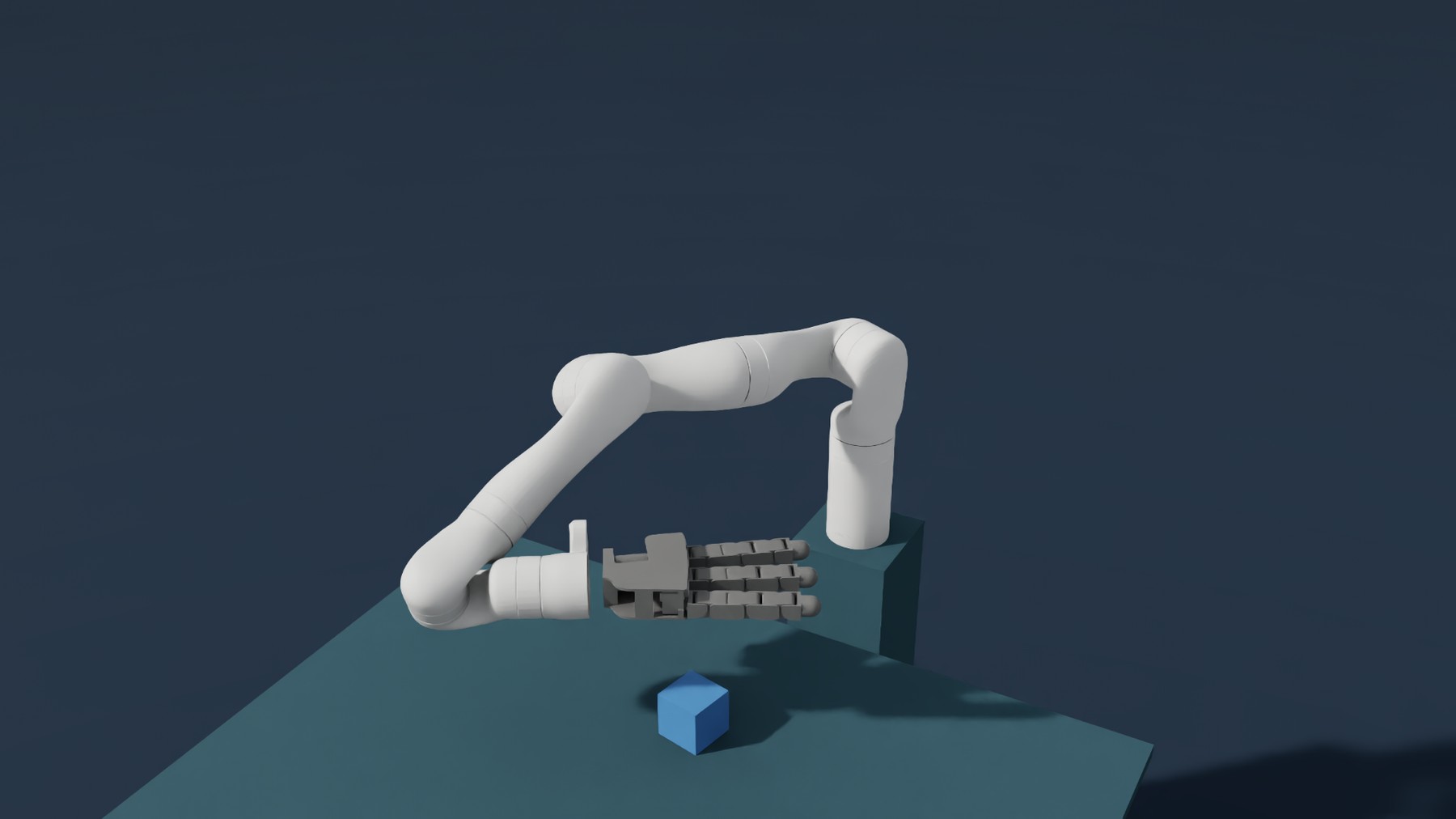}}}\hfill
\subfloat[Place Dual Shoes]{\fbox{\includegraphics[width=.186\textwidth]{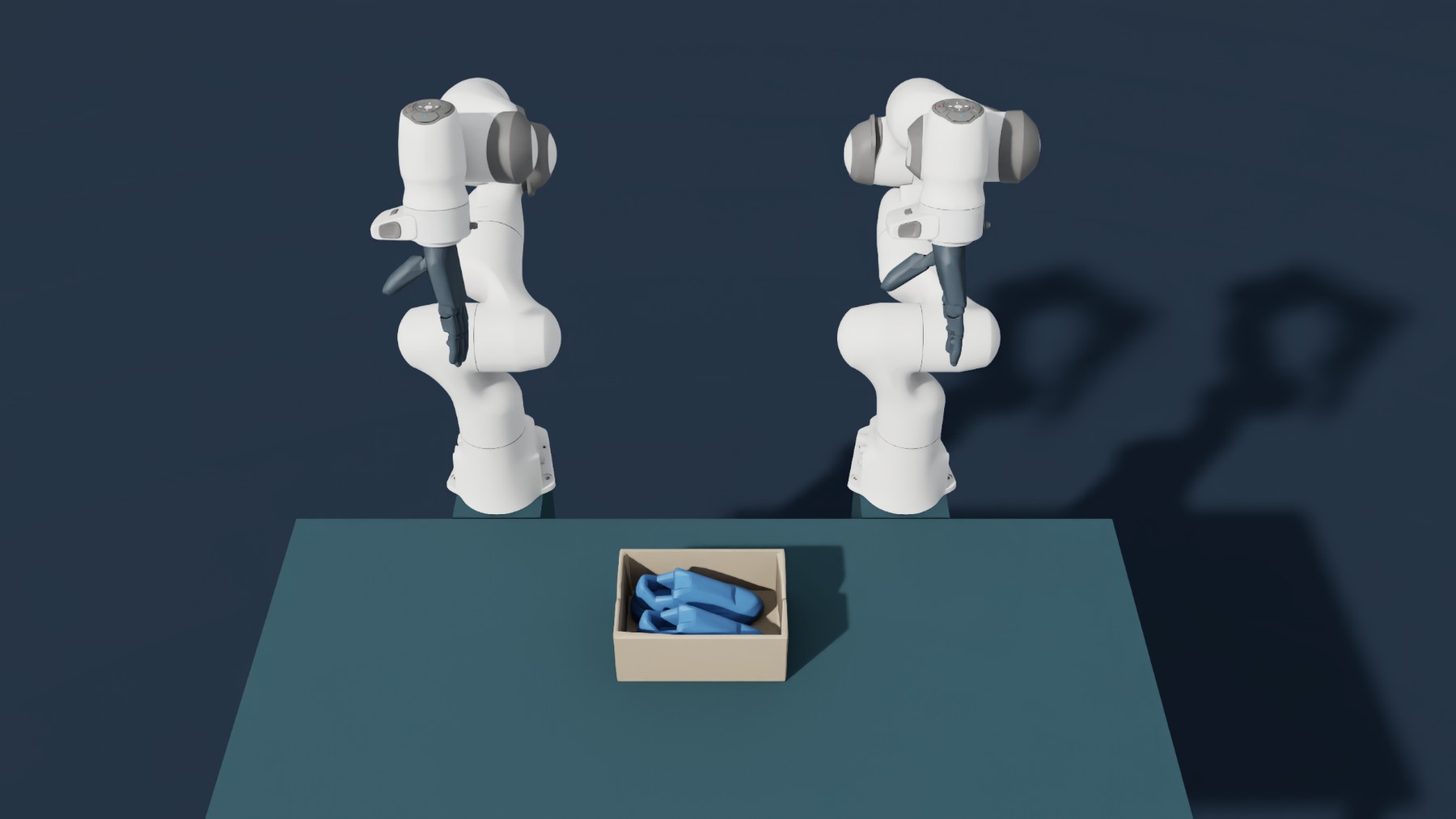}}}
\caption{\textbf{Terminal States From External Motion and Task Comparisons.} (a)--(c) Zero-penetration UR10e--Shadow goal configurations planned by \dexreach{} on CAMP benchmarks (0.64, 20.1, and 5.3~s). (d) Kinova--Allegro after \(180^\circ\) cube reorientation, release, and withdrawal (\(11.6^\circ\), 9.3~mm error). (e) Dual Franka--Ability completing RoboTwin Place Dual Shoes (left shoe 8.24~mm, \(7.27^\circ\); right shoe 1.2~mm, \(1.44^\circ\)).}
\label{fig:stills}
\end{figure*}

\subsubsection{In-Hand Cube Turn (Jacta)}
\label{sec:jacta}
We compared non-prehensile floating-palm search in Jacta~\cite{jacta2024} against whole-body prehensile reorientation in \dexreach{} on a shared 60~mm, 0.15~kg cube and \(180^\circ\) vertical-axis rotation goal across ten initializations. Jacta's unmodified MuJoCo Allegro planner (30 subgoals \(\times\) 30 steps, stopping below 20\% scaled goal error) met its internal stopping threshold in 8/10 runs (median 16.4~s) yet terminated a median \(83.6^\circ\) (max \(91.9^\circ\)) and 50.3~mm from the target, with zero runs within \(15^\circ\) and hand self-penetration up to 11.4~mm in 9/10 runs. On Kinova Gen3--Allegro in Isaac Lab (\(\mu=0.7\)), \dexreach{} (\(\mathrm{FM}\) ranking, median 62.5~s without rollout screening) completed full acquisition, \(180^\circ\) wrist rotation, placement, release, and withdrawal on 10/10 initializations with its first-ranked grasp (\(11.6^\circ\), 9.3~mm settled error; zero self-penetration in Jacta's MuJoCo collision model; \Cref{fig:stills}d). Decoupled selection succeeded only on its third-ranked grasp (\(11.5^\circ\), 9.5~mm), while static-capacity ranking completed 0/30 scheduled transfers.

\subsubsection{RoboTwin 2.0 Place Dual Shoes}
\label{sec:robotwin}
On the first 100 evaluation randomizations of RoboTwin~2.0~\cite{robotwin2} Place Dual Shoes (mapped at \(1.160\times\) horizontal span to dual Franka--Ability while preserving metric shoe/box geometry and verified against 2,110 official reference states), \dexreach{} applied \(\mathrm{FM}\) ranking, receptacle goal-pose filtering (\Cref{sec:placement}), Isaac Lab lift verification, and serial left-then-right scheduling (\Cref{sec:dual-schedule}; third of three rollouts scored). \dexreach{} completed 70/100 episodes (median errors 8.0~mm, \(5.6^\circ\); left shoe 92/100, right shoe 72/100 with 16 slips and 12 orientation misses of \(10\text{--}52^\circ\)), comparable in task difficulty to RoboTwin's SAPIEN scripted expert on its native robot (68/100; 44 shared successes; vs.\ 4\%--15\% for learned policies RDT and Pi0~\cite{robotwin2}; \Cref{fig:stills}e). Serial scheduling maintained \(\ge 46.4\)~mm inter-arm clearance, whereas uncoupled concurrent resampling overlapped arm spheres in all 100 episodes (median 93.4~mm).

\subsection{Manipulation Capabilities}
\label{sec:capabilities}
\begin{figure*}[t]
\centering
\setlength{\fboxrule}{0.8pt}
\setlength{\fboxsep}{0pt}
\subfloat[\(45^\circ\) Yaw]{\fbox{\includegraphics[width=0.190\textwidth]{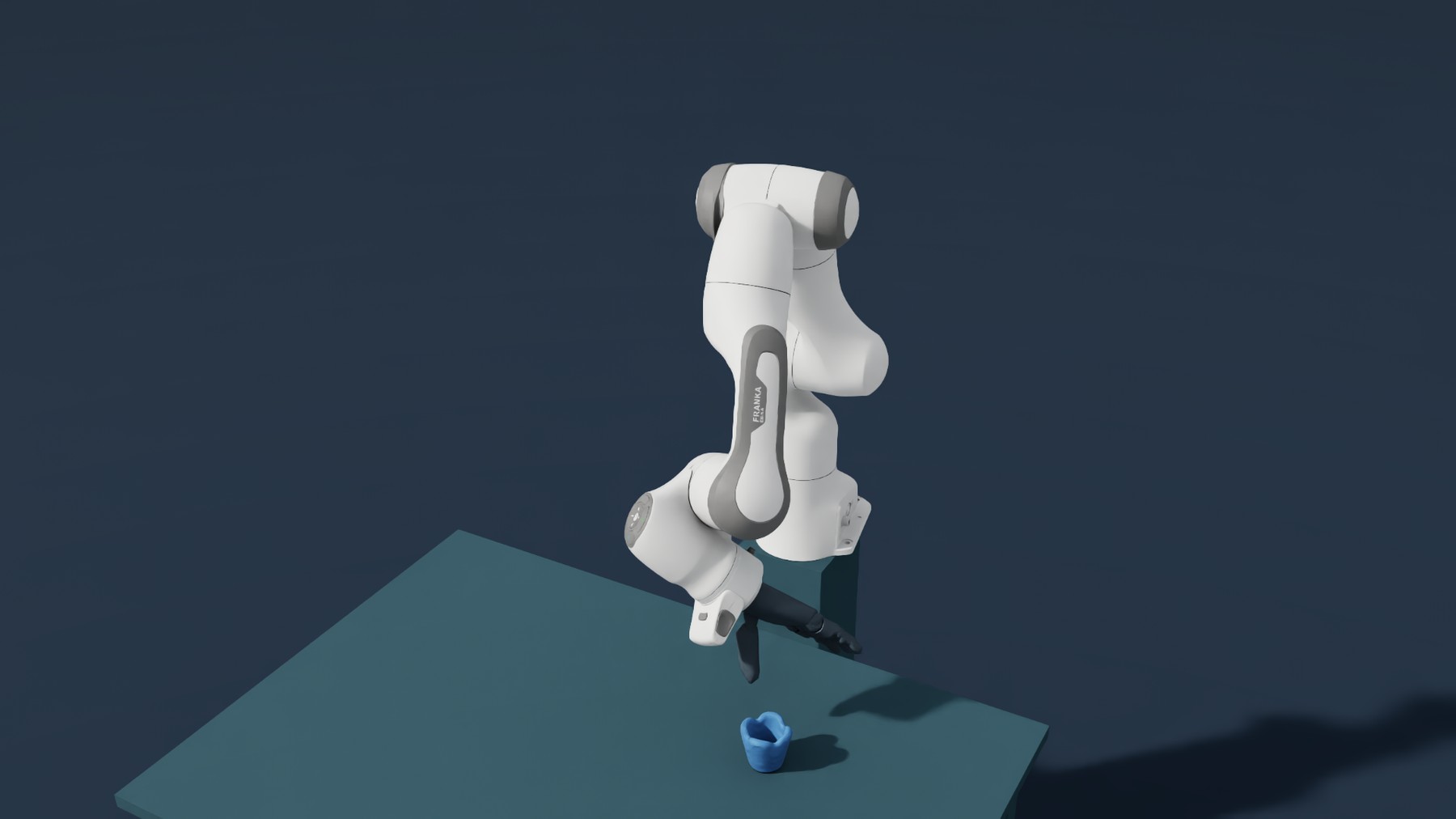}}}\hfill
\subfloat[\(30^\circ\) Tilt]{\fbox{\includegraphics[width=0.190\textwidth]{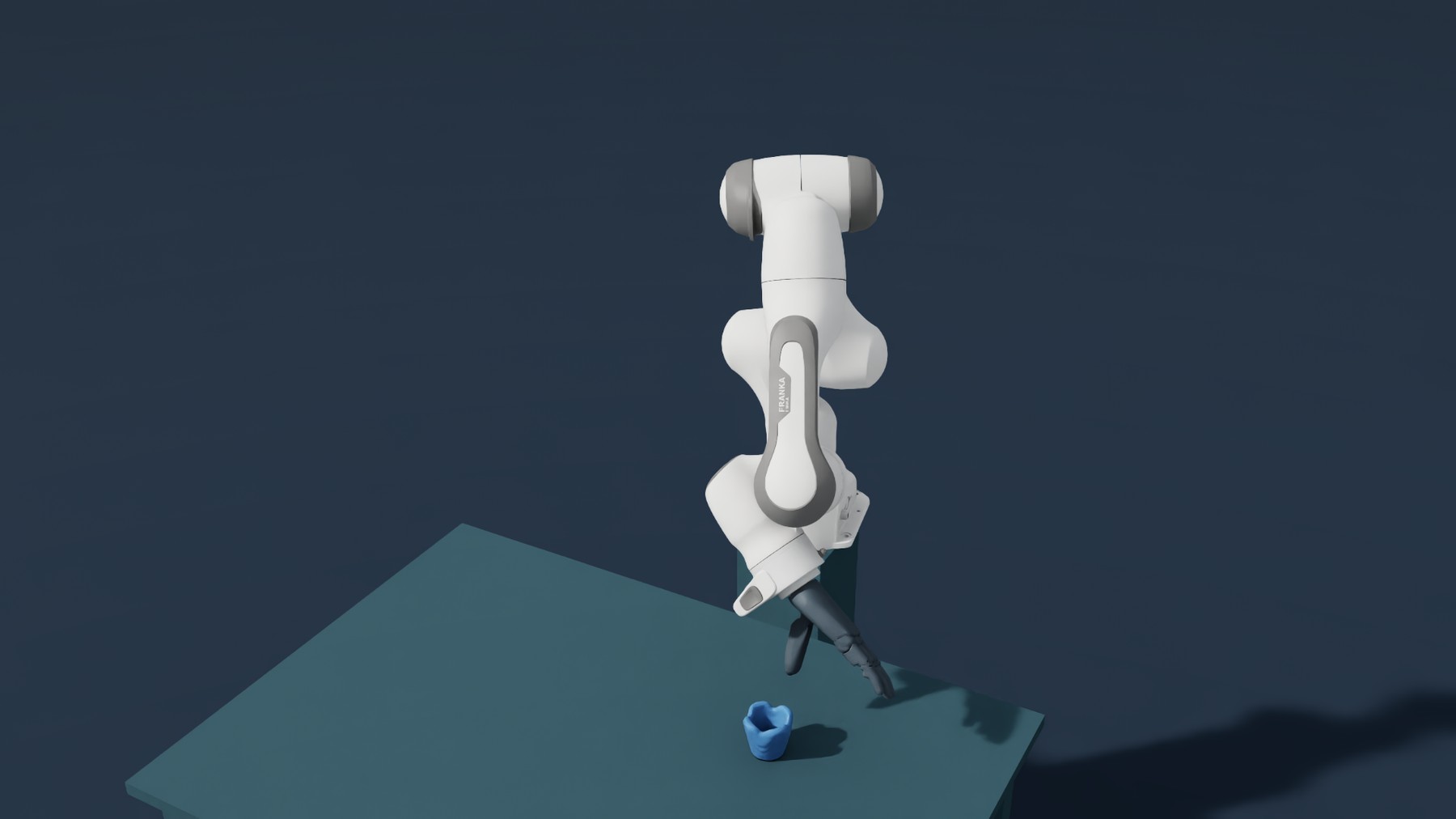}}}\hfill
\subfloat[Shared Box]{\fbox{\includegraphics[width=0.190\textwidth]{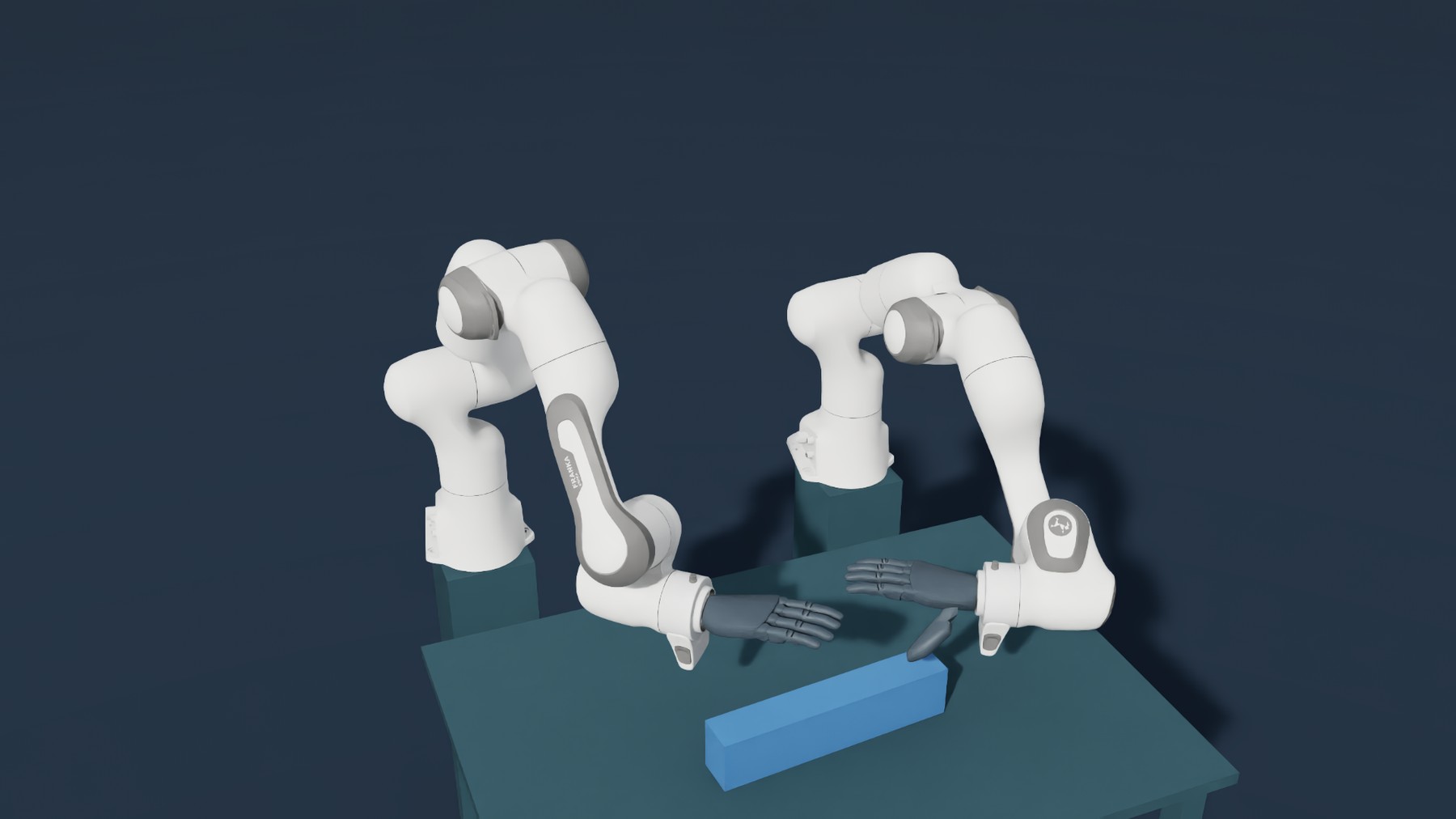}}}\hfill
\subfloat[G1--Dex3 \(6\times\) Load]{\fbox{\includegraphics[width=0.190\textwidth]{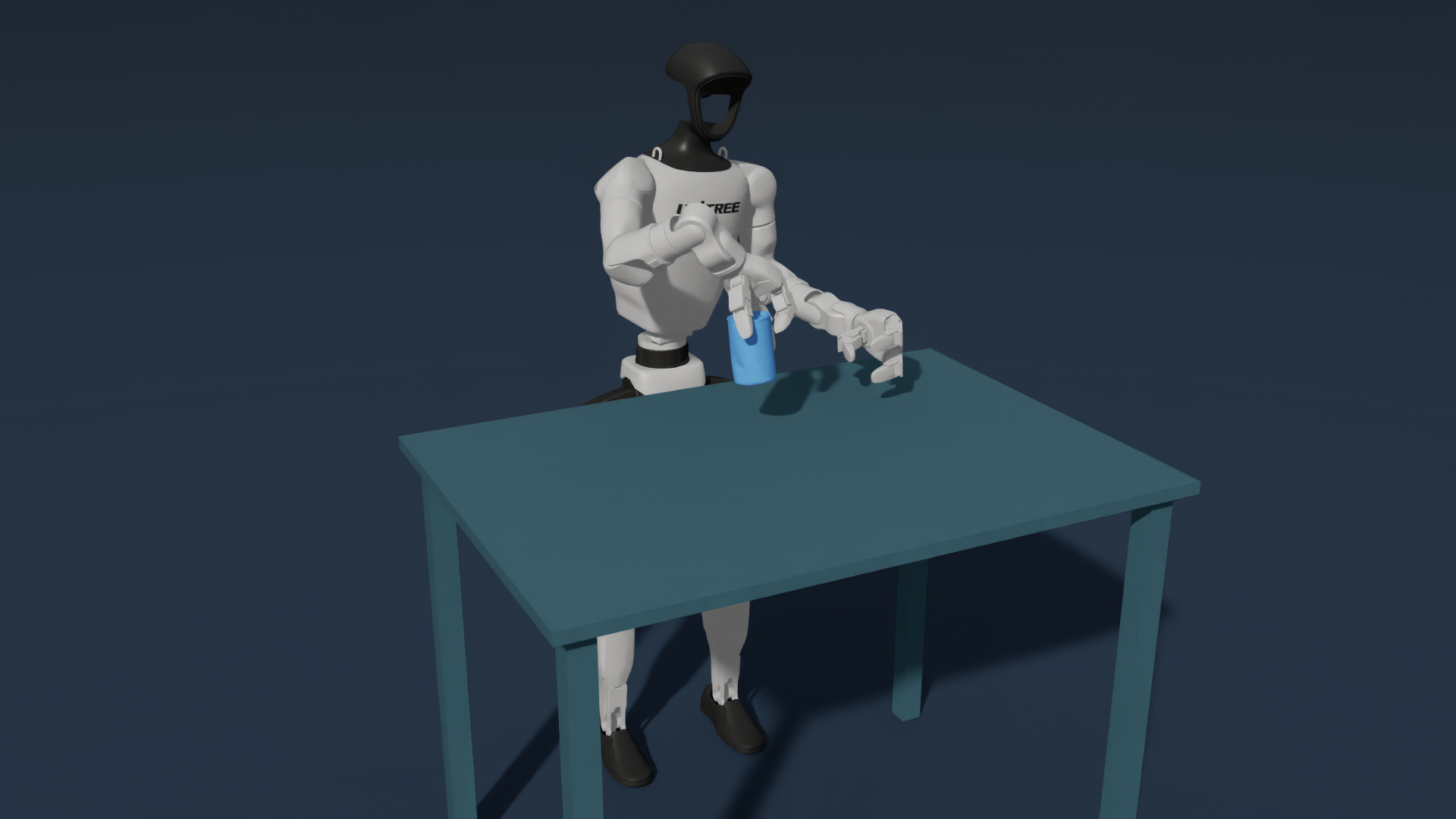}}}\hfill
\subfloat[Depth Registration]{\fbox{\includegraphics[width=0.190\textwidth]{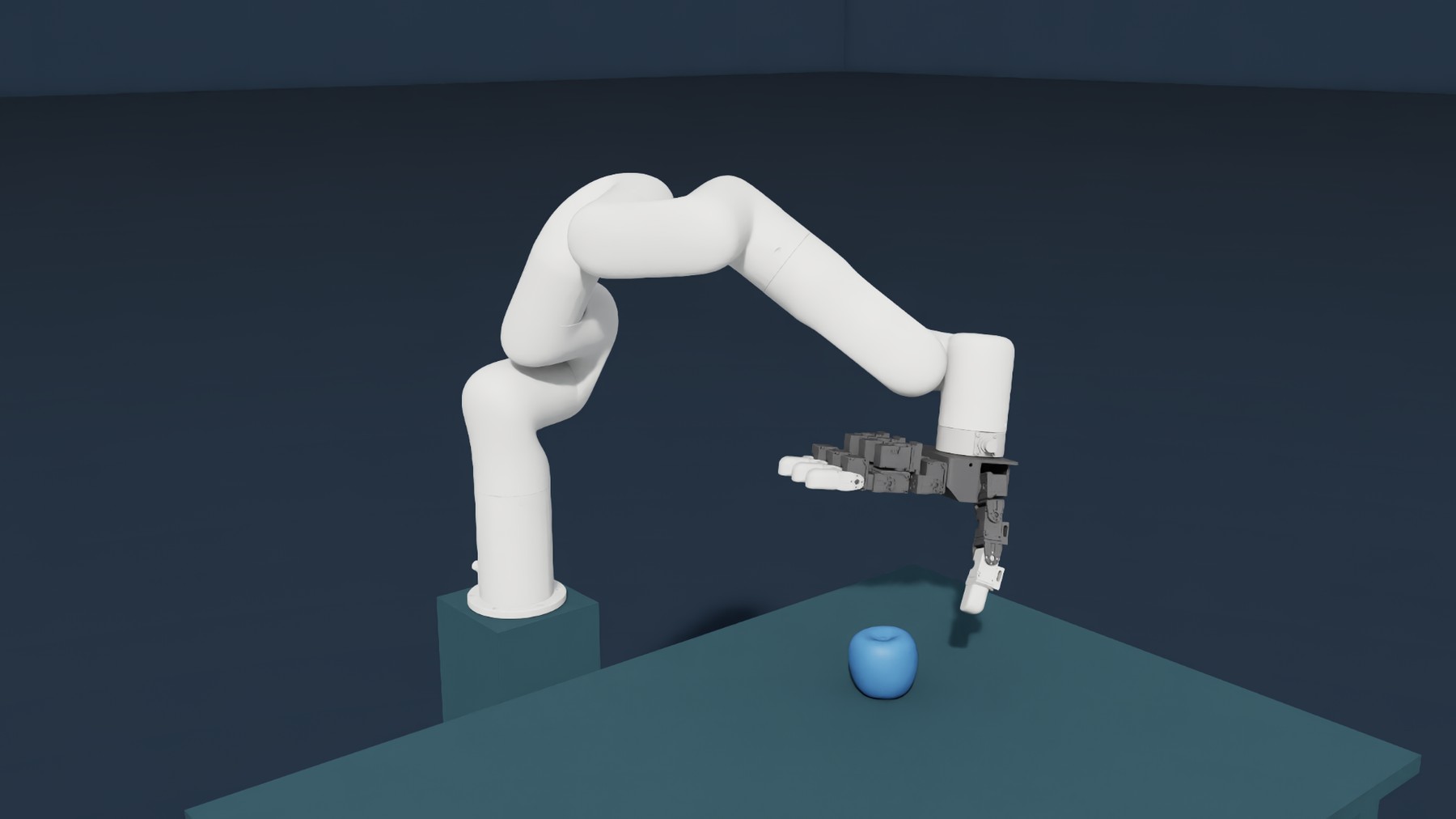}}}\\[3pt]
\subfloat[Serial Pair]{\fbox{\includegraphics[width=0.156\textwidth,trim=0 115bp 0 165bp,clip]{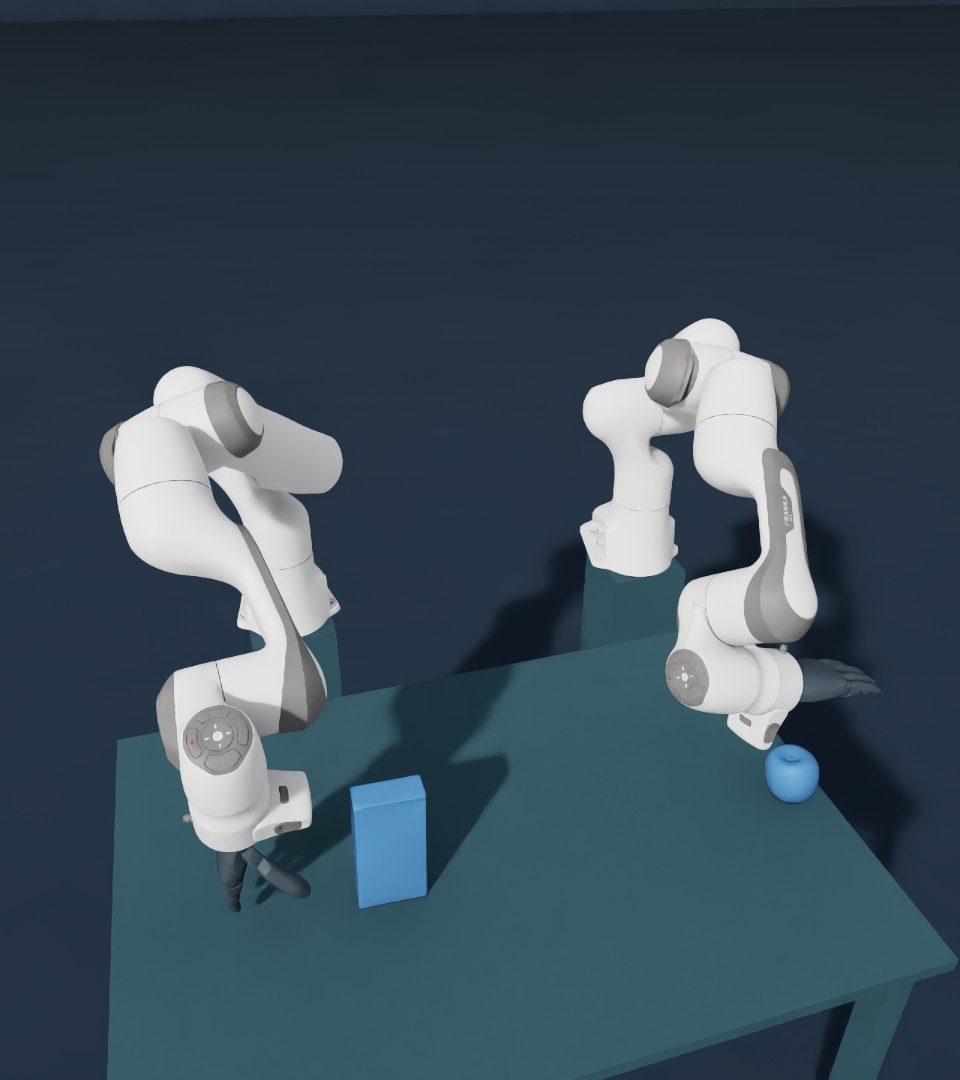}}}\hfill
\subfloat[Concurrent Pair]{\fbox{\includegraphics[width=0.156\textwidth,trim=0 115bp 0 165bp,clip]{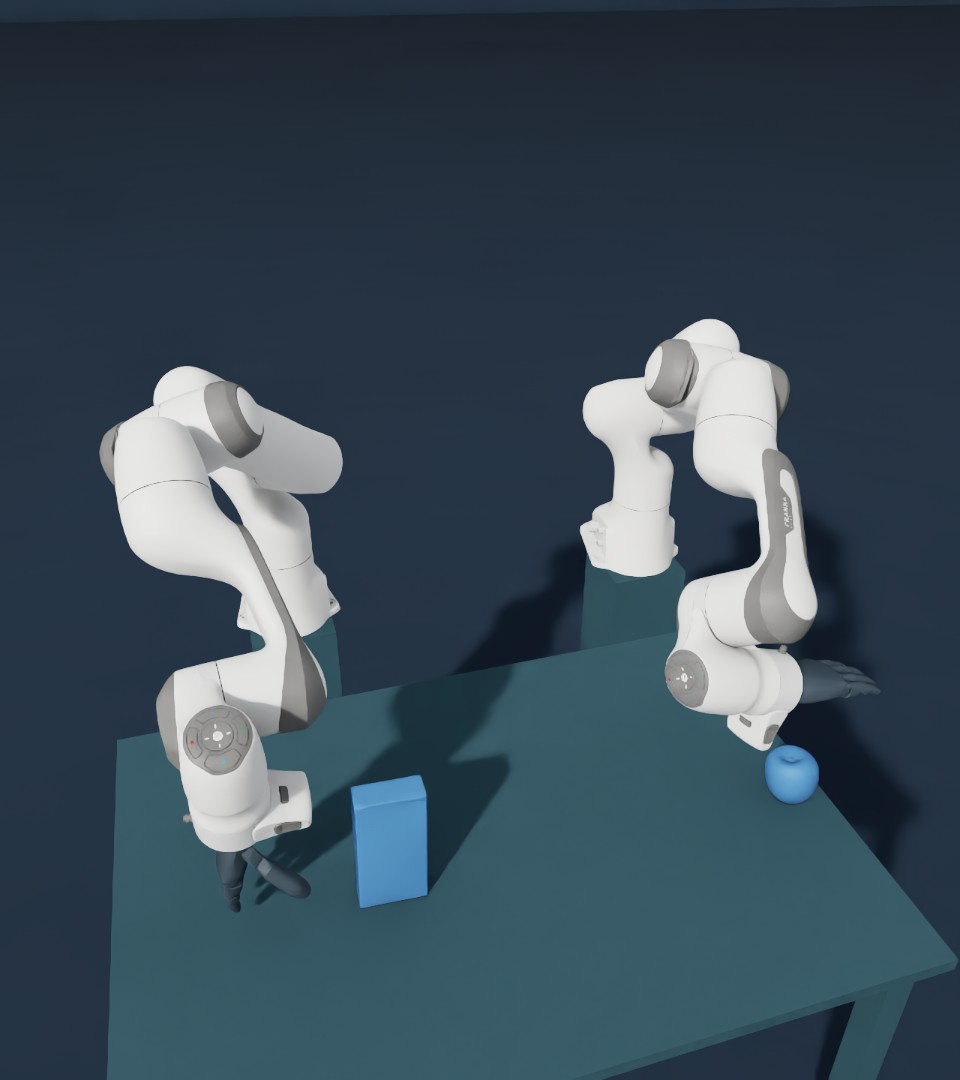}}}\hfill
\subfloat[Franka--LEAP]{\fbox{\includegraphics[width=0.156\textwidth,trim=0 150bp 0 130bp,clip]{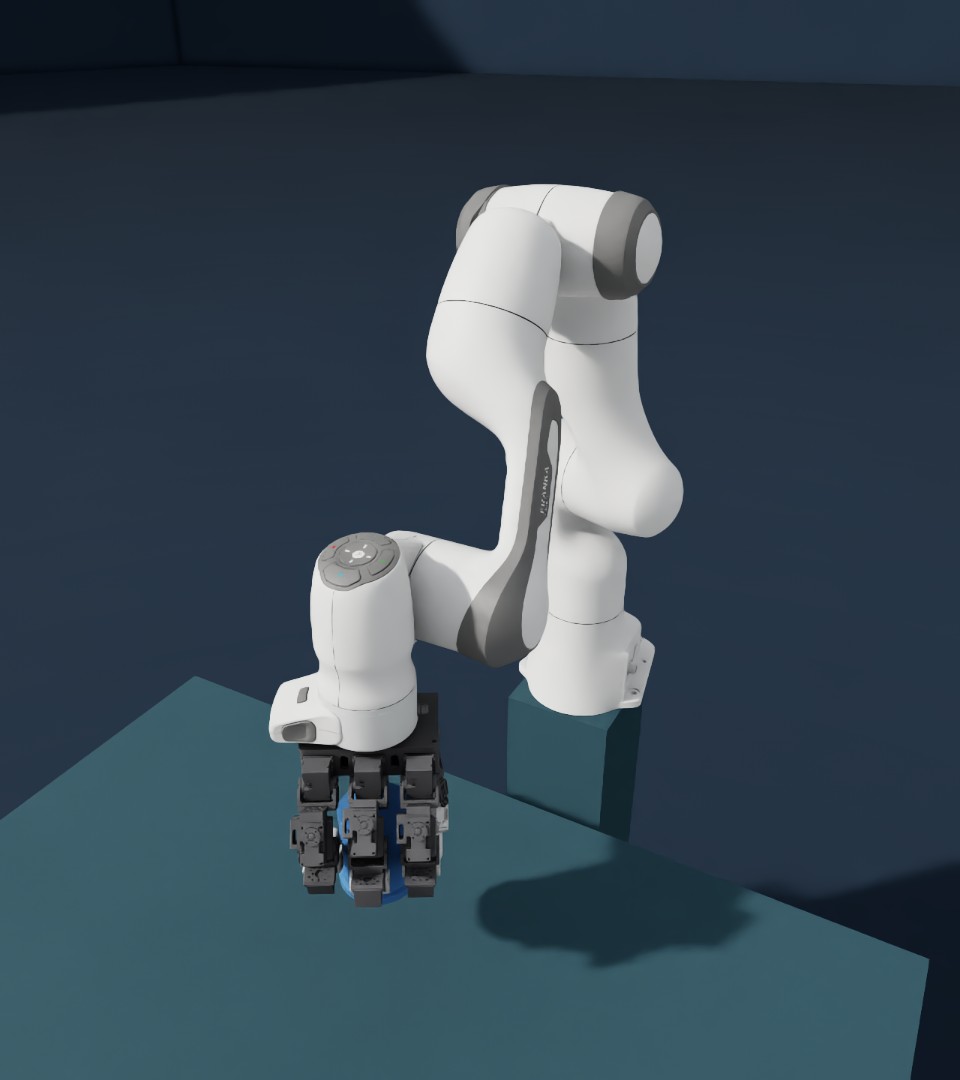}}}\hfill
\subfloat[xArm7--L6]{\fbox{\includegraphics[width=0.156\textwidth,trim=0 140bp 0 140bp,clip]{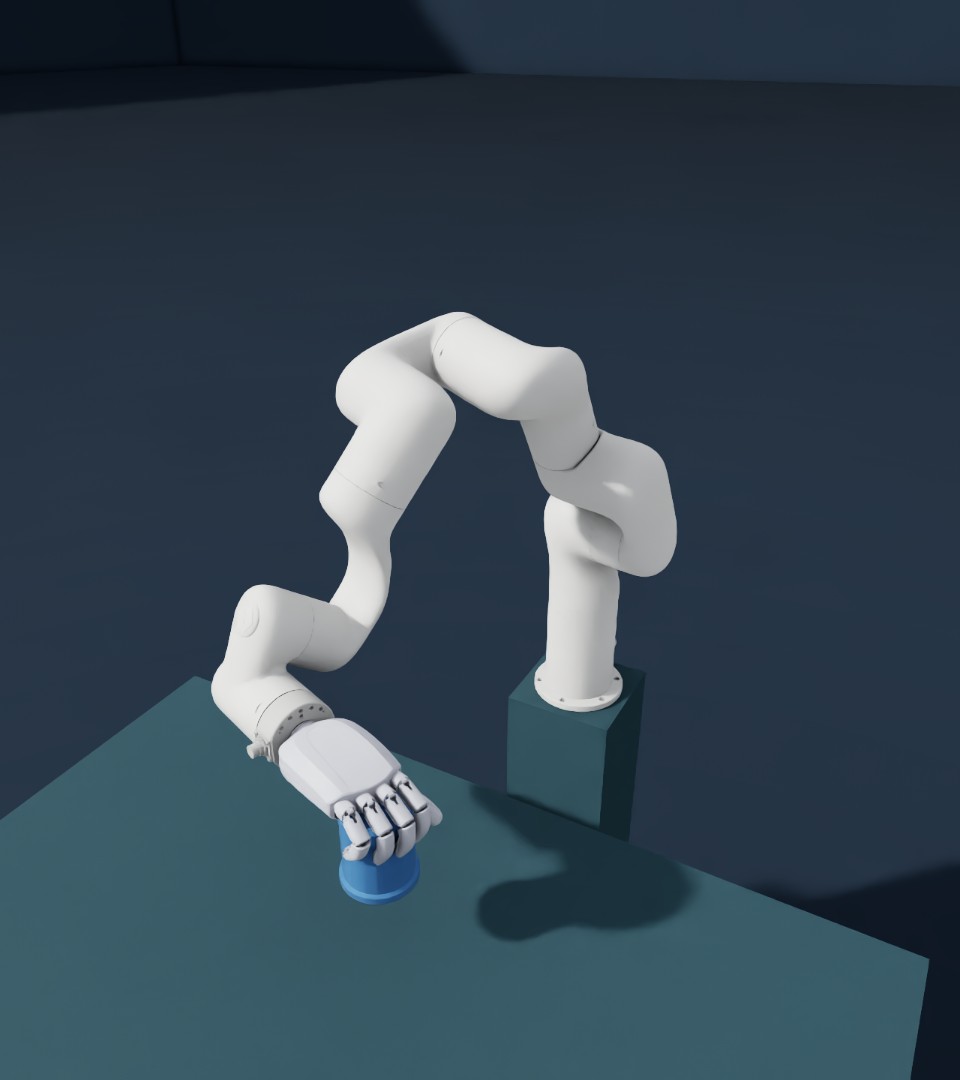}}}\hfill
\subfloat[Franka--Ability]{\fbox{\includegraphics[width=0.156\textwidth,trim=0 115bp 0 165bp,clip]{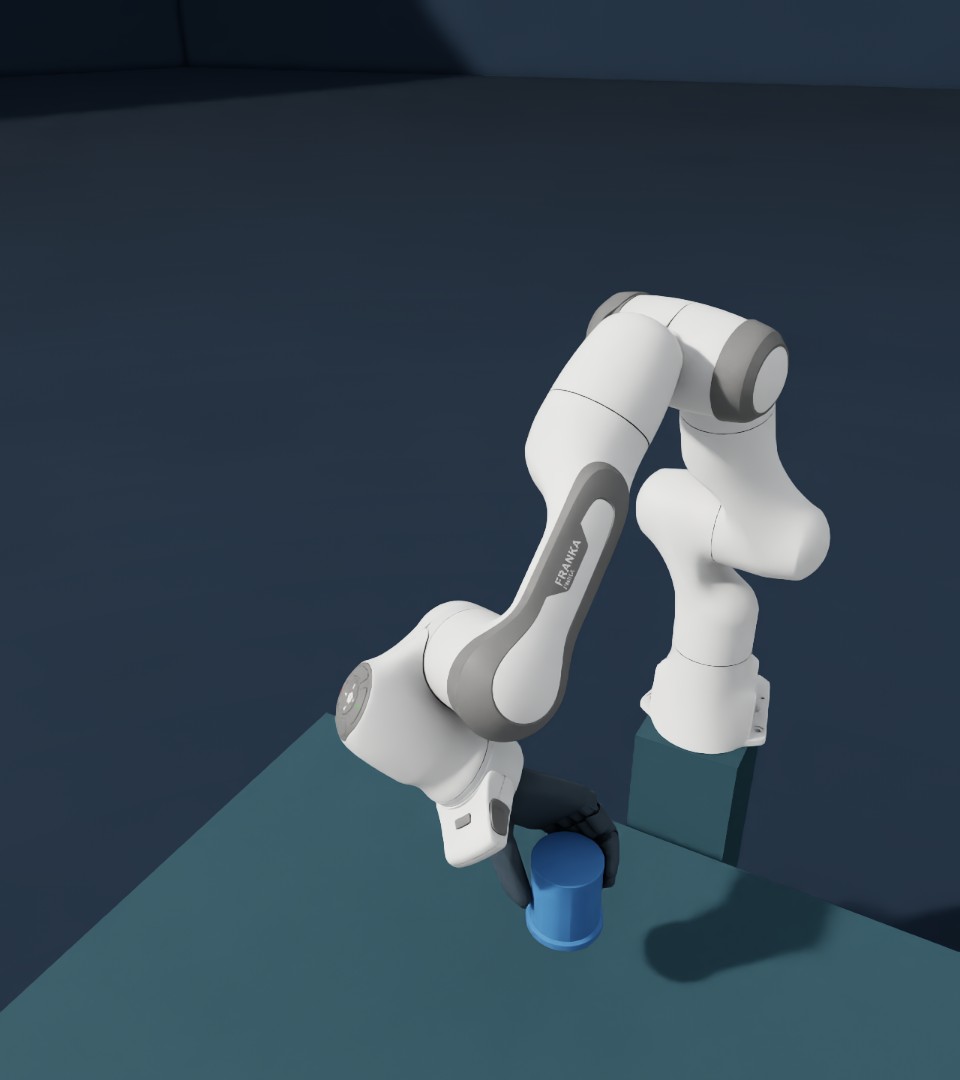}}}\hfill
\subfloat[FR3--LEAP]{\fbox{\includegraphics[width=0.156\textwidth,trim=0 115bp 0 165bp,clip]{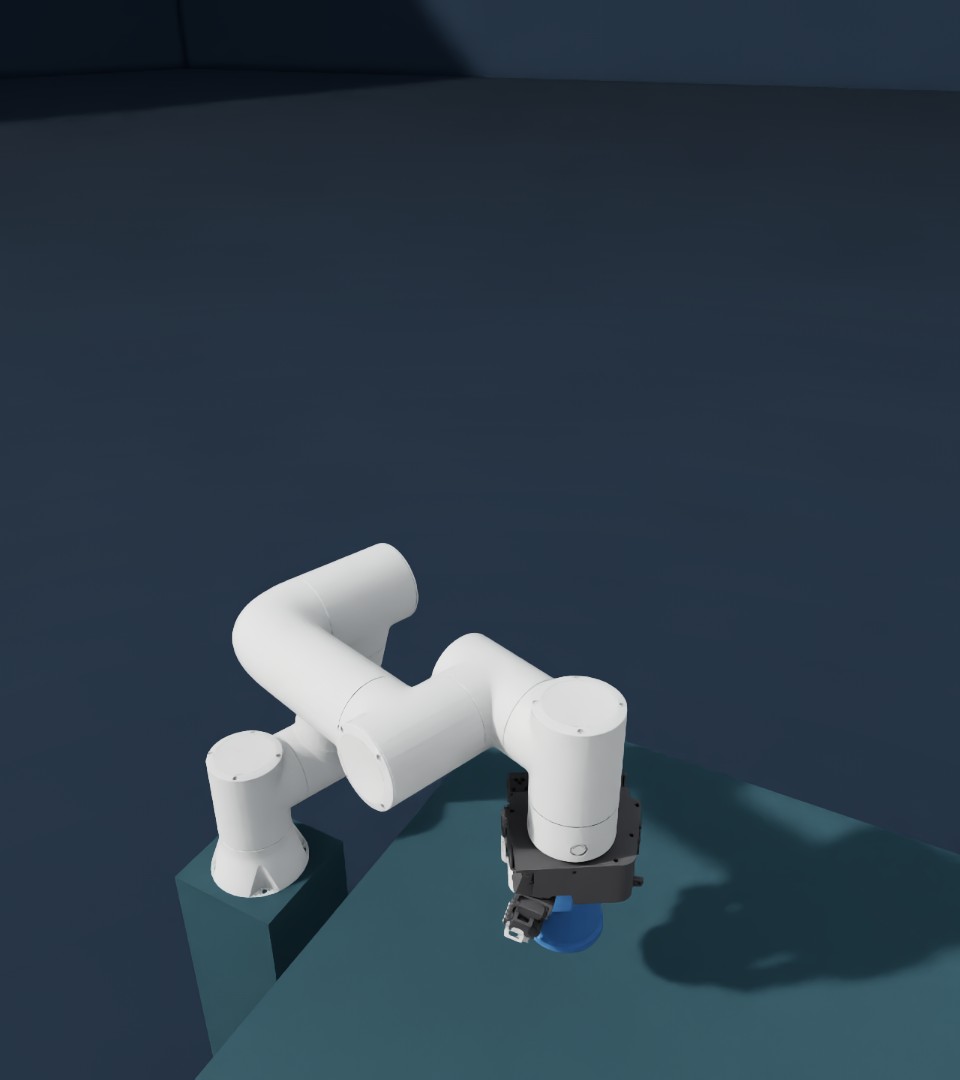}}}
\caption{\textbf{Terminal States Across Whole-Body Manipulation Capability Studies.} Top row: (a,~b) Franka--Ability transferring \texttt{EGAD\_B1} under a \(45^\circ\) terminal yaw goal (3.15~mm, \(9.48^\circ\) error) and \(30^\circ\) mid-transit tilt waypoint (3.35~mm, \(9.82^\circ\)); (c) dual Franka--Ability transporting a shared 0.4~kg box (3.01~mm, \(5.05^\circ\)); (d) pelvis-fixed Unitree G1--Dex3 sustaining a \(6\times\) downward load ramp (7.93~N) on a soup can; (e) xArm7--LEAP transferring a YCB apple from depth registration (14.2~mm error). Bottom row: (f,~g) dual Franka--Ability relocating an apple and sugar box under serial (12.04~s) and concurrent (6.44~s) schedules; (h)--(k) posture-certified grasps on an unseen DexGraspNet cylinder across four embodiments in the 1,000-object sweep.}
\label{fig:capability-stills}
\end{figure*}

Seven capability studies evaluate path-certified waypoint reorientation, cooperative dual-hand shared-load transport, serial versus concurrent bimanual scheduling, depth-registered bimanual key insertion, pelvis-fixed humanoid loaded holding, depth-registration sensitivity, and 1,000-object generalization (\Cref{tab:capabilities,fig:capability-stills}); end-to-end registration of a new arm--hand embodiment is detailed in \Cref{sec:onboarding}.

\begin{table*}[t]
\centering
\caption{Whole-Body Manipulation Capability Evaluations}
\label{tab:capabilities}
\small
\setlength{\tabcolsep}{4pt}
\begin{tabularx}{\textwidth}{@{}llYll@{}}
\toprule
Experiment & Assembly & Condition & Result & Counted unit\\
\midrule
Reorientation & Franka--Ability & Translation only & 34 / 37 / 36 of 72 & Scheduled transfers\\
 & & \(45^\circ\) final yaw & 34 / 34 / 33 of 72 & \\
 & & \(30^\circ\) mid-transport tilt & 27 / 31 / 31 of 72 & \\
 & xArm7--LEAP & Translation only & 29 / 26 / 26 of 72 & \\
 & & \(45^\circ\) final yaw & 22 / 19 / 16 of 72 & \\
 & & \(30^\circ\) mid-transport tilt & 18 / 17 / 15 of 72 & \\
\midrule
Shared object, two hands & dual Franka--Ability & Eight object variants, three starts, three scheduled pairs & 36/72 & Attempts\\
\midrule
Serial and concurrent schedules & dual Franka--Ability & Serial; concurrent & 39/72; 39/72 & Object pairs\\
 & dual A7--L6 & Serial; concurrent & 0/72; 0/72 & \\
\midrule
Loaded hold & G1--Dex3 & Lifted; held nominal load; held \(6\times\) ramp & 36; 23; 3 of 90 (37 simulated) & Scheduled transfers\\
\midrule
Held-out feasibility sweep & Franka--LEAP & Grasp-feasible; motion-feasible & 851; 787 of 2,000 & Queries\\
 & xArm7--L6 & & 838; 838 of 2,000 & \\
 & Franka--Ability & & 863; 860 of 2,000 & \\
 & FR3--LEAP & & 812; 708 of 2,000 & \\
 & All four & & 3,364; 3,193 of 8,000 & \\
\midrule
Camera pose estimate & xArm7--LEAP & True pose & 46/60; 82/120 & Executions\\
 & & Camera estimate & 48/64; 95/128 & \\
 & & Camera estimate with extrinsic error & 34/66; 56/132 & \\
\bottomrule
\end{tabularx}
\par\smallskip\noindent{\footnotesize Reorientation lists friction-margin ranking / decoupled baseline / static-capacity ranking on 72 scheduled transfers (24 objects, 1 seed). Camera-pose entries report nominal; perturbed completions.}
\end{table*}

\subsubsection{Reorientation in Transit}
\label{sec:reorientation}
Path-certified waypoint planning (\Cref{sec:waypoints}, \(\lambda_{\mathrm{path}}\ge 1\)) was evaluated on the 24-object cohort (one seed, \(\mu=0.7\), \(\le 15^\circ\) terminal tolerance). Franka--Ability completed 34/72 transfers under a \(45^\circ\) terminal yaw (matching translation-only) and 27/72 under a \(30^\circ\) mid-transit tilt; xArm7--LEAP completed 22/72 and 18/72 vs.\ 29/72 for translation alone (\Cref{tab:capabilities,fig:capability-stills}a--b), with median orientation errors of \(4.94^\circ\text{--}5.63^\circ\) and no statistically significant separation from decoupled selection under single-seed \(\mathrm{FM}\) ranking.

\subsubsection{Dual-Hand Shared-Object Transport}
\label{sec:shared-object}
For elongated objects exceeding single-hand aperture, each arm of dual Franka--Ability certified half-mass task wrenches on opposing object ends and tracked synchronized \(X_{WH}=X_{WO}X_{OH}\) waypoints (within 0.35~mm, \(0.03^\circ\)). Across 72 attempts (two \(36\)~cm and \(30\)~cm boxes plus flat and edge-standing YCB \texttt{bleach\_cleanser}, \texttt{sugar\_box}, and \texttt{cracker\_box}; 16--17~cm transport), cooperative grasps completed 36/72 through withdrawal with 3.0~mm median error (\Cref{fig:capability-stills}c; all 27 flat YCB poses lacked feasible grasps). Releasing the right hand dropped completion to 6/41 simulated trials (all \texttt{cracker\_box}), confirming bimanual load-sharing necessity.

\subsubsection{Serial and Concurrent Dual-Object Schedules}
\label{sec:pairs}
Across 72 two-object pairs formed from eight YCB meshes (\Cref{sec:dual-schedule}), both serial and concurrent schedules on dual Franka--Ability completed 39/72 pairs while concurrent execution cut median cycle duration by 47\% from 12.17 to 6.45~s (5.42~mm median error; \Cref{fig:capability-stills}f--g). Without the inter-arm separation constraints \eqref{eq:clearance} of Stage~3, independent kinematic arm plans overlapped in 18/66 planned pairs on Franka--Ability and crossed the midline on dual A7--L6 (0/72 completed; resolved via coupled Stage~3 optimization in \Cref{sec:dual-results}).

\subsubsection{Bimanual Key Insertion}
\label{sec:key-insertion}
\begin{figure*}[!b]
\centering
\input{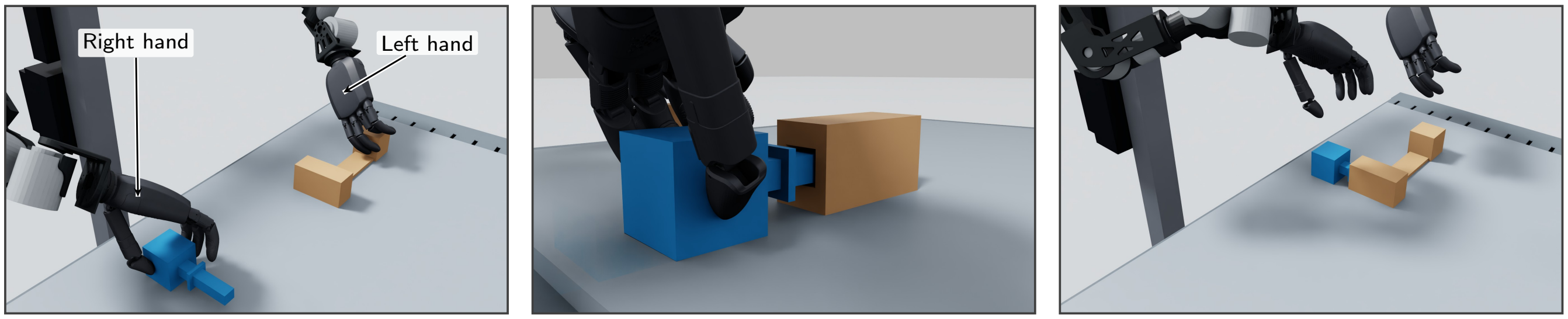}
\caption{\textbf{Depth-Registered Bimanual Key Insertion in MuJoCo.} (a) Left-hand stabilization of the unfixed housing during right-hand key capture, (b) aligned insertion along the depth-estimated slot axis, and (c) post-release dual-hand withdrawal.}
\label{fig:key-insertion}
\end{figure*}

In MuJoCo with dual noisy rendered depth views (1.5~mm axial noise at 0.7~m, 4\% dropout), the A7--L6 left hand stabilized an unfixed housing (\(24\times22\)~mm slot, 3~mm side clearance) while the right hand inserted an \(18\times16\)~mm key with phase-boundary depth refitting (\Cref{fig:key-insertion}). All 18 registered-housing trials succeeded across \(\pm 10\)~mm/\(\pm 5^\circ\) and \(\pm 25\)~mm/\(\pm 10^\circ\) resets, physical-rig initial poses, and a 3~N lateral load (0.19~mm peak housing shift; \Cref{tab:key-insertion}). Under a controlled 3~N lateral load ablation, active left-hand bracing limited peak housing drift to 0.63~mm and seated the key, whereas an unbraced housing drifted 26.4~mm and jammed; a single 1~mm-clearance trial failed only the noisy depth gate (0.283~mm true clearance).

\begin{table}[t]
\centering
\caption{Bimanual Key-Insertion Completion in MuJoCo}
\label{tab:key-insertion}
\small
\setlength{\tabcolsep}{3pt}
\begin{tabularx}{\linewidth}{@{}YcY@{}}
\toprule
Execution group & Completed & Condition\\
\midrule
Registered and perturbed placements & 8/8 & Nominal plus seven resets within \(\pm10\)~mm, \(\pm5^\circ\)\\
Held-out placements & 6/6 & Resets within \(\pm25\)~mm, \(\pm10^\circ\)\\
Placements recorded on physical rig & 2/2 & Physical poses initialize simulation\\
Lateral housing load & 1/1 & 3~N external lateral disturbance\\
Alternate grasp & 1/1 & Perturbed placement, second-ranked grasp\\
\midrule
Total, 3~mm-clearance housing & \textbf{18/18} & \\
\midrule
1~mm-clearance housing & 0/1 & Unloaded nominal placement (depth-gate false negative)\\
\bottomrule
\end{tabularx}
\end{table}

\subsubsection{G1--Dex3 Loaded Hold}
\label{sec:g1-dex3}
Coupling three waist, seven right-arm, and seven Dex3-1 hand coordinates on a pelvis-fixed Unitree G1 across ten cohort objects (90 scheduled queries; \Cref{tab:capabilities,fig:capability-stills}d) yielded 37 simulated plans (42 unverified on thin/wide meshes, 11 without grasp-acquisition paths): 36 completed a 10~cm lift, 23 sustained nominal task wrenches (median slip at \(2.1\times\) weight), and three soup-can grasps held a \(6\times\) downward load ramp (7.93~N).

\subsubsection{Transfer From a Camera Pose Estimate}
\label{sec:perception}
Planning 200~mm xArm7--LEAP transfers across six YCB objects from two noisy depth views (0.03~mm, \(0.71^\circ\) median registration error) matched ground-truth pose completion closely: 48/64 (75.0\%) nominal and 95/128 (74.2\%) perturbed vs.\ 46/60 (76.7\%) and 82/120 (68.3\%) (\Cref{tab:capabilities,fig:capability-stills}e). Adding 1.5~mm, \(0.3^\circ\) per-axis extrinsic calibration error elevated registration error to 7.7~mm and \(5.2^\circ\) and reduced completion to 34/66 (51.5\%) and 56/132 (42.4\%).

\subsubsection{Held-Out Feasibility Sweep}
\label{sec:heldout}
Across 8,000 queries on 1,000 unseen DexGraspNet meshes, four embodiments, and two starts (retaining nine non-watertight meshes in the denominator; \Cref{tab:capabilities,fig:capability-stills}h--k), 3,364 queries (42.1\%) yielded a posture-certified grasp and 3,193 (39.9\%) admitted a collision-free grasp-acquisition trajectory (94.9\% motion yield among grasp-feasible queries, up to 100\% on xArm7--L6).

\subsection{Fixed-Grasp Execution Studies}
\label{sec:fixed-grasp}
Holding synthesized grasp pools fixed isolates the execution-stage effects of rollout-based reranking, closed-loop initial-pose retargeting, and paired-knot force--motion co-optimization under held-out physical perturbations.

\subsubsection{Execution Protocol}
\label{sec:protocol}
All fixed-grasp experiments ran in Isaac Lab under held-out initial-pose (\(\le 5\)~mm disc, \(\pm 10^\circ\) yaw), friction (\([0.5,0.9]\)), and YCB mass (\([0.8,1.2]m_o\)) perturbations distinct from the unperturbed 177-object benchmark (\Cref{tab:protocol-details}). Open-loop nominal trials replayed planned references directly, whereas closed-loop trials applied 300-iteration damped-IK initial-pose retargeting (from ground-truth pose or observations corrupted by 2~mm, \(\pm 3^\circ\) uniform noise) and, for force-aware conditions, offline paired-knot contact-torque feedforward \eqref{eq:feedforward} (\(\Delta t=0.1\)~s knots). Completion required cumulative passage through acquisition, lift, transport, placement, release, withdrawal, and post-retreat settling (for both objects simultaneously in dual-arm trials).

\subsubsection{Single-Arm Object Relocation}
\label{sec:single-results}
\begin{figure*}[t]
\centering
\includegraphics[width=\linewidth]{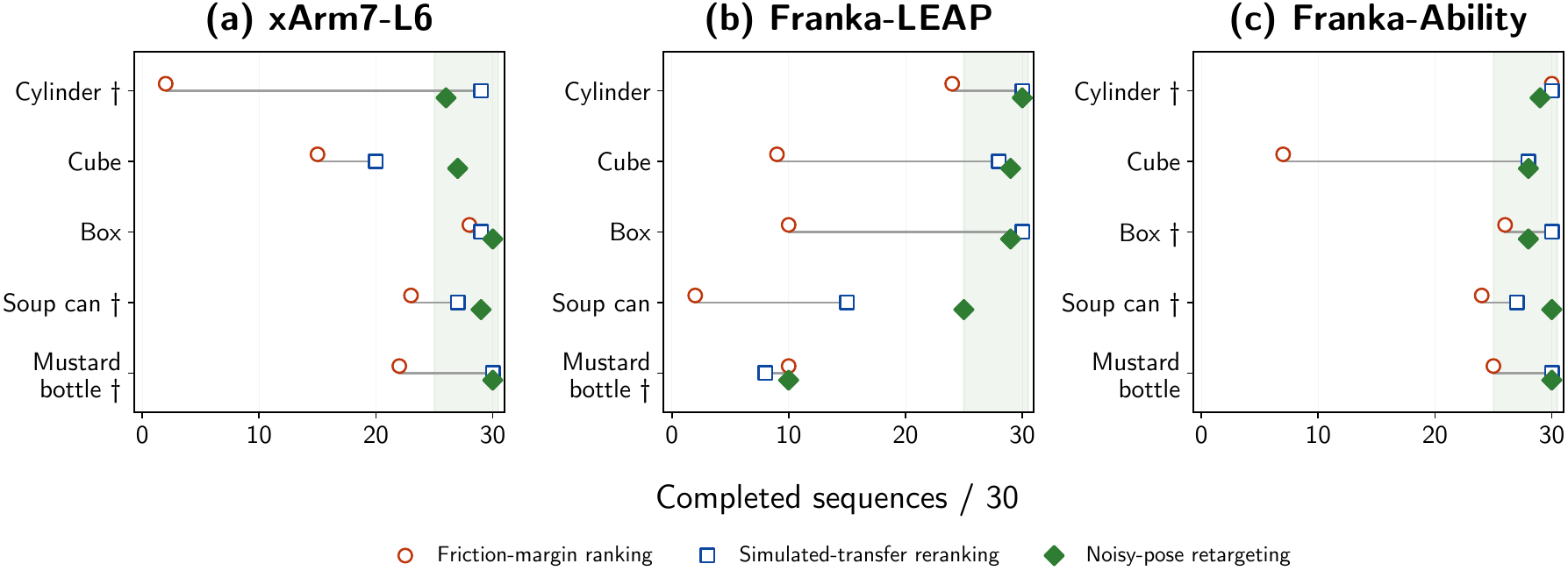}
\caption{\textbf{Rollout Reranking and Noisy Initial-Pose Retargeting.} Completed transfers out of 30 across 15 embodiment--object pairs (\Cref{tab:single}); the shaded band marks 25--30 completions and daggers (\(\dagger\)) indicate retargeting IK residuals above 1~mm or 1~mrad.}
\label{fig:selection-summary}
\vspace{0pt}
\end{figure*}

Across five objects (cylinder, cube, box, YCB soup can, and YCB mustard bottle) on xArm7--L6, Franka--LEAP, and Franka--Ability (2,048 surface points, eight rolls, ten grasps \(\times\) three perturbed replicates per pair; \Cref{tab:single,fig:selection-summary}), simulated-transfer reranking raised pooled completion from 257/450 (57.1\%, \(\mathrm{FM}\) ranking) to 391/450 (86.9\%). Adding initial-pose retargeting raised completion to 410/450 (91.1\%) under both exact and noisy pose estimates, bringing 14 of 15 assembly--object pairs to \(\ge 25/30\).

\begin{table*}[t]
\centering
\caption{Single-Arm Manipulation Under Held-Out Perturbations}
\label{tab:single}
\small
\setlength{\tabcolsep}{6pt}
\begin{tabular}{@{}llcccc@{}}
\toprule
Embodiment & Object & \shortstack{Friction-Margin\\Ranking} & \shortstack{Simulated-Transfer\\Reranking, Nominal Pose} & \shortstack{Retargeted Pose,\\Ground Truth} & \shortstack{Retargeted Pose,\\2 mm / \(3^\circ\) Noise}\\
\midrule
xArm7--L6 & Cylinder & 2/30 & \cellcolor{oursmint}\textbf{29/30} & \cellcolor{oursmint}24/30\(^{\dagger}\) & \cellcolor{oursmint}26/30\(^{\dagger}\)\\
 & Cube & 15/30 & \cellcolor{oursmint}20/30 & \cellcolor{oursmint}23/30 & \cellcolor{oursmint}\textbf{27/30}\\
 & Box & 28/30 & \cellcolor{oursmint}29/30 & \cellcolor{oursmint}\textbf{30/30} & \cellcolor{oursmint}\textbf{30/30}\\
 & Soup & 23/30 & \cellcolor{oursmint}27/30 & \cellcolor{oursmint}\textbf{30/30}\(^{\dagger}\) & \cellcolor{oursmint}29/30\(^{\dagger}\)\\
 & Mustard & 22/30 & \cellcolor{oursmint}\textbf{30/30} & \cellcolor{oursmint}\textbf{30/30}\(^{\dagger}\) & \cellcolor{oursmint}\textbf{30/30}\(^{\dagger}\)\\
\midrule
Franka--LEAP & Cylinder & 24/30 & \cellcolor{oursmint}\textbf{30/30} & \cellcolor{oursmint}\textbf{30/30} & \cellcolor{oursmint}\textbf{30/30}\\
 & Cube & 9/30 & \cellcolor{oursmint}28/30 & \cellcolor{oursmint}\textbf{30/30} & \cellcolor{oursmint}29/30\\
 & Box & 10/30 & \cellcolor{oursmint}\textbf{30/30} & \cellcolor{oursmint}\textbf{30/30} & \cellcolor{oursmint}29/30\\
 & Soup & 2/30 & \cellcolor{oursmint}15/30 & \cellcolor{oursmint}\textbf{26/30} & \cellcolor{oursmint}25/30\\
 & Mustard & \textbf{10/30} & \cellcolor{losssalmon}8/30 & \cellcolor{losssalmon}9/30\(^{\dagger}\) & \textbf{10/30}\(^{\dagger}\)\\
\midrule
Franka--Ability & Cylinder & \textbf{30/30} & \textbf{30/30} & \cellcolor{losssalmon}29/30\(^{\dagger}\) & \cellcolor{losssalmon}29/30\(^{\dagger}\)\\
 & Cube & 7/30 & \cellcolor{oursmint}28/30 & \cellcolor{oursmint}\textbf{30/30} & \cellcolor{oursmint}28/30\\
 & Box & 26/30 & \cellcolor{oursmint}\textbf{30/30} & \cellcolor{oursmint}29/30\(^{\dagger}\) & \cellcolor{oursmint}28/30\(^{\dagger}\)\\
 & Soup & 24/30 & \cellcolor{oursmint}27/30 & \cellcolor{oursmint}\textbf{30/30}\(^{\dagger}\) & \cellcolor{oursmint}\textbf{30/30}\(^{\dagger}\)\\
 & Mustard & 25/30 & \cellcolor{oursmint}\textbf{30/30} & \cellcolor{oursmint}\textbf{30/30} & \cellcolor{oursmint}\textbf{30/30}\\
\bottomrule
\end{tabular}
\par\smallskip\noindent{\footnotesize Completions through withdrawal out of 30 (10 grasps \(\times\) 3 perturbed replicates). Mint/salmon denote gains/losses vs.\ friction-margin ranking; \(\dagger\) marks retargeting IK residuals exceeding 1~mm or 1~mrad.}
\end{table*}

\subsubsection{Initial-Pose Retargeting and Force-Aware Execution}
\label{sec:executor-results}
Evaluating kinematic and force-aware tracking with and without initial-pose retargeting on the ten Franka--LEAP soup-can grasps (\Cref{tab:pose}) shows retargeting raised completion from 15/30 to 26/30 (kinematic) and from 12/30 to 26/30 (force-aware; 2.7--8.5~s solve time on RTX 5070 Ti). Without pose retargeting, force-aware tracking lifted 25/30 and transported 23/30 before losing objects at placement (12/30), where uncompensated pose offset is largest.

\begin{table}[!htb]
\centering
\caption{Stagewise Franka--LEAP Soup-Can Completion}
\label{tab:pose}
\small
\setlength{\tabcolsep}{2pt}
\resizebox{\linewidth}{!}{%
\begin{tabular}{@{}llrrrrr@{}}
\toprule
Method & Initial Pose & Lift & Transport & Place & Release & Withdrawal\\
\midrule
Kinematic & Nominal & 24 & 23 & 18 & 15 & 15\\
Force-aware & Nominal & \cellcolor{oursmint}25 & 23 & \cellcolor{losssalmon}12 & \cellcolor{losssalmon}12 & \cellcolor{losssalmon}12\\
Kinematic & Ground truth & \cellcolor{oursmint}\textbf{29} & \cellcolor{oursmint}\textbf{28} & \cellcolor{oursmint}\textbf{26} & \cellcolor{oursmint}\textbf{26} & \cellcolor{oursmint}\textbf{26}\\
Force-aware & Ground truth & \cellcolor{oursmint}27 & \cellcolor{oursmint}26 & \cellcolor{oursmint}\textbf{26} & \cellcolor{oursmint}\textbf{26} & \cellcolor{oursmint}\textbf{26}\\
\bottomrule
\end{tabular}}
\par\smallskip\noindent{\footnotesize Cumulative stage completions out of 30 (10 grasps \(\times\) 3 replicates). Mint/salmon denote counts above/below nominal kinematic tracking.}
\end{table}

\begin{figure}[!t]
\centering
\includegraphics[width=\linewidth]{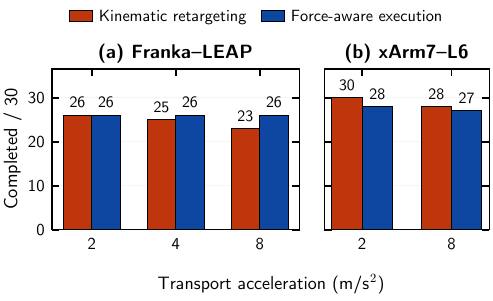}
\caption{\textbf{Completion Under Increasing Transport Acceleration.} Perturbed \texttt{tomato\_soup\_can} completions out of 30 with ground-truth pose retargeting (\Cref{tab:acceleration}).}
\label{fig:acceleration-summary}
\end{figure}

Dynamic transport exposes inertial wrenches that quasi-static tracking cannot anticipate. As prescribed transport acceleration increased under ground-truth initial-pose retargeting, force-aware execution with full RNEA inverse dynamics and support-height equalities held Franka--LEAP completion at 26/30 across 2, 4, and 8~m/s\(^2\), whereas kinematic retargeting declined from 26/30 to 25/30 and 23/30 (\Cref{tab:acceleration,fig:acceleration-summary}; horizons shortened from 307 to 274 and 252 control steps at 60~Hz). Removing support-height equalities at 8~m/s\(^2\) dropped force-aware completion to 15/30 (quasi-static) and 13/30 (full RNEA), isolating the stabilizing role of support-height transcription. On xArm7--L6 (328 and 272 control steps at 2 and 8~m/s\(^2\)), kinematic retargeting remained slightly higher at 30/30 vs.\ 28/30 and 28/30 vs.\ 27/30.

\begin{table}[!htb]
\centering
\caption{Soup-Can Completion Across Prescribed Transport Accelerations}
\label{tab:acceleration}
\small
\setlength{\tabcolsep}{4pt}
\begin{tabular}{@{}lrrr@{}}
\toprule
Embodiment & \shortstack{Acceleration\\(m/s\(^2\))} & Kinematic & Force-Aware\\
\midrule
Franka--LEAP & 2 & \textbf{26} & \textbf{26}\\
 & 4 & \cellcolor{losssalmon}25 & \cellcolor{oursmint}\textbf{26}\\
 & 8 & \cellcolor{losssalmon}23 & \cellcolor{oursmint}\textbf{26}\\
xArm7--L6 & 2 & \cellcolor{oursmint}\textbf{30} & \cellcolor{losssalmon}28\\
 & 8 & \cellcolor{oursmint}\textbf{28} & \cellcolor{losssalmon}27\\
\bottomrule
\end{tabular}
\par\smallskip\noindent{\footnotesize Completions out of 30 under held-out perturbations with ground-truth pose retargeting; force-aware tracking uses full RNEA and support-height equalities.}
\end{table}

\subsubsection{A7--L6 Dual-Object Scheduling}
\label{sec:dual-results}
Concurrent dual-arm execution reduces cycle duration only when inter-arm separation and coupled contact loads remain satisfied. Across nine fixed grasp pairs on dual A7--L6 transporting a cylinder (left hand) and soup can (right hand) by 12~cm horizontally (\Cref{sec:dual-schedule}), concurrent scheduling halved nominal simulated cycle time from 17.4 to 8.9~s while increasing joint completion from 5/9 (serial) to 7/9 (concurrent kinematic) and 8/9 (concurrent force-aware; \Cref{tab:dual}). Paired-knot 26-DoF optimization over 321 control steps enforced per-object contact schedules alongside \(d_{HH}^{\min}=8\)~cm and \(d_{OO}^{\min}=10\)~cm \eqref{eq:clearance}, converging in 9.0--31.2~s per pair (scaled constraint violations 0.008--0.024, minimum hand-link distances 11.5--15.0~cm).

\begin{table}[!htb]
\centering
\caption{Nominal Dual-Object Execution on Dual A7--L6}
\label{tab:dual}
\small
\setlength{\tabcolsep}{3pt}
\begin{tabularx}{\linewidth}{@{}Ycccc@{}}
\toprule
Execution Method & Cylinder & Soup & Both & Cycle (s)\\
\midrule
Serial, fixed per-arm motions & \textbf{9/9} & \cellcolor{losssalmon}5/9 & \cellcolor{losssalmon}5/9 & \cellcolor{losssalmon}17.4\\
Concurrent, kinematic & \textbf{9/9} & 7/9 & 7/9 & \cellcolor{oursmint}\textbf{8.9}\\
Concurrent, force-aware & \textbf{9/9} & \cellcolor{oursmint}\textbf{8/9} & \cellcolor{oursmint}\textbf{8/9} & \cellcolor{oursmint}\textbf{8.9}\\
\bottomrule
\end{tabularx}
\par\smallskip\noindent{\footnotesize Completions across 9 fixed cylinder/soup-can grasp pairs; Cycle reports simulated duration excluding offline optimization.}
\end{table}

\begin{figure*}[t]
\centering
\includegraphics[width=\linewidth]{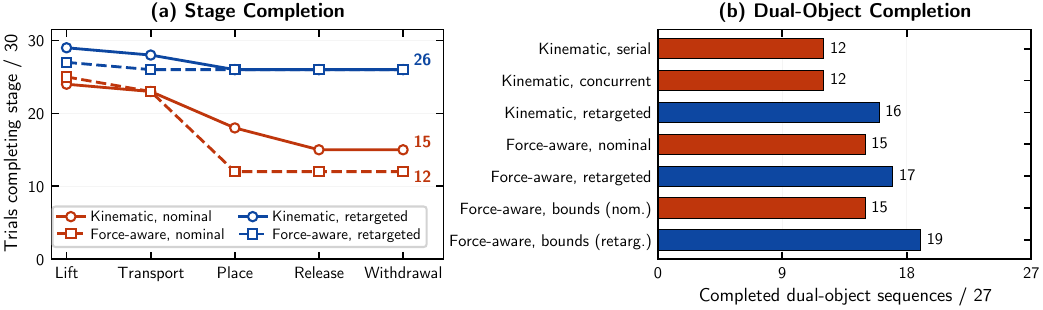}
\caption{\textbf{Initial-Pose Retargeting and Paired-Knot Force-Aware Execution Under Perturbation.} Red denotes open-loop nominal-pose references and blue denotes ground-truth initial-pose retargeting through withdrawal. (a) Stagewise Franka--LEAP soup-can completions out of 30 (\Cref{tab:pose}). (b) Concurrent dual-object completions out of 27 on Dual A7--L6 (\Cref{tab:dual-perturbed}); `bounds' optimizes contact forces at \(\mu=0.5\) and \(1.2\times\) can mass.}
\label{fig:execution-summary}
\vspace{4pt}
\end{figure*}

Under held-out perturbations (27 rollouts across the nine pairs), ground-truth pose retargeting and conservative uncertainty-bound contact planning (\(\mu=0.5\), \(1.2\times\) can mass) progressively increased joint completion from 12/27 (serial and concurrent kinematic) to 16/27 (retargeted kinematic), 17/27 (retargeted nominal force-aware), and 19/27 (retargeted uncertainty-bounded force-aware; \Cref{tab:dual-perturbed,fig:execution-summary}), trading two cylinder completions (25 to 23) for four can completions (18 to 22).

\begin{table}[!htb]
\centering
\caption{Perturbed Dual-Object Execution on Dual A7--L6}
\label{tab:dual-perturbed}
\small
\setlength{\tabcolsep}{3pt}
\begin{tabularx}{\linewidth}{@{}Yrrr@{}}
\toprule
Execution Method & Cylinder & Soup & Both\\
\midrule
Serial, fixed per-arm motions & 19 & 19 & \cellcolor{losssalmon}12\\
Concurrent, kinematic & \cellcolor{losssalmon}18 & 17 & \cellcolor{losssalmon}12\\
Concurrent, kinematic + retargeting & 21 & 18 & 16\\
Concurrent, force-aware, nominal parameters & \cellcolor{oursmint}\textbf{26} & \cellcolor{losssalmon}16 & 15\\
Concurrent, force-aware + retargeting, nominal parameters & 25 & 18 & 17\\
Concurrent, force-aware, uncertainty bounds & 22 & 19 & 15\\
Concurrent, force-aware + retargeting, uncertainty bounds & 23 & \cellcolor{oursmint}\textbf{22} & \cellcolor{oursmint}\textbf{19}\\
\bottomrule
\end{tabularx}
\par\smallskip\noindent{\footnotesize Completions out of 27 (9 pairs \(\times\) 3 replicates); uncertainty-bound force plans use \(\mu=0.5\) and \(1.2\times\) soup-can mass.}
\end{table}

\subsubsection{Repeated Perturbations of Fixed Grasps}
\label{sec:repeated-results}
Repeating both fixed-grasp studies across three independent perturbation randomizations with ground-truth pose retargeting (\Cref{tab:repeated}) yielded 53/81 pooled dual-object completions for uncertainty-bounded force-aware tracking (cylinder 67/81, soup can 61/81) versus 40/81 for kinematic retargeting, outperforming kinematic execution in every randomization. On nominal-acceleration single-arm Franka--LEAP soup-can transfers, kinematic and quasi-static force-aware tracking performed comparably (78/90 vs.\ 76/90), confirming that explicit contact-force co-optimization specifically benefits coupled bimanual and high-acceleration regimes.

\begin{table*}[t]
\centering
\caption{Fixed-Grasp Completion Across Independent Perturbation Sets}
\label{tab:repeated}
\small
\setlength{\tabcolsep}{4pt}
\begin{tabular}{@{}lrrrrrr@{}}
\toprule
 & \multicolumn{2}{c}{Franka--LEAP Soup} & \multicolumn{2}{c}{Dual-Object Both} & \multicolumn{2}{c}{Dual-Object, Force-Aware}\\
\cmidrule(lr){2-3}\cmidrule(lr){4-5}\cmidrule(l){6-7}
Perturbation Set & Kinematic & Force-Aware & Kinematic & Force-Aware & Cylinder & Soup\\
\midrule
Set 1 & 26/30 & \cellcolor{oursmint}\textbf{26/30} & \cellcolor{oursmint}\textbf{16/27} & \cellcolor{oursmint}\textbf{19/27} & \cellcolor{oursmint}\textbf{23/27} & \cellcolor{oursmint}\textbf{22/27}\\
Set 2 & \cellcolor{losssalmon}24/30 & \cellcolor{oursmint}\textbf{26/30} & 13/27 & 18/27 & \cellcolor{losssalmon}21/27 & 21/27\\
Set 3 & \cellcolor{oursmint}\textbf{28/30} & \cellcolor{losssalmon}24/30 & \cellcolor{losssalmon}11/27 & \cellcolor{losssalmon}16/27 & \cellcolor{oursmint}\textbf{23/27} & \cellcolor{losssalmon}18/27\\
\midrule
\textbf{Pooled} & \textbf{78/90} & \textbf{76/90} & \textbf{40/81} & \textbf{53/81} & \textbf{67/81} & \textbf{61/81}\\
\bottomrule
\end{tabular}
\par\smallskip\noindent{\footnotesize Completions through withdrawal under ground-truth initial-pose retargeting; dual-object force-aware plans use \(\mu=0.5\) and \(1.2\times\) can mass. Mint/salmon mark per-column maxima/minima across sets.}
\end{table*}

\subsubsection{G1--Dex3 Box Lift and Franka--Ability Demonstrations}
\label{sec:g1-box}
\label{sec:ability-demos}
\begin{figure*}[t]
\centering
\setlength{\fboxrule}{0.8pt}
\setlength{\fboxsep}{0pt}
\subfloat[Approach]{\fbox{\includegraphics[width=.238\linewidth]{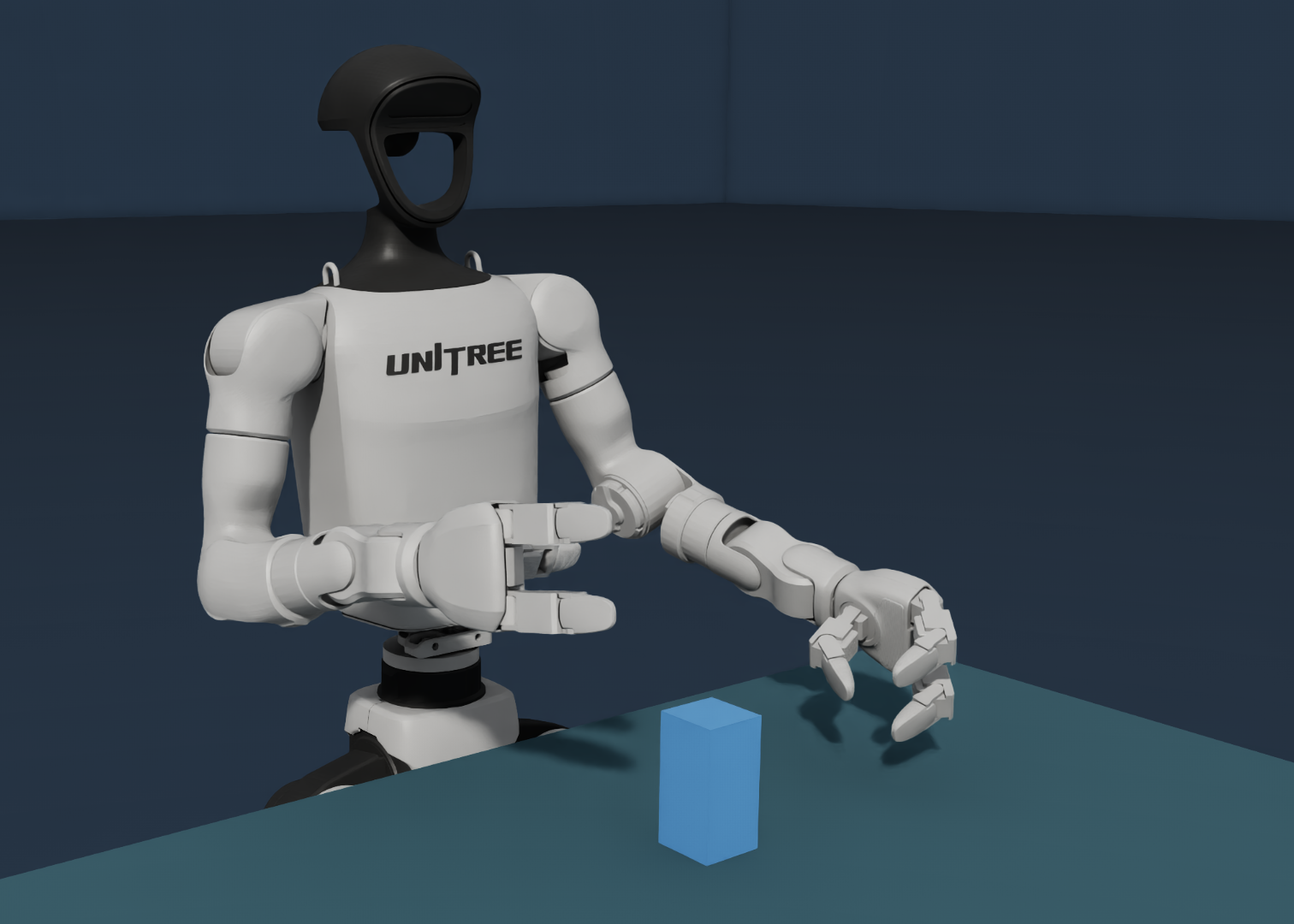}}}\hfill
\subfloat[Finger Closure]{\fbox{\includegraphics[width=.238\linewidth]{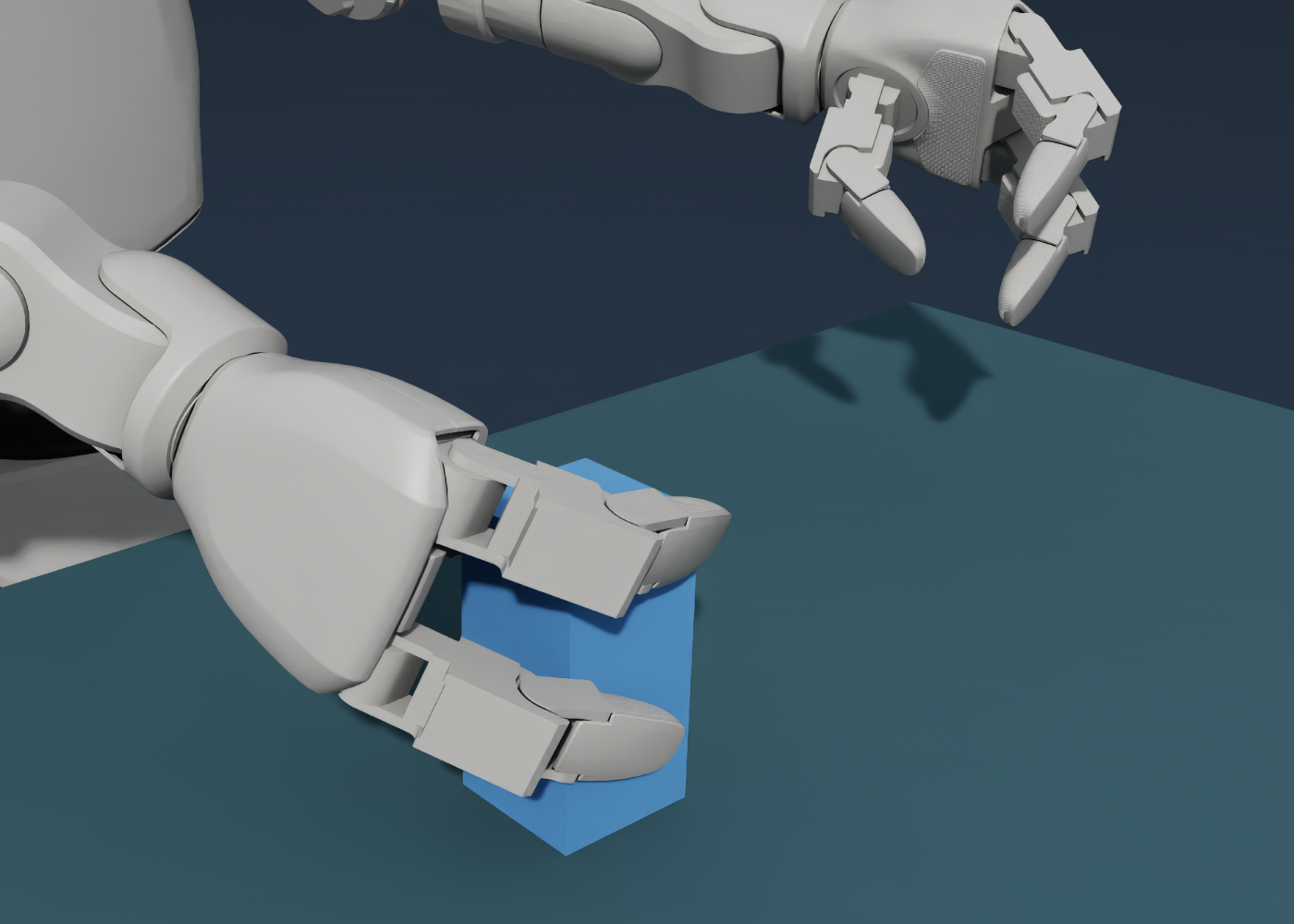}}}\hfill
\subfloat[Lift]{\fbox{\includegraphics[width=.238\linewidth]{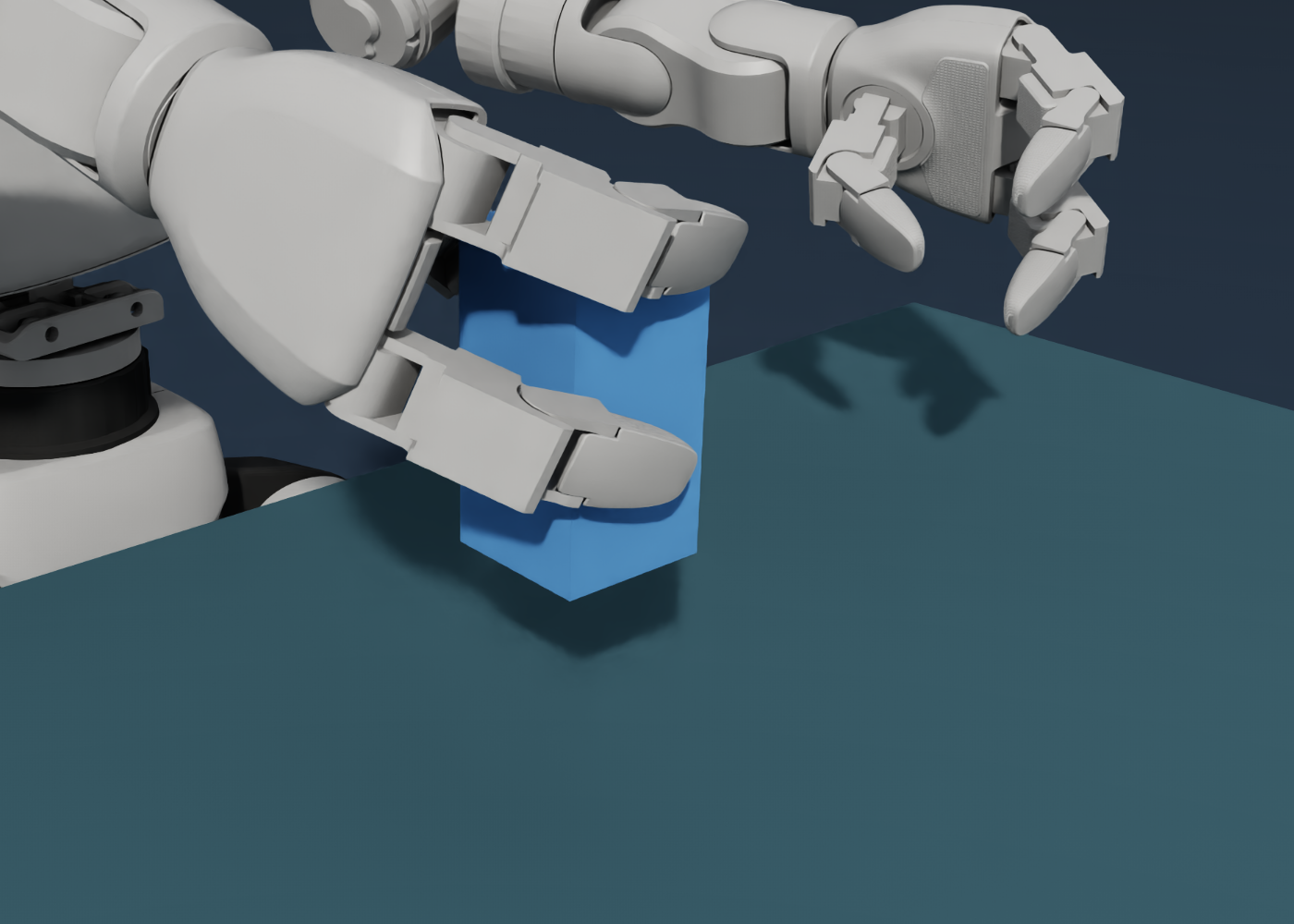}}}\hfill
\subfloat[Loaded Hold]{\fbox{\includegraphics[width=.238\linewidth]{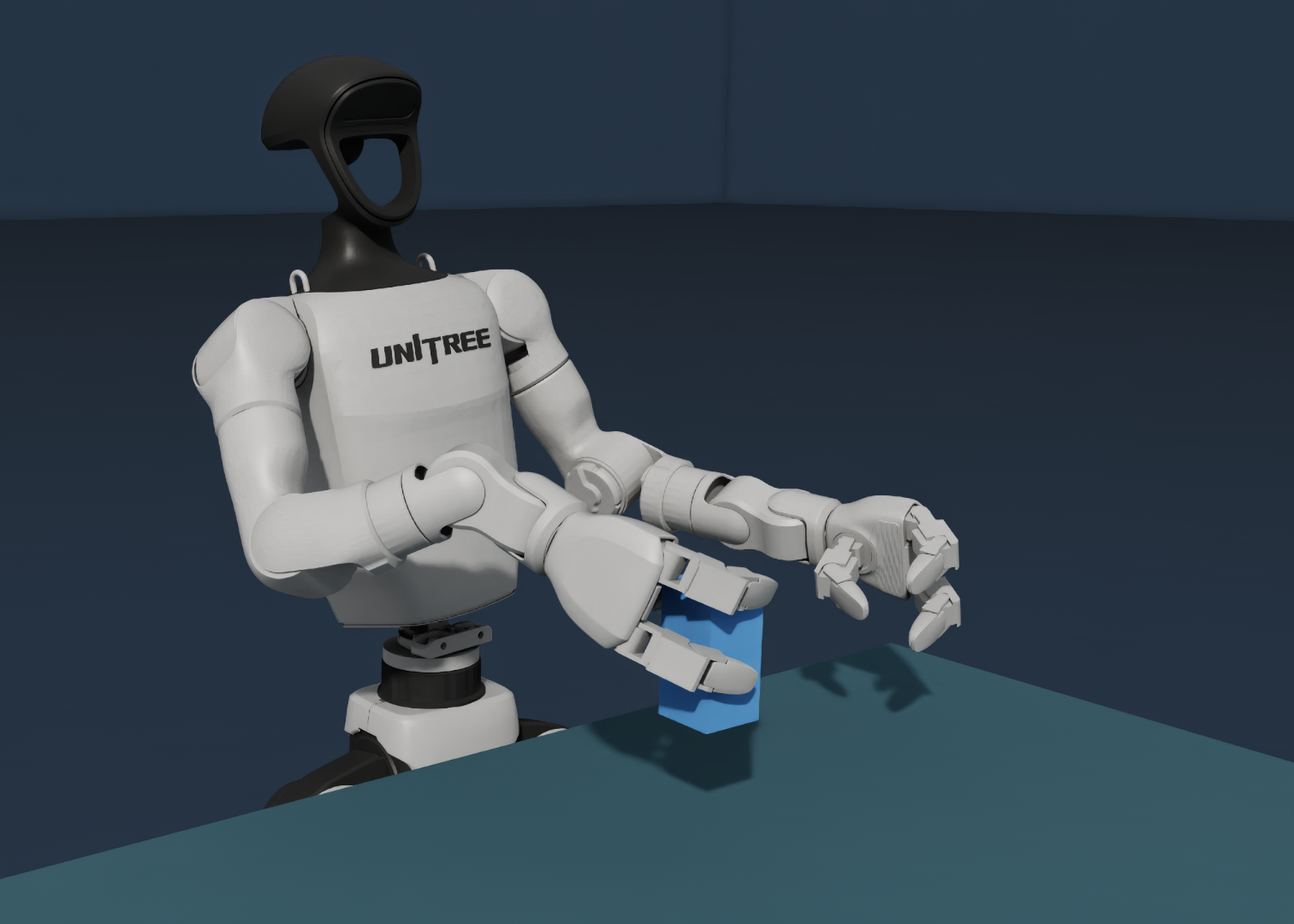}}}
\caption{\textbf{Pelvis-Fixed Unitree G1--Dex3 Box Lift and Loaded Hold.} Keyframes lifting a 125~g box to 9.64~cm while sustaining 6.11~N downward external load beyond gravity.}
\label{fig:g1-dex3}
\end{figure*}

\begin{figure*}[t]
\centering
\setlength{\fboxrule}{0.8pt}
\setlength{\fboxsep}{0pt}
\subfloat[Dual-Object Transport]{%
  \begin{tabular}{@{}c@{}}
    \fbox{\includegraphics[width=.237\linewidth,trim=0 171.2bp 0 40bp,clip]{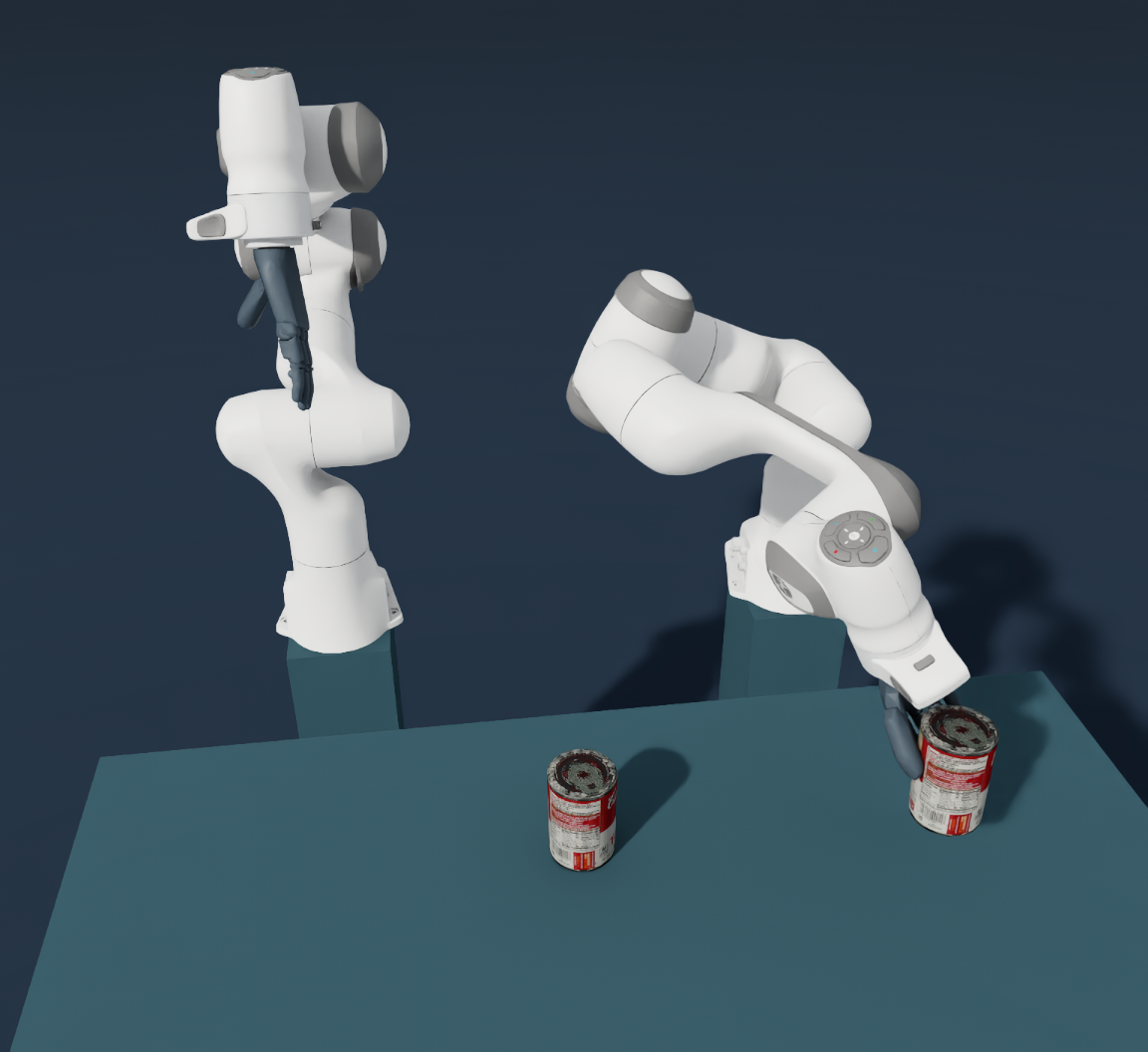}}\\[1pt]
    \fbox{\includegraphics[width=.237\linewidth,trim=0 43.2bp 0 0,clip]{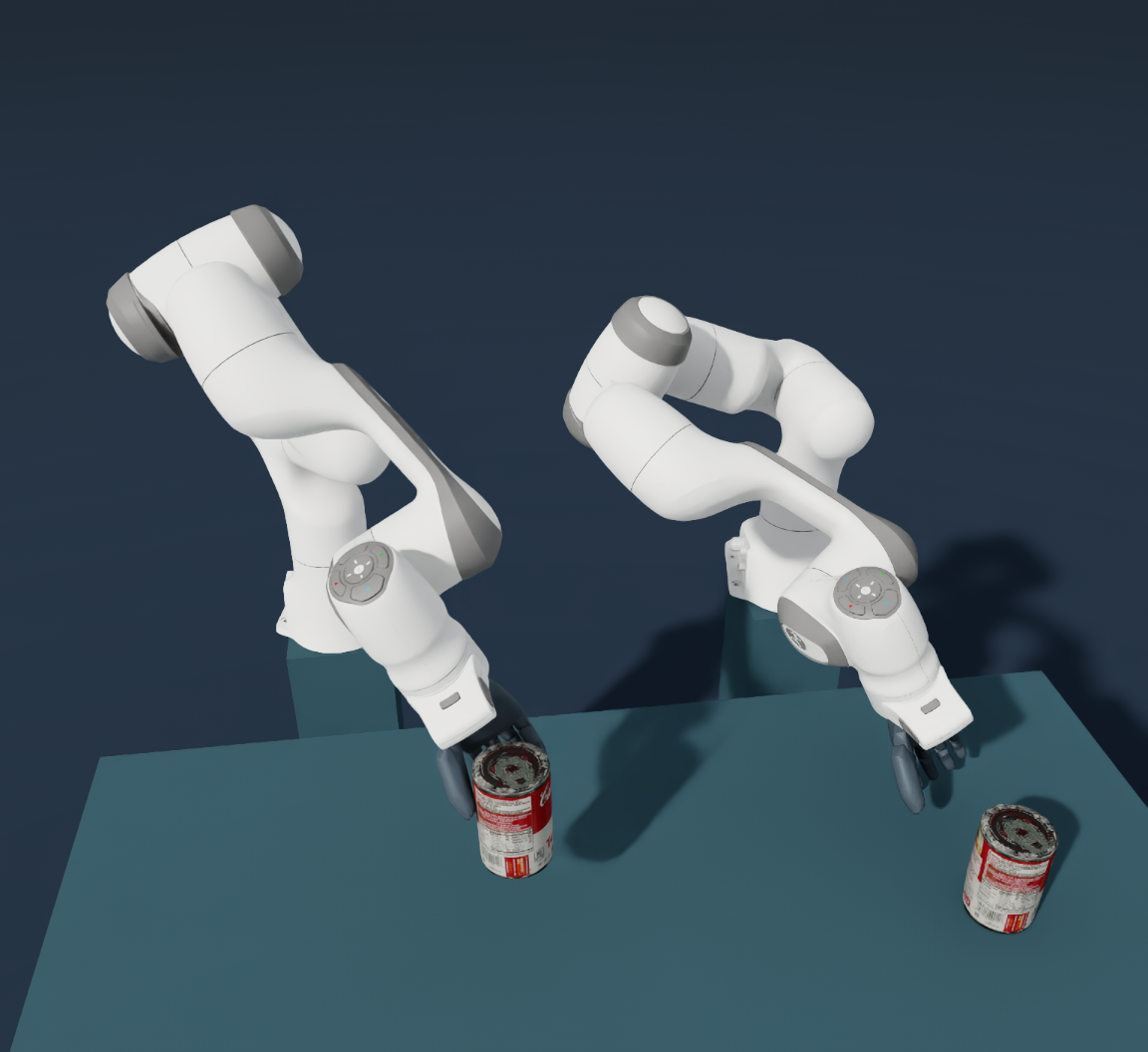}}
  \end{tabular}}\hfill
\subfloat[\(45^\circ\) Yaw Target]{%
  \begin{tabular}{@{}c@{}}
    \fbox{\includegraphics[width=.237\linewidth,trim=0 92.4bp 0 0,clip]{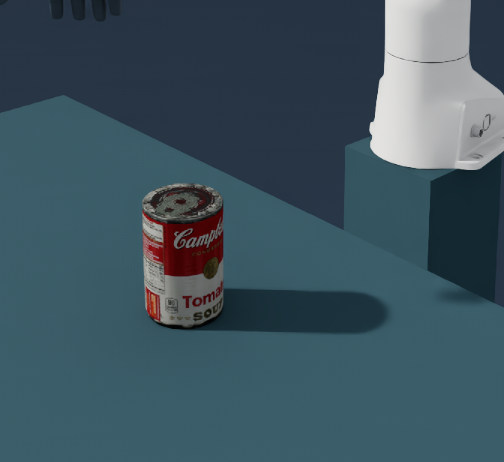}}\\[1pt]
    \fbox{\includegraphics[width=.237\linewidth,trim=0 18.9bp 0 0,clip]{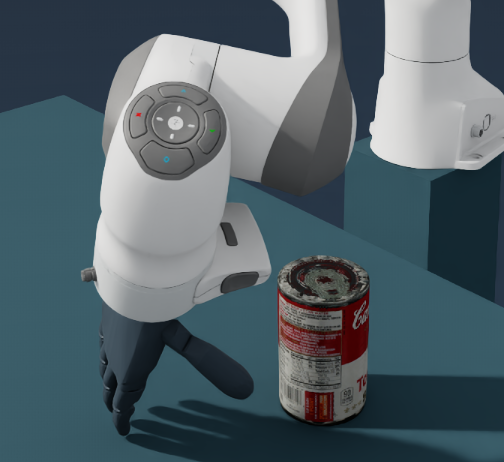}}
  \end{tabular}}\hfill
\subfloat[\(30^\circ\) Tilt Waypoint]{%
  \begin{tabular}{@{}c@{}}
    \fbox{\includegraphics[width=.237\linewidth,trim=0 118.8bp 0 0,clip]{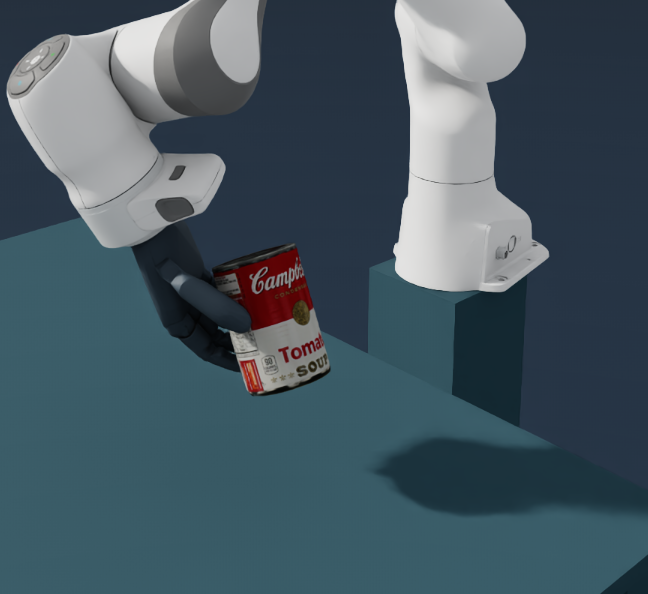}}\\[1pt]
    \fbox{\includegraphics[width=.237\linewidth,trim=0 24.3bp 0 0,clip]{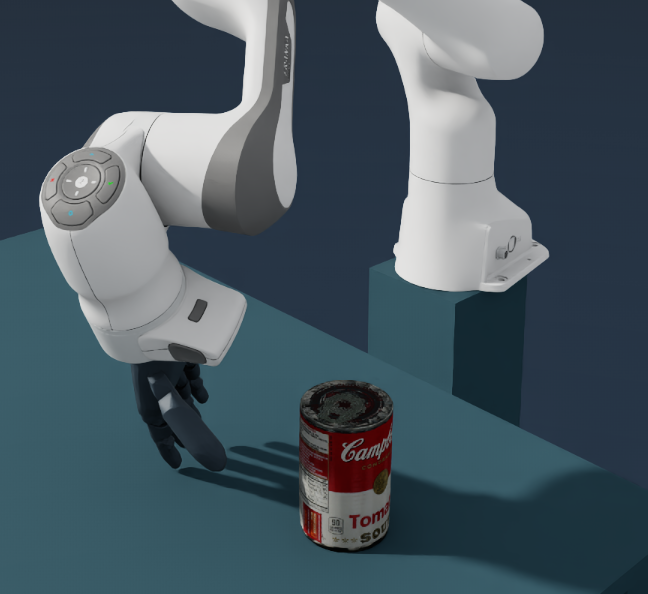}}
  \end{tabular}}\hfill
\subfloat[Grasp and Place]{%
  \begin{tabular}{@{}c@{}}
    \fbox{\includegraphics[width=.237\linewidth,trim=0 167.2bp 0 0,clip]{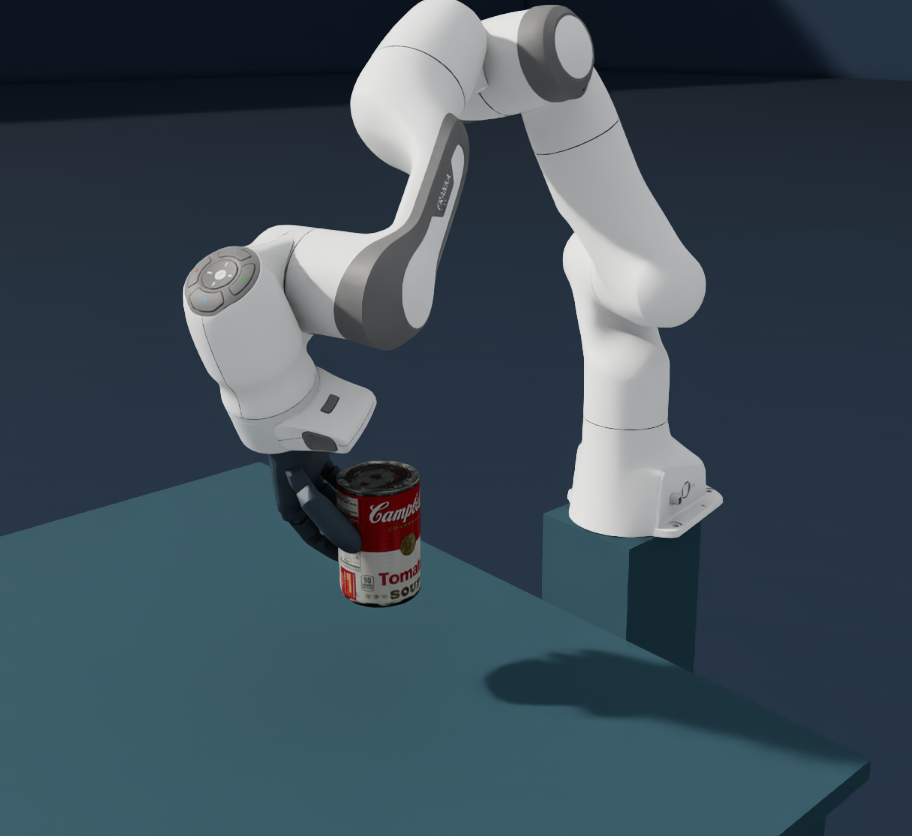}}\\[1pt]
    \fbox{\includegraphics[width=.237\linewidth,trim=0 34.2bp 0 0,clip]{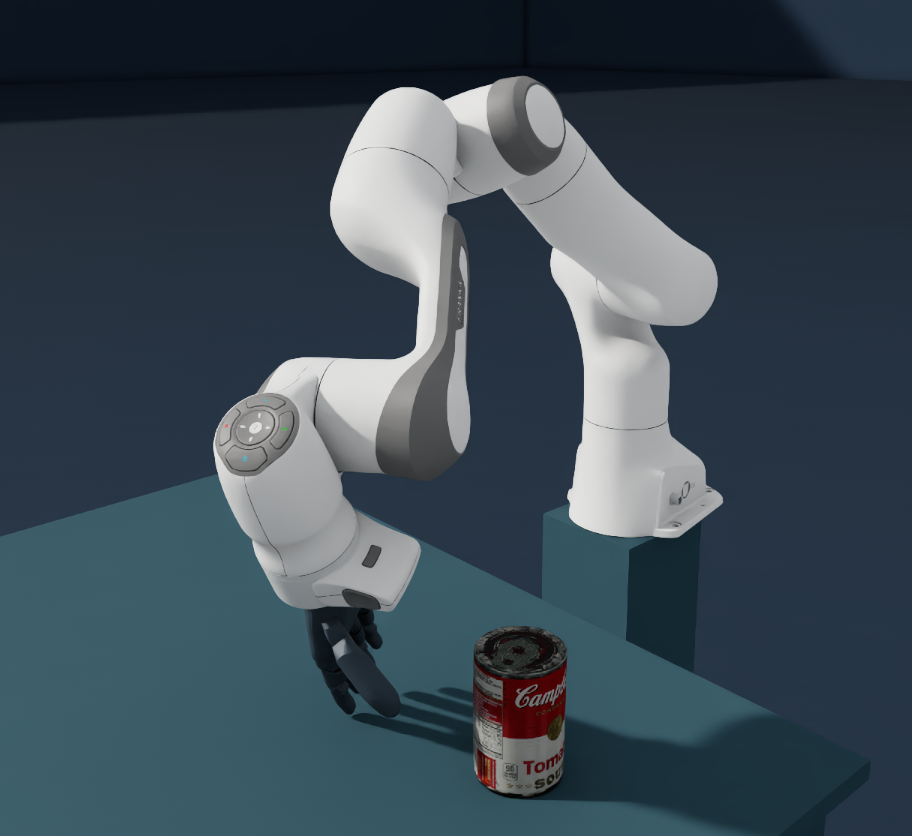}}
  \end{tabular}}

\caption{\textbf{Waypoint Reorientation and Dual-Object Sequences on Franka--Ability.} Top-to-bottom frame pairs across (a) serial dual-arm soup-can transport, (b) \(45^\circ\) terminal yaw (\(45.5^\circ\) achieved), (c) \(30^\circ\) mid-transit tilt (\(25.3^\circ\) peak, \(0.28^\circ\) settled), and (d) grasp acquisition, placement, and withdrawal.}
\label{fig:ability-tasks}
\end{figure*}

Complementing the ten-object humanoid study (\Cref{sec:g1-dex3}), all ten evaluated grasps on the 17-DoF pelvis-fixed Unitree G1 lifted a 125~g box (\(5\times5\times10\)~cm) above 9.91~cm, sustaining an applied downward ramp of 6.11~N above gravity at 9.64~cm terminal elevation (\Cref{fig:g1-dex3}). On Franka--Ability, unperturbed 20~cm translation, placement, \(45^\circ\) terminal yaw (\(45.5^\circ\) achieved), \(30^\circ\) mid-transit tilt (\(25.3^\circ\) peak, \(0.28^\circ\) settled), and serial dual-arm soup-can transport each completed 10/10 plans through withdrawal (\Cref{fig:ability-tasks}).

\subsection{Physical Depth Reconstruction, Visuotactile Verification, and Online Safety-Filtered Manipulation}
\label{sec:hardware}
\begin{figure}[t]
\centering
\begin{tikzpicture}[
    systemlabel/.style={font=\sffamily\fontsize{6.1}{7.0}\selectfont,align=center,
        fill=white,fill opacity=0.94,text opacity=1,
        draw=black!55,line width=0.35pt,rounded corners=1.2pt,inner xsep=2.2pt,inner ysep=1.5pt},
    tasklabel/.style={font=\sffamily\fontsize{5.95}{6.8}\selectfont,align=center,
        fill=dexbluepale!95,fill opacity=0.95,text opacity=1,text=dexblue!90!black,
        draw=dexblue!75,line width=0.4pt,rounded corners=1.2pt,inner xsep=2.2pt,inner ysep=1.4pt},
    systemleader/.style={line width=0.6pt,-{Stealth[length=2.8pt,width=2.6pt]},draw=black!85}
]
\node[anchor=south west,inner sep=0,outer sep=0] (photo) at (0,0)
    {\includegraphics[width=.985\linewidth]{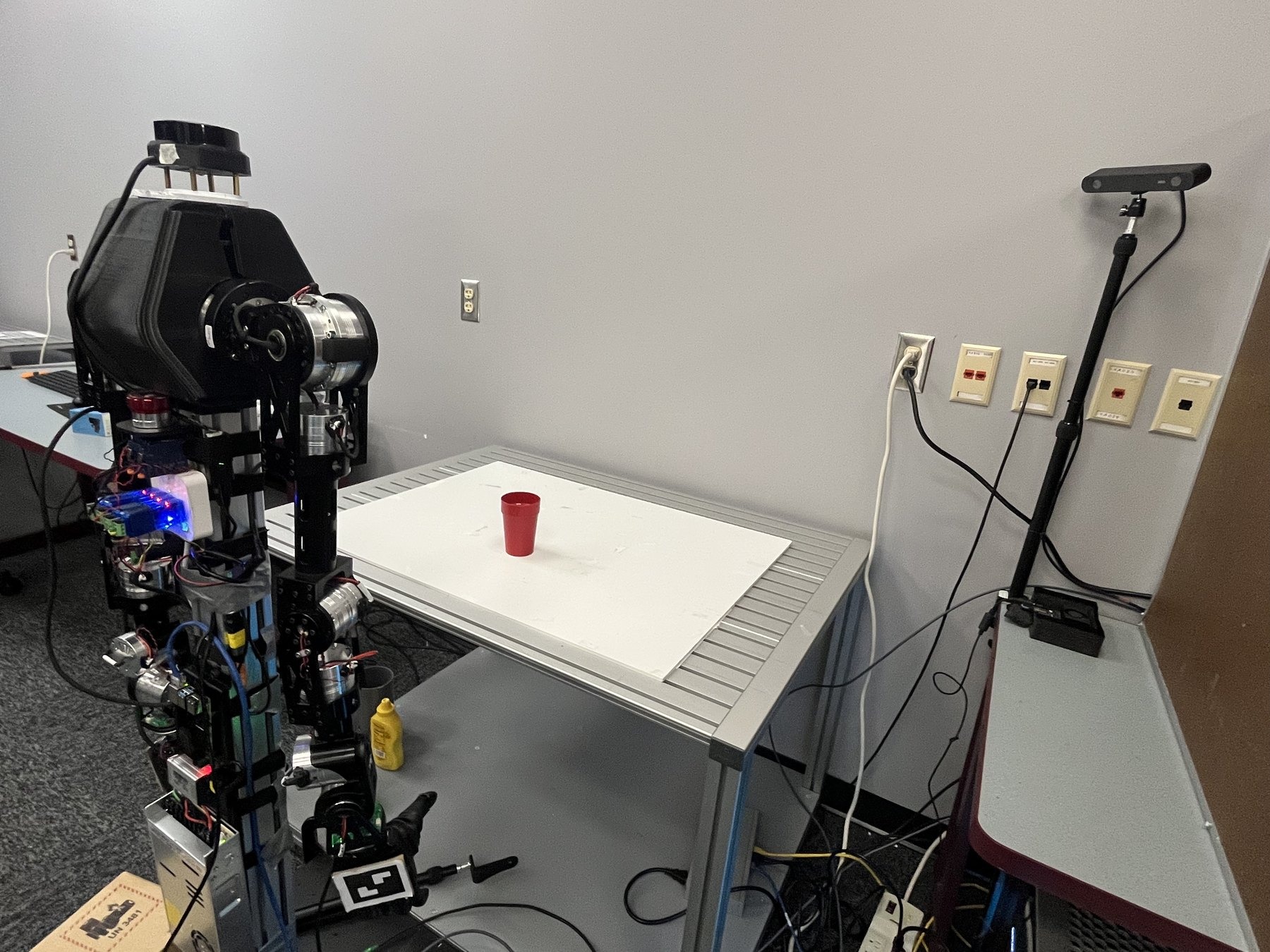}};
\begin{scope}[x={(photo.south east)},y={(photo.north west)}]
    \node[systemlabel] (lidar) at (.24,.93)
        {\textbf{Slamtec RPLIDAR S2 Pro}\\360\(^\circ\) Perimeter Barrier};
    \node[systemlabel] (d435) at (.52,.81)
        {\textbf{Torso RealSense D435i}\\1.51\,s GPU Mesh \& Table SDF};
    \node[systemlabel] (camera) at (.77,.93)
        {\textbf{ZED 2i Stereo Camera}\\Live 3D Obstacle Tracking};

    \node[systemlabel] (robot) at (.23,.09)
        {\textbf{26-DoF Dual A7--L6 \& Taxels}\\Visuotactile Gate (\(\max_f r_f\!\ge\!4.5\))};
    \node[systemlabel] (orin) at (.78,.10)
        {\textbf{Jetson Orin NX (8\,GB)}\\Onboard GPU Synthesis \& Filter};

    \node[tasklabel] (task) at (.56,.62)
        {\textbf{Open-Vessel Relocation (16\,cm)}\\Tactile-Informed Grasp \(\to\) Target (\(\theta\!\le\!18^\circ\))};

    \foreach \labelnode/\targetx/\targety in {
        lidar/.155/.855,
        d435/.210/.685,
        camera/.900/.825,
        robot/.275/.215,
        orin/.840/.335} {
        \draw[white,line width=1.45pt] (\labelnode) -- (\targetx,\targety);
        \draw[systemleader] (\labelnode) -- (\targetx,\targety);
    }

    \draw[white,line width=1.4pt,opacity=0.65]
        (.3906,.5170) -- (.6189,.4244) -- (.5139,.2904) -- (.2744,.4148) -- cycle;
    \draw[dexblue!70!black,densely dashed,line width=0.65pt,opacity=0.85]
        (.3906,.5170) -- (.6189,.4244) -- (.5139,.2904) -- (.2744,.4148) -- cycle;

    \draw[white,line width=1.6pt] (.4100,.4222) ellipse [x radius=0.0145,y radius=0.0085];
    \draw[dexgreen!90!black,line width=0.9pt] (.4100,.4222) ellipse [x radius=0.0145,y radius=0.0085];

    \draw[white,line width=1.7pt] (.5600,.3763) ellipse [x radius=0.0155,y radius=0.0092];
    \fill[dexblue,fill opacity=0.18] (.5600,.3763) ellipse [x radius=0.0155,y radius=0.0092];
    \draw[dexblue,densely dashed,line width=0.9pt] (.5600,.3763) ellipse [x radius=0.0155,y radius=0.0092];

    \draw[white,line width=2.2pt] (.431,.416) .. controls (.475,.435) and (.515,.415) .. (.544,.381);
    \draw[densely dashed,color=dexblue,line width=1.1pt,-{Stealth[length=3.4pt,width=2.8pt]}]
        (.431,.416) .. controls (.475,.435) and (.515,.415) .. (.544,.381);

    \draw[white,line width=1.3pt] (task.south) -- (.488,.422);
    \draw[line width=0.55pt,draw=dexblue!85,-{Stealth[length=2.6pt,width=2.4pt]}] (task.south) -- (.488,.422);
\end{scope}
\draw[line width=0.7pt,draw=black!75] (photo.south west) rectangle (photo.north east);
\end{tikzpicture}
\caption{\textbf{Physical 26-DoF Bimanual Workcell and Multi-Sensor Task Pipeline.} Two 7-DoF RealHand A7 arms with 5-finger tactile L6 hands execute open-vessel relocation from an RGB-D reconstructed, tactile-informed grasp pose (green ring) across a 16~cm obstacle-evasion transfer (blue dashed arrow) to the placement target on the right (blue ring) within the calibrated workspace (dashed quadrilateral) and an \(18^\circ\) upright tilt cone: the torso RealSense D435i builds target meshes and static tabletop barriers, the ZED 2i tracks moving 3D obstacles, the RPLIDAR S2 Pro enforces perimeter clearance, and the onboard 8~GB Jetson Orin NX executes GPU depth fusion, grasp certification, and online safety filtering.}
\label{fig:hardware-system}
\end{figure}

Removing the known-mesh assumption, we deployed \dexreach{} on a physical 26-DoF bimanual RealHand A7--L6 workcell pairing two 7-DoF A7 arms with tactile-sensorized 6-DoF (11-joint) L6 hands, a torso Intel RealSense D435i depth camera, a torso-top Slamtec RPLIDAR S2 Pro (\(z=1.399\)~m, 63.5~cm above the 0.7644~m tabletop), and an external ZED 2i stereo camera, driven either by an RTX 5070 Ti workstation or onboard an 8~GB Jetson Orin NX (\Cref{fig:hardware-system}). Fusing 23 RealSense D435i frames via per-pixel temporal median (3~mm voxels, 4~mm edge filter, 3.5~mm table clearance, convex-hull occlusion closure) reconstructed an unknown cylinder (\(44\times44\times180\)~mm, 75.7~g) and soup can (\(66\times66\times101\)~mm, 42.5~g) within \(-9.2\)\% and \(-1.9\)\% enclosed-volume error (\Cref{tab:hardware-validation}).

Synthesis over 2,048 surface samples (eight rolls for the cylinder; 32 rolls with exact hand self-collision checks for the soup can) produced ten complete transfer plans from 11 and 16 attempts; batched GPU LP solving cut exhaustive cylinder verification on the RTX 5070 Ti from 123.14~s (322 verified grasps; 378.93~s and 36 grasps unbatched on the soup can) to 77.84--81.89~s and a ten-grasp stopping target to 26.62--26.73~s. In perturbed Isaac Lab checks against sensed and reference meshes, top-ranked trajectories completed 39/40 (cylinder) and 38/40 (soup can) rollouts (\Cref{tab:hardware-validation}; unconditioned ten-trajectory aggregates reached 63/100 and 65/100 on the cylinder and 80/100 and 70/100 on the soup can). Time-parameterizing 10~ms hardware waypoints (1,033 cylinder, 969 soup-can) under calibrated offsets and velocity limits (1.5~rad/s arm, 0.05~rad/s finger; \(29.4\times\) and \(23.4\times\) closure dilation) yielded zero unintended contacts, 0.024 and 0.013~rad peak tracking error (at half reach/retreat speed on the can vs.\ 0.1056~rad nominal), and 10.5 and 4.5~mm minimum table clearance in the calibrated MuJoCo twin (with 26.4 and 16.4--20~mm approach clearance).

\begin{table}[t]
\centering
\caption{Physical Depth Reconstruction and Digital-Twin Validation}
\label{tab:hardware-validation}
\small
\setlength{\tabcolsep}{3pt}
\begin{tabularx}{\linewidth}{@{}Ycc@{}}
\toprule
Metric & Cylinder & Soup Can\\
\midrule
Extent discrepancy \(x,y,z\) (mm) & \((-6.1,7.5,6.0)\) & \((-1.3,6.5,8.1)\)\\
Enclosed-volume discrepancy (\%) & \(-9.2\) & \(-1.9\)\\
Unbatched exhaustive synthesis (s) & 123.14 & 378.93\\
Isaac perturbed rollouts, dual-arm (sensed / ref.) & 10/10 \,/\, 10/10 & 10/10 \,/\, 9/10\\
Isaac perturbed rollouts, single-arm (sensed / ref.) & 9/10 \,/\, 10/10 & 10/10 \,/\, 9/10\\
MuJoCo twin peak joint error (rad) & 0.024 & 0.013\\
MuJoCo twin min support clearance (mm) & 10.5 & 4.5\\
\bottomrule
\end{tabularx}
\par\smallskip\noindent{\footnotesize Discrepancies compare sensed meshes against reference cylinders; soup-can twin tracking uses half-speed reach/retreat.}
\end{table}

Executing CAD-free volumetric reconstruction~\cite{curobov2} and ten-grasp certification in a single TorchScript process onboard the 8~GB Jetson Orin NX (JetPack 6.2.2, MAXN mode; 2,048 points, eight rolls, closure batch 256, IK batch 32) completed depth fusion in 1.51--1.52~s and planning in 178.0--178.6~s with cached Warp kernels (10 and 11 certified grasps; 4,900--4,959~MB of 7,607~MB board RAM; \Cref{tab:orin-sensed}; 146/161~s kernel compilation on first uncached run), matching the workstation mesh within 0.87~mm mean surface distance (2.1~mm 95th percentile, 0.2\% volume).

\begin{table}[t]
\centering
\caption{Onboard Depth Reconstruction and Grasp Certification on 8~GB Orin NX}
\label{tab:orin-sensed}
\small
\setlength{\tabcolsep}{3pt}
\begin{tabularx}{\linewidth}{@{}cYYYY@{}}
\toprule
Run & Fusion (s) & Planning (s) & Verified Grasps & Peak RAM (MB)\\
\midrule
1 & 1.51 & 178.0 & 10 & 4900\\
2 & 1.52 & 178.6 & 11 & 4959\\
\bottomrule
\end{tabularx}
\par\smallskip\noindent{\footnotesize Cold-start MAXN TorchScript runs with cached Warp kernels requesting ten certified cylinder grasps (7,607~MB total system RAM).}
\end{table}

\begin{figure*}[t]
\centering
\resizebox{.98\textwidth}{!}{\input{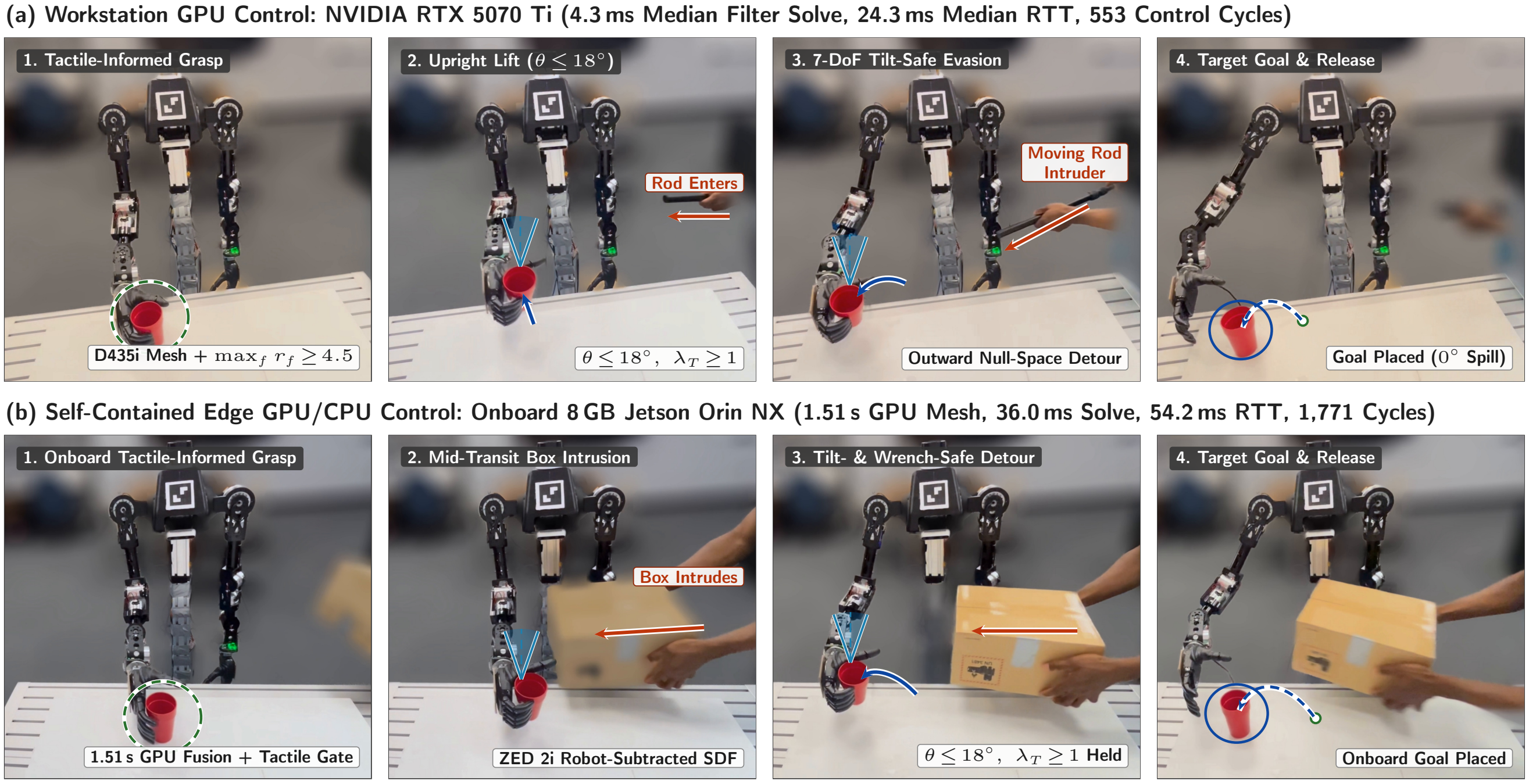}}
\caption{\textbf{Closed-Loop Physical Vessel Relocation Across Workstation GPU and Onboard Edge Compute.} Tightly cropped four-stage keyframes on the 26-DoF Dual RealHand A7--L6 executing (1) RealSense D435i depth localization and 5-finger visuotactile pocket verification (green dashed ring, \(\max_f r_f\ge 4.5\)), (2) upright lift within the \(\theta\le 18^\circ\) task tilt cone (cyan wedge) and live obstacle entry (red arrows), (3) 7-DoF null-space obstacle evasion (blue arrows) under dynamic task-wrench invariance (\(\lambda_T\ge 1\)), and (4) upright target placement and release (blue goal ring) under (a) RTX 5070 Ti workstation GPU control (4.3~ms median solve, 24.3~ms median round-trip time, RTT, 553 cycles) and (b) self-contained onboard 8~GB Jetson Orin NX control (1.51~s GPU depth mesh, 36.0~ms median solve, 54.2~ms RTT, 1,771 cycles).}
\label{fig:hw-relocation}
\end{figure*}

Closed-loop physical trials on Dual A7--L6 manipulated an open-top tapered vessel (25.10~mm base radius, 37.10~mm rim radius, 109.10~mm height, 117.5~g) by combining RealSense D435i target localization and static tabletop barriers, ZED 2i robot-subtracted dynamic 3D obstacle tracking, and RPLIDAR S2 Pro soft perimeter constraints (\Cref{fig:teaser,fig:hardware-system,fig:hw-relocation}). Compliant 0.68~s tactile-latched closure centered 73~mm above the table enabled autonomous capture, verified lift, and \(\le 18^\circ\) upright regulation across a 30.0~s rigid intrusion trial and three consecutive human-arm intrusions (18.5~s, \(\approx 22\)~cm 7-DoF outward evasion arc and recovery, matching the calibrated 240~Hz GPU simulation with 14.9~mm clearance and \(0.01^\circ\) settled tilt; \Cref{fig:teaser}d). Displacing the vessel outside the capture pocket prior to closure triggered the visuotactile gate \eqref{eq:acq-gates} (\(\max_f r_f<4.5\)), reopening the fingers within 5.5~s without an empty lift.

End-to-end physical orientation-constrained relocation around dynamically introduced mid-transit obstacles succeeded under both compute tiers (\Cref{fig:teaser}b--c, \Cref{fig:hw-relocation}): 553 control cycles on the RTX 5070 Ti host (4.3~ms median filter solve, 24.3~ms median RTT) and 1,771 cycles onboard the 8~GB Orin NX (36.0~ms median solve, 54.2~ms median RTT), trading avoidance speed for self-contained onboard execution; companion teleoperation and reactive ablations appear in~\cite{enweremTaskWrenchSafetyFilter2026}.

\subsection{Compute Scaling and Embedded Deployment}
\label{sec:compute-scaling}
To identify batch-size regimes where parallel GPU kernels overtake CPU solvers and bound memory within an 8~GB embedded envelope, we profiled batched task-wrench LPs, collision-aware motion generation, and end-to-end grasp-and-lift synthesis under exclusive access across an RTX 5090 (32~GB, Core Ultra 9 285K), an RTX 4070 (12~GB, Core i7-13700F), and an 8~GB Jetson Orin NX (MAXN mode).

\subsubsection{Dedicated-GPU and Embedded Compute Scaling}
\label{sec:scaling}
\begin{figure*}[t]
\centering
\includegraphics[width=.96\linewidth]{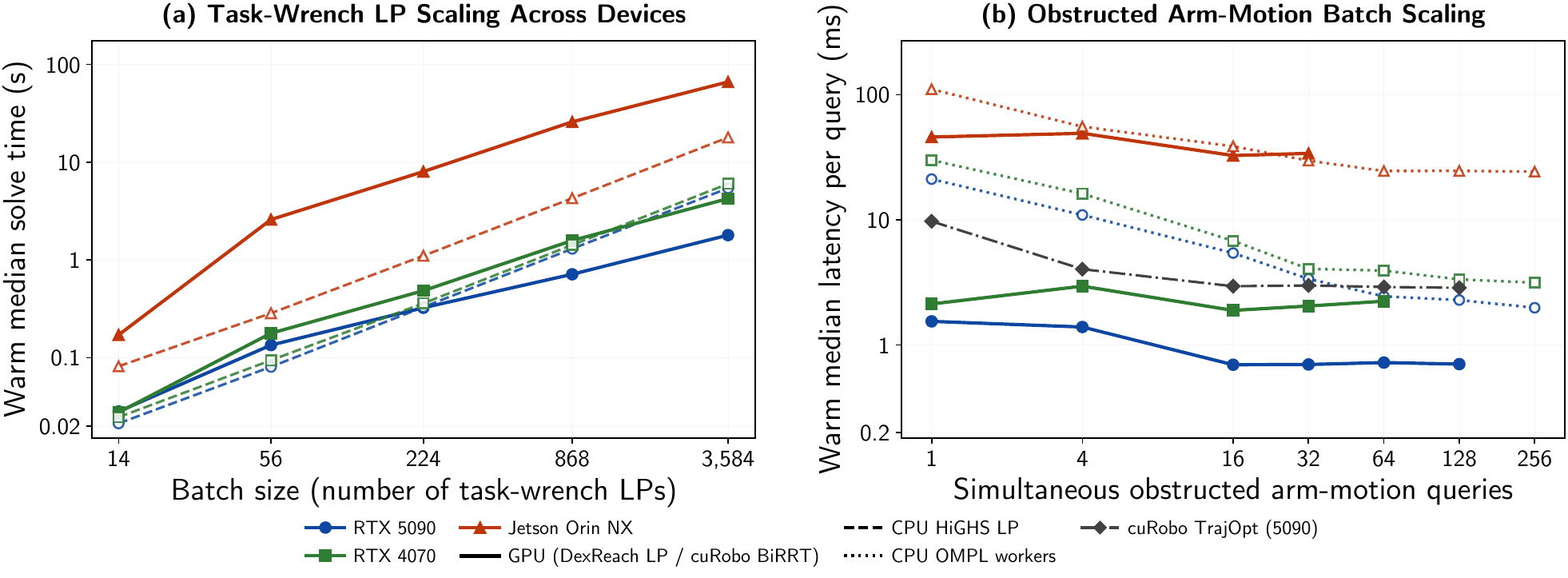}
\caption{\textbf{Parallel Solver Scaling Across Desktop GPUs and 8~GB Jetson Orin NX.} (a) Warm median wall time across 14--3,584 actuation-wrench LPs (53 rows, 242 variables/LP) for the batched GPU interior-point solver (solid) versus single-core CPU HiGHS (dashed); GPU solving overtakes HiGHS above 224 LPs on RTX 5090 (\(3.01\times\) at 3,584 LPs) and above 868 LPs on RTX 4070 (\(1.41\times\)). (b) Warm per-query latency for obstructed xArm7--LEAP detours (189 spheres, batch sizes 1--256) comparing GPU bidirectional RRT (solid), persistent OMPL CPU workers (dotted), and GPU trajectory optimization on RTX 5090 (dash-dot), reaching 0.72~ms/query at batch 64 on RTX 5090 (Orin NX saturates 8~GB RAM above batch 32).}
\label{fig:compute-scaling}
\end{figure*}

Replicating 62 reached xArm7--LEAP grasps of a 125~g box across seven task wrenches at \(\mu\in\{0.70,0.35\}\) (14 LPs/grasp, 53 equality rows, 242 nonnegative variables/LP) from 14 to 3,584 LPs yielded identical feasibility decisions across all solvers (62/62 at \(\mu=0.70\), 3/62 at \(\mu=0.35\), capacities within \(4.4\times 10^{-6}\), \(\approx 14\)\% routed to HiGHS fallback; \Cref{tab:device-repeat,fig:compute-scaling}a). The batched GPU interior-point solver overtook single-core HiGHS above 224 LPs on RTX 5090 (\(1.86\times\) at 868 LPs; \(3.01\times\) at 3,584 LPs, 1.80 vs.\ 5.42~s warm) and above 868 LPs on RTX 4070 (\(1.41\times\) at 3,584 LPs, 4.25 vs.\ 6.01~s), while single-core HiGHS remained \(3.70\times\) faster on Orin NX (17.9 vs.\ 66.3~s) within 558~MiB allocated VRAM (3,336/7,607~MiB board RAM).

\begin{table}[!htb]
\centering
\caption{Dedicated-Device Compute Scaling on xArm7--LEAP}
\label{tab:device-repeat}
\small
\setlength{\tabcolsep}{2.5pt}
\begin{tabular}{@{}llrrrr@{}}
\toprule
\multicolumn{6}{@{}l}{\textit{Grasp-load verification (s)}}\\
Device & LPs & CPU 1 thr. & CPU 4 thr. & HiGHS & GPU\\
\midrule
RTX 5090 & 112 & 1.004 & 0.452 & \textbf{0.166} & \cellcolor{oursmint}0.257\\
 & 868 & 18.668 & 7.977 & 1.317 & \cellcolor{oursmint}\textbf{0.707}\\
RTX 4070 & 112 & 1.088 & 0.625 & \textbf{0.182} & \cellcolor{oursmint}0.364\\
 & 868 & 18.266 & 9.495 & \textbf{1.441} & \cellcolor{oursmint}1.580\\
Orin NX & 112 & 8.184 & 7.128 & \textbf{0.533} & \cellcolor{oursmint}5.083\\
 & 868 & 62.510 & 51.385 & \textbf{4.043} & \cellcolor{oursmint}25.875\\
\midrule
\multicolumn{6}{@{}l}{\textit{Arm motion (ms)}}\\
Device & \multicolumn{2}{l}{Planner} & Clear & Detour & Batch\\
\midrule
RTX 5090 & \multicolumn{2}{l}{Bidirectional RRT} & 0.35 & 1.19 & 18.94\\
 & \multicolumn{2}{l}{\cellcolor{oursmint}Trajectory optimizer} & \cellcolor{oursmint}8.59 & \cellcolor{oursmint}8.62 & --\\
RTX 4070 & \multicolumn{2}{l}{RRT-Connect (CPU)} & 2.75 & 26.70 & 75.09\\
 & \multicolumn{2}{l}{Bidirectional RRT} & 0.45 & 1.74 & 56.36\\
 & \multicolumn{2}{l}{\cellcolor{oursmint}Trajectory optimizer} & \cellcolor{oursmint}13.67 & \cellcolor{oursmint}12.49 & --\\
Orin NX & \multicolumn{2}{l}{Bidirectional RRT} & 7.68 & 43.41 & 910.98\\
 & \multicolumn{2}{l}{\cellcolor{oursmint}Trajectory optimizer} & \cellcolor{oursmint}166.16 & \cellcolor{oursmint}165.89 & --\\
\bottomrule
\end{tabular}
\par\smallskip\noindent{\footnotesize Warm medians over 5 repetitions under exclusive GPU access. Batch reports total latency (ms) for 12 clear + 12 detour queries (189 spheres; 24 persistent OMPL workers on CPU).}
\end{table}

Across 24 xArm7 motion queries (12 clear, 12 obstructed detours, 189 spheres; \Cref{tab:device-repeat,fig:compute-scaling}b), single-query GPU bidirectional RRT~\cite{curobo,curobov2} ran \(15\times\) faster on detours than CPU OMPL RRT-Connect~\cite{sucan2012ompl,kuffner2000} on RTX 4070 (1.74 vs.\ 26.70~ms), while GPU trajectory optimization produced shorter paths (3.035~rad median arclength vs.\ 4.129 and 4.812~rad). Batching 64 obstructed detours reached 0.72~ms/query on RTX 5090 and 2.2~ms/query on RTX 4070 (VRAM ceilings at 256, 128, and 64 queries across RTX 5090, RTX 4070, and Orin NX; fine-grid 0.0125~rad check accepted 5,082/5,088 GPU and 6,045/6,048 OMPL paths).

\subsubsection{End-to-End Synthesis Latency and Embedded Deployment}
\label{sec:curobo-pick}
\label{sec:orin-xarm-leap}
Cold-start mesh-to-lift medians across ten cohort objects on xArm7--LEAP (128 points, four rolls) were 13.5~s on RTX 5090 (10/10 lifted), 18.3~s on RTX 4070 (10/10), and 191~s on Orin NX (9/10; warm second-pass medians 7.21, 10.5, and 164~s; 1.56--1.58~GiB VRAM; 18.4, 20.4, and 172~s with post/wall obstacles). On identical certified grasps across the ten objects (28 candidates), \dexreach{}'s grasp-acquisition planner and cuRobo's grasp-tutorial planner both lifted 22/28 candidates across all 10 objects (21.84 vs.\ 37.45~s cold due to 17.50~s initialization; 0.33 vs.\ 0.05~s warm). Profiling Franka--LEAP soup-can certification across three budgets on Orin NX (\Cref{tab:runtime}) confirmed chunking LPs at 2,048 held MAXN board memory within 6,488/7,607~MB (verifying 31, 97, and 897 grasps vs.\ 32, 97, and 820 on RTX 5070 Ti), while C++ motion planning solved 2,583/2,590 (99.73\%) Franka queries on both platforms (75.5--80.2~ms on Orin NX vs.\ 5.72--6.09~ms on RTX 5070 Ti at 0--3~kg payload). Complete onboard xArm7--LEAP soup-can synthesis (83/440 certified in 276.0~s), grasp-acquisition motion planning (19.13--19.53~s), and 200~mm transfer generation (16.1~s) on Orin NX completed all three evaluated transfers in Isaac Lab with 0.81--4.56~mm placement errors.

\begin{table}[!htb]
\centering
\caption{Workstation and Embedded Grasp-Certification Runtime}
\label{tab:runtime}
\small
\setlength{\tabcolsep}{3pt}
\begin{tabular}{@{}lrrrr@{}}
\toprule
Setting & \shortstack{NVIDIA\\RTX 5070 Ti} & \shortstack{NVIDIA\\Orin NX\\15 W} & \shortstack{NVIDIA\\Orin NX\\MAXN} & Verified\\
\midrule
\shortstack[l]{Small\\256/2/32/32} & 13.6 & 373.2 & 151.1 & 32/31\\
\shortstack[l]{Reduced\\512/4/64/64} & 21.4 & 996.1 & 287.6 & 97/97\\
\shortstack[l]{Benchmark\\2048/8/256/128} & 38.8 & OOM & 854.7 & 820/897\\
\bottomrule
\end{tabular}
\par\smallskip\noindent{\footnotesize Cold-start wall times (s) on Franka--LEAP soup can across surface points / rolls / closure batch / IK batch. MAXN caps LP chunks at 2,048 (6,488~MB peak RAM); Verified lists 5070 Ti / Orin MAXN out of 430, 1,792, and 14,120 proposals.}
\end{table}

\section{Discussion}
\label{sec:discussion}
Two complementary mechanisms drive the transfer gains over decoupled floating-hand pipelines, and their relative importance scales with kinematic restriction (\Cref{sec:matched177,sec:checked-pool}). On the 7-DoF Franka assemblies with generous wrist workspace, lexicographic selection over complete transfer trajectories and perturbed rollouts closed 73\%--82\% of the cohort gap even on floating-hand candidates. On xArm7--LEAP and the kinematically constrained A7--L6 left arm, posture-coupled generation proved decisive: re-closing coupled transmissions and certifying actuation-limited wrenches at the reached arm configuration added 8.3\% and 10.6\% beyond trajectory-verified floating-hand pools, whereas rollout filtering of floating-hand candidates alone improved A7--L6 completion by less than 1\%. Because reached-posture re-closure simultaneously alters the candidate pool and re-scores effort balance, a controlled condition re-closing floating-hand grasps without altering candidate admission remains an open diagnostic.

Stagewise comparisons against external methods localize where decoupled manipulation pipelines break down. Against BODex and FRoGGeR under shared transfer planning (\Cref{sec:grasp-generators}), most baseline failures arose from unreached IK postures, self-penetrating finger configurations, or obstructed grasp-acquisition paths, and cross-ranking frozen pools confirmed candidate-pool validity dominated scoring order. Against GraspGen-X in Newton (\Cref{sec:graspgenx}), valid arm plans preceded 40 missed baseline lifts, isolating contact placement and wrench stability. On fixed-boundary motion queries, free-posture coupled optimization outperformed CAMP by relaxing rigid hand-fiber sweeps in narrow apertures (\Cref{sec:camp}), while Jacta and RoboTwin~2.0 situate terminal pose accuracy and bimanual receptacle packing difficulty (\Cref{sec:jacta,sec:robotwin}).

Remaining failure modes delineate the boundaries of offline and force-aware synthesis. Uncoupled dual-arm A7--L6 pair plans crossed the workspace midline (\Cref{sec:pairs}), and UR10e--Shadow completed only 12/72 transfers despite solving 99.2\% of CAMP motion queries, localizing its bottleneck to 24-joint contact-and-transfer synthesis. Paired-knot contact-aware trajectory optimization consistently improved completion where inertial or bimanual coupling is active, raising perturbed concurrent dual-object completion from 40/81 to 53/81 while halving nominal cycle duration (17.4 to 8.9~s) and sustaining single-arm Franka--LEAP completion at 8~m/s\(^2\) when support-height equalities were enforced (\Cref{sec:executor-results,sec:dual-results,sec:repeated-results}), whereas quasi-static single-arm transfers showed no gain over retargeted kinematic tracking (76/90 vs.\ 78/90).

Finally, our multi-object statistical benchmarks were conducted in physics simulation (Isaac Lab, Newton, and calibrated MuJoCo), complemented by physical depth reconstruction, visuotactile grasp verification, and closed-loop orientation-constrained obstacle avoidance on the 26-DoF Dual RealHand A7--L6 workcell (\Cref{sec:hardware}). Onboard 8~GB Orin NX execution preserved end-to-end autonomy at an eightfold increase in safety-filter solve time (36.0 vs.\ 4.3~ms), motivating fused embedded LP kernels, tactile receding-horizon force control, and large-cohort physical transfer benchmarks.

\section{Conclusion}
\label{sec:conclusion}
We presented \dexreach{}, a GPU-accelerated, task-driven whole-body manipulation architecture unifying batched GPU posture-coupled task-wrench certification, trajectory- and rollout-verified lexicographic grasp selection, banded \(O(Tn_b^3)\) GPU paired-knot contact-aware trajectory optimization, and online task-wrench safety filtering over shared full-chain kinematics, signed-distance geometry, and polyhedral wrench linear programs. Posture-coupled GPU certification yielded the largest gains on kinematically restrictive manipulators, task-conditioned trajectory and rollout selection consistently outperformed static wrench rankings across 177 objects and four embodiments, and banded GPU force--motion co-optimization improved completion under concurrent bimanual and high-acceleration transport. Reusing the same GPU certification primitives online with visuotactile acquisition gating enabled closed-loop depth-to-placement autonomy around dynamic obstacles on a 26-DoF bimanual robot across an RTX 5070 Ti workstation GPU and an onboard 8~GB Jetson Orin NX.

\bibliographystyle{IEEEtran}
\bibliography{refs}

\section*{Appendices}
\useRomanappendicesfalse
\appendices
\crefalias{section}{appendix}
\crefalias{subsection}{appendix}
\crefalias{subsubsection}{appendix}
\renewcommand{\thesubsection}{\thesection.\arabic{subsection}}
\renewcommand{\thesubsectiondis}{\thesection.\arabic{subsection}.}
\renewcommand{\thesubsubsection}{\thesubsection.\arabic{subsubsection}}
\renewcommand{\thesubsubsectiondis}{\thesubsection.\arabic{subsubsection}.}
\renewcommand{\theHsubsection}{Appendix.\Alph{section}.\arabic{subsection}}
\renewcommand{\theHsubsubsection}{Appendix.\Alph{section}.\arabic{subsection}.\arabic{subsubsection}}

\section{Algorithm Hyperparameters, Embodiment Registration, and Evaluation Settings}
\label{app:protocol}
\Cref{tab:alg-params} records the default numerical parameters of Stages~1--3 (\Cref{sec:planning,sec:execution}), and \Cref{tab:protocol-details} documents the simulator physics, impedance gains, and cumulative completion gates shared across evaluation suites.

\par\medskip\noindent
\begin{minipage}{\columnwidth}
\settabcaptype
\centering
\caption{\dexreach{} Synthesis, Selection, and Solver Hyperparameters}
\label{tab:alg-params}
\scriptsize
\setlength{\tabcolsep}{3pt}
\renewcommand{\arraystretch}{0.90}
\begin{tabular}{@{}p{0.385\columnwidth} p{0.585\columnwidth}@{}}
\toprule
\textit{Component} & \textit{Value}\\
\midrule
\multicolumn{2}{@{}l}{\textit{Stage 1: Proposals, Closure \& Wrench LP}}\\
\hspace{0.5em}Multifingered surface budget & \(256\) points, \(8\) rolls (\(n_z \ge -0.2\))\\
\hspace{0.5em}Ray-cast / standoffs & \(200\text{--}300\)~mm cap; \(\{0,10,25\}\)~mm backoffs\\
\hspace{0.5em}Closure step / samples & \(2^\circ\) (\(\le 150\) steps), \(96\) samples/link\\
\hspace{0.5em}Contact / bisection / max pen. & \(2\)~mm / \(4\) steps (\(0.5\)~mm) / \(1\)~mm\\
\hspace{0.5em}Min contacts / nominal friction & \(3\) contacts, \(\mu=0.7\) (\(n_e=8\) edges)\\
\hspace{0.5em}Wrench scale floor / cap & \(0.6\,(\lambda_{\mathrm{floor}})\), \(100\,(\lambda_{\mathrm{cap}})\)\\
\hspace{0.5em}Slack LP weights / residual tol. & \(10^{-3}\,(\alpha)\), \(100\,(\xi)\); \(10^{-9}\) gap (\(\le 100\) iters)\\
\hspace{0.5em}Friction-margin bisection & \(10\) steps on top \(60\) grasps (\(\mathrm{FM}_{\min}=0\))\\
\hspace{0.5em}Round stopping rule & \(10\) feasible, \(4\) rounds (\(\ge 3\)), or \(8\) rounds\\
\midrule
\multicolumn{2}{@{}l}{\textit{Stage 2: Transfer, Selection \& Coupled Motion}}\\
\hspace{0.5em}Arm IK seeds / limit penalty & \(16\) seeds (\(\le 8\) kept); \(10^3\,(\gamma_{\mathrm{lim}})\), \(0.05\,(\delta_{\mathrm{lim}})\)\\
\hspace{0.5em}Pregrasp opening / retraction & \(f\in\{0,0.25,0.5,0.75,0.9\}\); \(0.10\)~m\\
\hspace{0.5em}SDF voxel / keep-out relax. & \(10\)~mm; \(30\to 5\)~mm obj., \(10\to 0\)~mm hand\\
\hspace{0.5em}Cartesian IK step / speed cap & \(5\)~mm (\(\le 0.2\)~rad); \(\Delta t=0.02\)~s, \(1\)~rad/s\\
\hspace{0.5em}Transfer budget / rollout check & \(8\) planned (\(\le 12\) tried); \(M=4\) rollouts\\
\hspace{0.5em}Scalarized lexicographic score & \(32\pi_{\mathrm{traj}}+12\pi_{\mathrm{roll}}+2\chi_{\mathrm{feas}}+(1+e^{-\mathrm{FM}})^{-1}\)\\
\hspace{0.5em}Receptacle filter scan & \(z_{\mathrm{rel}}\in[2,100]\)~mm, \(3\)~mm \(h_{\mathrm{clr}}\), top \(300\)\\
\hspace{0.5em}Distal hull sphere refinement & \(6\)~mm hull grid, \(\le 64\) spheres/link, \(3\)~mm cover\\
\hspace{0.5em}Coupled B-spline / RRT budget & \(24\) rollouts (\(3\times 5\) seeds); \(8\)/\(24\) trees, \(60\)~s\\
\hspace{0.5em}Parallel-jaw sampling & \(512\) planar pts, \(\le 128\) pairs (\(15^\circ\)), \(\{-4,0,4\}\)~mm\\
\midrule
\multicolumn{2}{@{}l}{\textit{Stage 3: Paired-Knot Contact-Aware Trajectory Solver}}\\
\hspace{0.5em}Knot interval / cone smoothing & \(\Delta t=0.1\)~s; \(\epsilon=10^{-3}\)~N, \(\ge 0.3\)~N floor\\
\hspace{0.5em}Stage residual weights & \(400\) pos., \(40\) rot., \(0.05\) vel., \(10^{-3}\) force, \(0.5\) \(\ddot q\)\\
\hspace{0.5em}Augmented Lagrangian / LM & \(\rho_0=10\) (\(\times 4\), \(\le 12\) outer, \(0.01\) tol.); \(\le 30\) GN\\
\bottomrule
\end{tabular}
\end{minipage}
\par\smallskip

\begin{table*}[t]
\centering
\caption{Execution Simulator and Evaluation Metadata}
\label{tab:protocol-details}
\footnotesize
\renewcommand{\arraystretch}{0.88}
\setlength{\tabcolsep}{4pt}
\begin{tabularx}{\textwidth}{@{}p{.25\textwidth}Y@{}}
\toprule
Setting & Value\\
\midrule
Compute hardware & NVIDIA GeForce RTX 4070 (12~GB), RTX 5070 Ti (16~GB), RTX 4090 (24~GB), and RTX 5090 (32~GB) desktop GPUs; NVIDIA Jetson Orin NX (8~GB shared system RAM). Study allocation: 177-object transfers (RTX 4070, 4090, 5090); 24-object verified floating-hand decomposition (RTX 4090, 5090); external grasp generators (RTX 4070, 5070 Ti, 5090); GraspGen-X and GOTT-setting lifts (RTX 4070); CAMP and Orin trajectory validation (RTX 5090); fixed-grasp execution, depth reconstruction, and workstation physical manipulation (RTX 5070 Ti); compute scaling (RTX 4070, RTX 5090, Orin NX); onboard reconstruction, synthesis, and physical manipulation (Orin NX)\\
Observation noise (fixed-grasp studies) & Position uniform in a 2~mm disc and yaw uniform in \(\pm3^\circ\), drawn from a fixed observation-noise randomization independent of the environment perturbation randomization\\
Graded transfer run & Contact friction 0.7 and nominal mass, without randomization\\
Perturbed rollout verification & Four randomized forward-dynamics rollouts per planned grasp in Isaac Lab; friction 0.42 to 0.70 (\(0.6\text{--}1.0\mu\)), mass scaled by 1.0 to 1.5, start offset up to 5~mm and \(5^\circ\) yaw, seeded from \(s_0\)\\
Ten-rollout perturbed protocol & Fixed held-out perturbation randomization; start position in a 5~mm disc and yaw within \(\pm10^\circ\); robot and object friction 0.5 to 0.9; mass scaled by 0.8--1.2\\
Physics timestep / control interval & \(1/240\)~s / \(1/60\)~s, four physics steps per command\\
PhysX position / velocity iterations & 32 for serial inputs; 128 for simultaneous inputs and bimanual pair studies / 4 velocity iterations\\
Contact / rest offsets / depenetration & 2~mm / 0~mm / 1~m/s maximum depenetration velocity\\
Drive stiffness & \(k_{p,j}=\tau_{\max,j}/s_j\), with \(s_j=0.02\)~rad for arm joints and 0.2~rad for hand joints\\
Drive damping & \(k_{d,j}=\zeta k_{p,j}\), with \(\zeta=0.1\)~s for arm joints and 0.05~s for hand joints\\
Effort caps & Specified actuator effort ratings where available; otherwise, supplied fingertip-force rating times the corresponding planned contact-Jacobian column norm\\
Grasp-force reference & Drives capped at the specified or derived effort limit. Kinematic hand offset \(\Delta q_{\mathrm{sq},j}=\operatorname{clip}(\gamma_g\tau_{\mathrm{sq},j}/k_{p,j},-0.2,0.2)\)~rad (\(\gamma_g=2\)), with zero arm offset\\
Held-joint drives / hand armature & Stiffness 200~N\,m/rad, damping 20~N\,m\,s/rad, effort cap 300~N\,m / armature 0.001~kg\,m\(^2\)\\
Gravity, collision, and coupling & Robot-link gravity and articulation self-collision disabled; object gravity enabled. Mimic followers had no independent drives\\
Force-aware knot / sequence timing & 0.1~s knot interval; acquisition 0.5~s, hold 0.5~s, release 1~s; dwells after lift, transport, place, and retreat 0.3~s\\
Lifted / transported & Body-center rise greater than 50~mm after the lift dwell. Transport required lifted and no recorded loss\\
Contact and slip loss & Contact-force magnitude sum below 0.05~N for three consecutive control steps, or hand-relative displacement greater than 10~mm or rotation greater than \(15^\circ\) from the lifted pose. The affected arm froze\\
Placed / released & Placed: lifted, no loss, horizontal error \(\le 20\)~mm, height error \(\le 10\)~mm. Released: placed, 3D error \(\le 20\)~mm, height error \(\le 10\)~mm, up-axis tilt \(\le 15^\circ\), plus any explicit goal constraints (3D \(\le 20\)~mm; orientation and tilt \(\le 15^\circ\))\\
Settled / clear / retreated & After retreat and final dwell, drift from release \(\le 5\)~mm, contact force \(<0.05\)~N, up-axis tilt \(\le 15^\circ\). Dual-object trials rechecked both objects; serial inactive object stayed within 5~mm and \(5^\circ\)\\
\bottomrule
\end{tabularx}
\par\smallskip\noindent{\footnotesize Protocol-named rows apply to the specified benchmark; remaining rows govern all Isaac Lab (Isaac Sim 5.1.0) transfer and grasp-and-place executions.}
\end{table*}

\subsection{Embodiment Registration Protocol}
\label{sec:onboarding}
To quantify the engineering effort required to register an unseen manipulator assembly, we constructed Kinova Gen3--Allegro from openly licensed robot descriptions and timed end-to-end onboarding through three held soup-can lifts in Isaac Lab. Complete registration required 122.9~min, dominated by iterative collision-sphere fitting (five builds of 191--246~s each) and kinematic/inertial specification (removing a bundled parallel gripper, entering datasheet inertials and 0.7~N\,m finger torque limits, inserting a 20~mm wrist-flange spacer, and setting thumb opposition preshapes). In the resulting validation pass, grasp certification required 26~s (39/440 proposals certified), grasp-acquisition motion generation 9.6~s, trajectory export 9.8~s, and physics simulation 37.6~s, with all three top-ranked grasps lifting and sustaining the seven-direction task-wrench set.

\section{Complementary Transfer and Lift Evaluations}
\label{app:complementary}
This appendix documents three complementary evaluations under perturbation or lift protocols distinct from the matched transfer benchmark of \Cref{sec:matched177,sec:grasp-generators}: the 177-object ten-rollout perturbed protocol, lift evaluations under GOTT settings, and multi-randomization YCB execution on xArm7--LEAP.

\subsection{Ten-Rollout Perturbed Transfer Benchmark}
\label{sec:ten-rollout-protocol}
We evaluated \dexreach{} (with simulated-transfer reranking across up to 100 posture-certified candidates per object under an independent screening seed) against natively ranked decoupled floating-hand selection, BODex~\cite{bodex}, and FRoGGeR~\cite{frogger} across ten held-out perturbed Isaac Lab rollouts per object on the 177-object benchmark (\Cref{tab:protocol-details}). Across Franka--LEAP, FR3--LEAP, xArm7--L6, and Franka--Ability, \dexreach{} achieved the highest mean per-object completion on every embodiment (\Cref{tab:tier1-success}), with all eight paired 95\% bootstrap CIs strictly positive (\Cref{tab:tier1-paired}; 15.3\% to 89.7\% relative gains over decoupled selection, and positive margins across all 32 object-class and dataset strata against BODex and FRoGGeR; \Cref{tab:tier1-groups}). On Franka--LEAP (1,770 trials/method), \dexreach{} completed 972 rollouts versus 544 (decoupled), 287 (BODex; 25,638 grasps from 212,400 initializations, median 36.3~s/object GPU), and 235 (FRoGGeR; 7,013 grasps from 7,510 attempts, median 131.2~s/object CPU; crediting all ten missing \texttt{EGAD\_C4} trials yields 13.8\% vs.\ 54.9\%).

\begin{table*}[t]
\centering
\caption{Stratified Paired Differences Against Decoupled Selection, Ten-Rollout Perturbed Protocol}
\label{tab:tier1-groups}
\small
\renewcommand{\arraystretch}{0.94}
\setlength{\tabcolsep}{4pt}
\begin{tabular}{@{}lrllll@{}}
\toprule
Group & \(N\) & Franka--LEAP & FR3--LEAP & xArm7--L6 & Franka--Ability\\
\midrule
Cylinder & 28 & \cellcolor{oursmint}22.9 [15.0, 31.1] & \cellcolor{oursmint}20.7 [12.5, 29.6] & \cellcolor{oursmint}13.2 [5.7, 21.4] & \cellcolor{oursmint}13.2 [6.4, 20.7]\\
Elongated & 18 & \cellcolor{oursmint}26.1 [15.6, 37.2] & \cellcolor{oursmint}19.4 [10.0, 30.0] & 3.3 [\textminus1.1, 7.8]\(^{\dagger}\) & \cellcolor{oursmint}7.2 [1.1, 13.3]\\
Flat Box & 31 & \cellcolor{oursmint}12.3 [5.2, 20.3] & \cellcolor{oursmint}16.8 [7.4, 27.1] & \cellcolor{losssalmon}\textminus2.3 [\textminus11.3, 6.5]\(^{\dagger}\) & \cellcolor{oursmint}3.2 [1.0, 6.5]\\
Irregular & 69 & \cellcolor{oursmint}31.3 [24.8, 37.7] & \cellcolor{oursmint}26.7 [20.1, 33.3] & \cellcolor{oursmint}11.3 [7.5, 15.1] & \cellcolor{oursmint}18.0 [13.0, 22.9]\\
Spheroid & 31 & \cellcolor{oursmint}20.3 [11.6, 30.3] & \cellcolor{oursmint}18.1 [10.3, 26.1] & \cellcolor{oursmint}12.3 [3.5, 21.6] & \cellcolor{oursmint}15.5 [8.4, 22.9]\\
\midrule
EGAD & 49 & \cellcolor{oursmint}30.2 [22.7, 37.8] & \cellcolor{oursmint}25.1 [17.3, 32.9] & \cellcolor{oursmint}11.8 [7.8, 16.1] & \cellcolor{oursmint}17.8 [13.5, 22.2]\\
YCB & 28 & \cellcolor{oursmint}27.5 [18.2, 37.1] & \cellcolor{oursmint}29.3 [18.6, 40.0] & 10.7 [\textminus0.4, 21.1]\(^{\dagger}\) & \cellcolor{oursmint}14.6 [7.5, 22.9]\\
DexGraspNet & 100 & \cellcolor{oursmint}20.3 [15.3, 25.5] & \cellcolor{oursmint}18.0 [13.4, 22.9] & \cellcolor{oursmint}6.4 [2.5, 10.4] & \cellcolor{oursmint}10.4 [6.5, 14.2]\\
\bottomrule
\end{tabular}
\par\smallskip\noindent{\footnotesize Mean per-object completion difference (\dexreach{} minus decoupled, \% [95\% bootstrap CI]) over \(N\) objects; \(\dagger\) marks CIs spanning zero.}
\end{table*}

\begin{table}[!htb]
\centering
\caption{Mean Per-Object Completion, Ten-Rollout Perturbed Protocol (\%)}
\label{tab:tier1-success}
\small
\renewcommand{\arraystretch}{0.94}
\setlength{\tabcolsep}{3pt}
\begin{tabular}{@{}lrrrr@{}}
\toprule
Assembly & \dexreach{} & Decoupled & BODex & FRoGGeR\\
\midrule
Franka--LEAP & \cellcolor{oursmint}\textbf{54.9} & 30.7 & 16.2 & 13.3\\
FR3--LEAP & \cellcolor{oursmint}\textbf{46.0} & 24.2 & 17.9 & 5.9\\
xArm7--L6 & \cellcolor{oursmint}\textbf{64.7} & 56.1 & -- & --\\
Franka--Ability & \cellcolor{oursmint}\textbf{65.3} & 52.2 & -- & --\\
\bottomrule
\end{tabular}
\par\smallskip\noindent{\footnotesize Mean percentage of 10 perturbed rollouts completed across 177 objects (unplanned objects score 0; -- indicates unevaluated embodiment).}
\end{table}

\begin{table}[!htb]
\centering
\caption{Paired Completion Differences, Ten-Rollout Perturbed Protocol (\%)}
\label{tab:tier1-paired}
\small
\setlength{\tabcolsep}{4pt}
\begin{tabular}{@{}lll@{}}
\toprule
Assembly & Baseline & Difference [95\% CI]\\
\midrule
Franka--LEAP & Decoupled & \cellcolor{oursmint}24.2 [20.3, 28.1]\\
 & BODex & \cellcolor{oursmint}38.7 [32.5, 44.9]\\
 & FRoGGeR & \cellcolor{oursmint}41.6 [36.0, 47.3]\\
FR3--LEAP & Decoupled & \cellcolor{oursmint}21.8 [18.0, 25.6]\\
 & BODex & \cellcolor{oursmint}28.1 [22.5, 33.8]\\
 & FRoGGeR & \cellcolor{oursmint}40.1 [34.0, 46.2]\\
xArm7--L6 & Decoupled & \cellcolor{oursmint}8.6 [5.5, 11.8]\\
Franka--Ability & Decoupled & \cellcolor{oursmint}13.1 [10.3, 16.0]\\
\bottomrule
\end{tabular}
\par\smallskip\noindent{\footnotesize Mean per-object difference (\dexreach{} minus baseline) with 95\% paired bootstrap CIs across all 177 objects.}
\end{table}

\subsection{Lift Under GOTT Settings}
\label{sec:gott}
\begin{figure*}[t]
\centering
\includegraphics[width=0.73\textwidth]{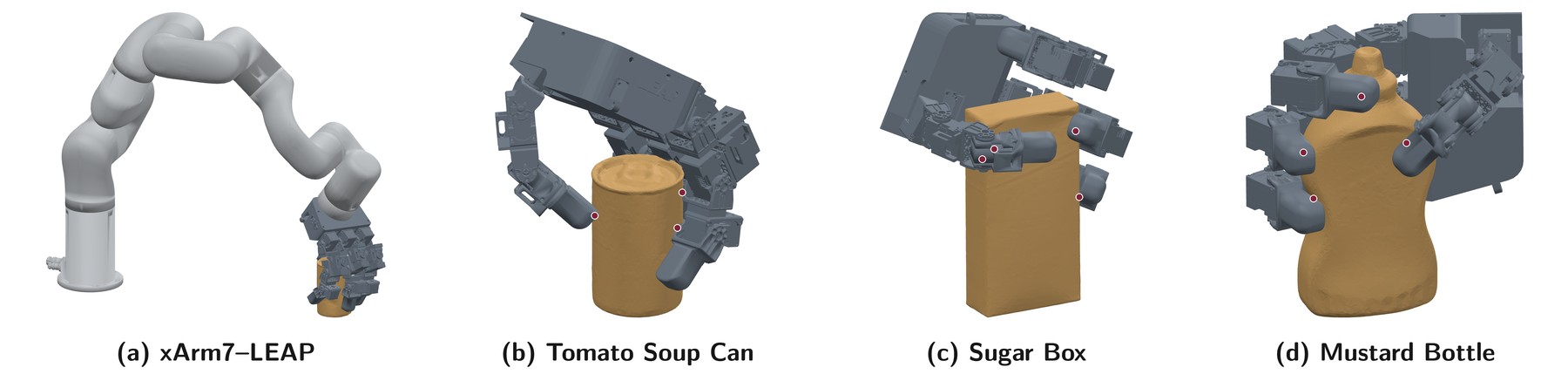}\\[2pt]
\setcounter{subfigure}{4}%
\input{figures/xarm7_leap_execution}
\caption{\textbf{Posture-Certified Grasps and Perturbed Execution on xArm7--LEAP.} Top (a)--(d): highest-margin certified whole-body grasp (\texttt{tomato\_soup\_can}) and LEAP Hand closures with projected near-side contacts. Bottom (e)--(j): transport and post-withdrawal states across \texttt{tomato\_soup\_can}, \texttt{sugar\_box}, and \texttt{mustard\_bottle}.}
\label{fig:xarm-leap-grasps}
\end{figure*}
Under the 5~cm lift protocol of GOTT~\cite{gott2026} (100~g object mass, simulator friction 1.5, planning friction 0.7, seven-direction \(2\)~m/s\(^2\) load hold without slip) on the 24-object cohort (one seed, \(\mathrm{FM}\) ranking, RTX 4070), \dexreach{} lifted 42/72 scheduled candidates on xArm7--LEAP vs.\ 35/72 (decoupled) and 36/72 (static capacity; 9.7\% [1.4\%, 18.1\%] margin, top-ranked 16/24 vs.\ 13/24), 41 vs.\ 39 and 38 of 72 on Franka--LEAP (2.8\% [\textminus5.6\%, 11.1\%]), and 46 vs.\ 51 and 51 of 72 on Franka--Ability (\textminus6.9\% [\textminus15.3\%, 0.0\%]).

\subsection{xArm7--LEAP Certification Yield and YCB Execution}
\label{sec:xarm-leap}
Applying simulated-transfer reranking on xArm7--LEAP (\Cref{fig:xarm-leap-grasps,tab:xarm-leap-ycb}) certified all 61 IK-reached grasps out of 14,688 proposals on a 125~g box (\(50\times50\times100\)~mm; 1,024 points, 16 rolls). Across three physical-scale YCB objects (2,048 points, eight rolls, ten retargeted paths/object), 24/30 rollouts completed through withdrawal under the primary perturbation draw (\Cref{fig:xarm-leap-grasps}e--j), and 90/90 completed lift and transport with 73/90 (81.1\%) completing through withdrawal across three independent perturbation draws (\Cref{tab:xarm-leap-ycb}).

\par\smallskip\noindent
\begin{minipage}{\columnwidth}
\settabcaptype
\centering
\caption{Certification Yield and Perturbed YCB Completion on xArm7--LEAP}
\label{tab:xarm-leap-ycb}
\small
\renewcommand{\arraystretch}{0.94}
\setlength{\tabcolsep}{3pt}
\resizebox{\linewidth}{!}{%
\begin{tabular}{@{}lrrrrr@{}}
\toprule
YCB Object & Reached & Verified & Paths & Completed & Three Sets\\
\midrule
\texttt{tomato\_soup\_can} & 1501 & 1491 & 10 & 10/10 & 30/30\\
\texttt{sugar\_box} & 260 & 240 & 10 & 7/10 & 24/30\\
\texttt{mustard\_bottle} & 341 & 307 & 10 & 7/10 & 19/30\\
\bottomrule
\end{tabular}}
\par\smallskip\noindent{\footnotesize IK-reached vs.\ posture-certified grasps (2,048 points, 8 rolls), and completions out of 10 paths (1 perturbation set) and 30 rollouts (3 independent sets).}
\end{minipage}

\end{document}